%% file: statistical_certification_AL.tex
\documentclass[10pt,letterpaper]{article}
\usepackage[margin=1in]{geometry}
\usepackage[T1]{fontenc}
\usepackage{lmodern}
\usepackage[authoryear,round]{natbib}

\input{math_commands}

\input{control}

\title{Statistical Certification for Active Binary Classification}
\author{Younghun Lee \\
    \small Department of Statistics \\
    \small University of Chicago
    \and
    Yuxin Chen \\
    \small Department of Computer Science \\
    \small University of Chicago}
\date{}

\begin{document}

\maketitle

\begin{abstract}%
    Active learning reduces labeling costs by using observed labels to guide subsequent acquisition, but this couples the data collection with estimation, which can invalidate statistical inference for the fitted classifier. We call the recovery of valid inference \emph{statistical certification}, and study this problem in active logistic classification focusing on class probabilities. Sufficiently rich exploration, even at a vanishing rate, ensures information growth and consistency.  For inference, a two-stage active learning in which first-stage data guide active selection in the second stage yields asymptotically valid confidence intervals and tests based on the full-sample MLE. Under i.i.d. candidate pools, fully online L-optimal acquisition further stabilizes the normalized information and yields asymptotic normality. Experiments show that Gaussian approximation can fail under fully adaptive acquisition, that the two-stage procedure restores valid inference, and that information-based acquisition yields smaller standard errors.
\end{abstract}

\input{manuscripts/01_introduction_section}
\input{manuscripts/02_adaptive_pairwise_logistic_model.tex}
\input{manuscripts/03_assumptions}

\input{manuscripts/04_information_growth_and_consistency}
\input{manuscripts/05_two_stage_learning}

\input{manuscripts/06_inference_induced_rule}
\input{manuscripts/experiments}
\input{manuscripts/00_conclusion}

\newpage
\bibliographystyle{plainnat}
\bibliography{references}

\appendix
\input{appendix/01_auxiliary_lemmas_logistic_inverse_hessian}
\input{appendix/03_proof_lemmas_information_and_consistency}
\input{appendix/04_two_stage_proof}

\input{appendix/05_active_rules}
\input{appendix/online_lopt_convergence}
\input{appendix/online_mle_inference}
\input{appendix/experimental_figures}
\input{appendix/quantitative_wald_coverage}

\end{document}

%% file: math_commands.tex
\usepackage{amsmath,amsfonts,bm}

\def\1{\bm{1}}

\DeclareMathAlphabet{\mathsfit}{\encodingdefault}{\sfdefault}{m}{sl}
\SetMathAlphabet{\mathsfit}{bold}{\encodingdefault}{\sfdefault}{bx}{n}

\newcommand{\E}{\mathbb{E}}

\newcommand{\R}{\mathbb{R}}

\newcommand{\sigmoid}{\mathop{\mathrm{expit}}\nolimits}

\DeclareMathOperator*{\argmax}{arg\,max}

\providecommand{\BL}{\mathrm{BL}}

\providecommand{\tr}{\operatorname{tr}}

\providecommand{\op}{\operatorname{op}}

\providecommand{\Prob}{\mathbb{P}}

\providecommand{\logit}{\operatorname{logit}}

\providecommand{\pto}{\xrightarrow{p}}
\providecommand{\dto}{\xrightarrow{d}}

\NewDocumentCommand{\eqs}{s m}{
  \IfBooleanTF{#1}{
    \begin{equation*}
    \begin{aligned}
    #2
    \end{aligned}
    \end{equation*}
  }{
    \begin{equation}
    \begin{aligned}
    #2
    \end{aligned}
    \end{equation}
  }
}

\providecommand{\wstar}{w_0}

\makeatletter
\@ifundefined{indep}{%
  \DeclareSymbolFont{symbolsC}{U}{txsyc}{m}{n}%
  \DeclareMathSymbol{\indep}{\mathrel}{symbolsC}{121}%
}{}
\makeatother

\providecommand{\Acq}{\mathsf{Acq}}

%% file: control.tex
\usepackage{graphicx}
\usepackage{booktabs}
\usepackage{threeparttable}
\usepackage{amssymb,amsthm,mathtools}
\usepackage{mathrsfs}
\usepackage{microtype}
\usepackage{xcolor}
\usepackage{soul}
\usepackage{algorithm}
\usepackage{algpseudocode}
\usepackage[colorlinks=true,linkcolor=blue,citecolor=blue,urlcolor=blue]{hyperref}
\usepackage{xspace}

\newcommand{\Adult}{\texorpdfstring{\textsc{Adult}}{Adult}\xspace}

\theoremstyle{plain}
\newtheorem{theorem}{Theorem}[section]

\newtheorem{lemma}{Lemma}[section]
\newtheorem{corollary}{Corollary}[section]
\newtheorem{assumption}{Assumption}[section]

\theoremstyle{definition}
\newtheorem{definition}{Definition}[section]

\theoremstyle{remark}
\newtheorem*{remark}{Remark}

%% file: manuscripts/01_introduction_section.tex
\section{Introduction}
\label{sec:introduction}

Pretrained representations allow downstream classifiers to be trained by fitting only a classification head \citep{evci2022head2toe}. Even with pretraining, selecting which examples to label can improve learning under a limited labeling budget \citep{tamkin2022active}. The same problem arises in preference learning, where active reward modeling selects informative comparisons for a reward model's final linear layer \citep{shen2025active}.

In uncertainty quantification, certification asks whether the available information is sufficient to guarantee that a prescribed performance criterion is satisfied, by controlling the probability of a failure event \citep{owhadi2013optimal}. 
We adopt this perspective for statistical inference, where the object to be certified is a statement about the class probability at a given input.
We say that such a statement is \emph{statistically certified} when it is supported by an inferential procedure with controlled error. In binary classification, for example, the claim that the class probability at an input $x$ exceeds a threshold $c$ is equivalent under the logistic model to $x^\top w_0>\logit (c)$, and can be certified through a valid confidence interval or hypothesis test for $x^\top w_0$.
In adaptive experiments, concentration bounds can be conservative, while intervals based on a Gaussian limit can attain nominal coverage asymptotically \citep{bibaut2025demystifying}. We therefore show that the standardized estimation error is asymptotically Gaussian.

Active acquisition complicates such certificates because the same observed labels are used both to fit the classifier and to guide subsequent sampling (label feedback). As a result, the sampling process and the final estimator are jointly data-dependent, and standard Wald inference need not remain valid. Existing approaches address this dependence either by analyzing acquisition rules whose normalized information matrices stabilize, as in adaptive optimal-design \citep{freise2021adaptive}, or by modifying the estimator through weighting or debiasing \citep{zhang2021statistical,lin2025semiparametric}. Related work has also incorporated label acquisition directly into the objective of statistical inference \citep{zrnic2024active}. We instead ask when the ordinary logistic maximum likelihood estimator (MLE) fitted to all actively acquired labels can itself provide valid statistical certificates, under conditions on the sampling process rather than a particular acquisition rule.

Two-stage procedures provide a natural way to separate adaptation from subsequent inference and have been studied in adaptive nonlinear regression \citep{lane2012two,lane2014information,lin2020random} and active maximum-likelihood estimation \citep{chaudhuri2015convergence}. Building on this structure, we allow label-dependent adaptation in the first stage and restrict feedback from newly observed labels only in the second stage. We show that, under information growth and a long enough second stage, this restriction is sufficient for valid Wald inference based on the MLE fitted to all acquired labels. Importantly, the result does not depend on a particular acquisition criterion, and therefore applies across a broad class of active sampling rules (see Table~\ref{tab:deployment-comparison}).


\subsection{Main contributions}

We formulate statistical certification for active classification, asking when statements about class probabilities can be supported by valid confidence intervals and hypothesis tests.
Our key contributions are summarized as follows:
\begin{enumerate}

    \item We show that vanishing exploration can still guarantee information growth and consistency of the full-sample logistic MLE under arbitrary predictable acquisition rules.

    \item We prove that the two-stage design yields asymptotically valid confidence intervals and tests for the full-sample logistic MLE without requiring the normalized information to converge to a deterministic limit. The second-stage acquisition may still adapt to candidate pools and previously selected features.

    \item Motivated by inferential precision, we derive an L-optimal acquisition rule from the average squared Wald half-width over a target distribution of contrasts. Under i.i.d. candidate pools, we show that its fully online implementation yields asymptotically valid inference without the two-stage restriction.
\end{enumerate}

\input{tables/deployment_comparison}

\subsection{Related works}

\paragraph{Active learning and optimal design.}
Sequential optimal design adds design points using information criteria \citep{wynn1970,wu1978convergence,huan2024optimal}.
Adaptive regression chooses new points using current estimates \citep{lai1978adaptive,lai1979adaptive,pronzato2010}.
\citet{freise2021adaptive} prove convergence of the normalized information and MLE asymptotic normality for adaptive D-optimal GLM designs on a fixed design space.
Fisher information also guides active learning for estimation, prediction, and preference labeling \citep{chaudhuri2015convergence,sourati2017asymptotic,chen2023firal,shen2025active}.
{\citet{chaudhuri2015convergence} use a pilot estimate to select a sampling distribution over a fixed pool and bound the expected excess negative log-likelihood. For certification at a given input, we study the tail probability of the corresponding Wald statistic.}
Our fully online result studies L-optimal acquisition from i.i.d. candidate pools with vanishing exploration.

\paragraph{Statistical inference under adaptive designs.}
Classical results establish consistency of regression estimators under suitable information-growth conditions \citep{lai1982least,chen1999strong}, whereas asymptotic normality generally requires stronger control of the adaptive design \citep{lai1982least,christensen2026adaptive}. One route is stabilization of the normalized information, as studied for adaptive likelihood and bandit designs \citep{christensen2026adaptive,fan2025linucb}. 
A complementary route is to restrict acquisition so that subsequently observed labels no longer affect later sampling decisions.
In two-stage nonlinear regression, the second-stage design is fixed given the first-stage outcome \citep{lane2012two,lane2014information,lin2020random}.
{Similarly, optimal subsampling methods use pilot data to fix the second-stage sampling probabilities over a given covariate pool \citep{zhang2021optimalsampling,wang2024unweighted}.}
Our result extends this idea to multivariate logistic regression while allowing the second-stage acquisition to remain sequentially adaptive to candidate pools and previously selected features.

\paragraph{Statistical inference with adaptively collected data.}
Weighting and debiasing support inference from adaptively collected data \citep{deshpande2018accurate,hadad2021confidence,zhang2021statistical}.
Online debiasing also covers active learning with exploration \citep{khamaru2025near}.
\citet{lin2025semiparametric} use weighted estimating equations for generalized regression with nuisance functions. Their two-stage split constructs the estimator. Our two-stage restriction concerns label feedback during acquisition.
Other approaches correct population-risk bias \citep{farquhar2021statistical} or combine labels with predictions \citep{angelopoulos2023prediction,zrnic2024cross}.
Active statistical inference selects labels for convex M-estimation using predictions and sampling-probability corrections \citep{zrnic2024active}.
We give sampling conditions for Wald inference based on the full-sample logistic MLE.

\subsection{Notation}
For a positive integer $T$, write $[T]=\{1,\ldots,T\}$. For a vector $x\in\mathbb R^d$, let $\|x\|_2$ denote the Euclidean norm, and for a matrix $A$, let $\|A\|_{\op}$ denote the operator norm induced by $\|\cdot\|_2$. 
For a positive-definite matrix $A$, write the squared Mahalanobis norm $\|v\|_A^2=v^\top Av$.
For a symmetric matrix $A$, write $\lambda_{\min}(A)$ for its smallest eigenvalue. 
We define Loewner order notation for symmetric matrices: for matrices $A$ and $B$, write $A\succeq B$ when $A-B$ is positive semidefinite, and write $A\succ B$ when $A-B$ is positive definite. 

%% file: tables/deployment_comparison.tex
\begin{table}[H]
\centering
\caption{Adjustments for inference under each method's assumptions.}
\label{tab:deployment-comparison}
\begingroup
\scriptsize
\setlength{\tabcolsep}{3pt}
\renewcommand{\arraystretch}{1}
\newcommand{\DCyes}{$\checkmark$}
\newcommand{\DCno}{$\times$}
\newcommand{\DCpartial}{$\triangle$}
\begin{center}
\begin{tabular*}{\textwidth}{@{\extracolsep{\fill}}lcccccc@{}}
\toprule
& \shortstack{\citeauthor{chaudhuri2015convergence}\\\citeyearpar{chaudhuri2015convergence}}
& \shortstack{\citeauthor{freise2021adaptive}\\\citeyearpar{freise2021adaptive}}
& \shortstack{\citet{zhang2021statistical}\\\citet{lin2025semiparametric}}
& \shortstack{\citeauthor{zrnic2024active}\\\citeyearpar{zrnic2024active}}
& \shortstack{\textbf{Ours:}\\\textbf{two-stage}}
& \shortstack{\textbf{Ours:}\\\textbf{online L-opt}} \\
\midrule
Acquisition rule retained
& \DCno & \DCno & \DCyes & \DCyes & \DCyes & \DCno \\
Label feedback
& \DCpartial & \DCyes & \DCyes & \DCyes & \DCpartial & \DCyes \\
Wald via unchanged estimator
& --- & \DCyes & \DCno & \DCno & \DCyes & \DCyes \\
\bottomrule
\end{tabular*}
\end{center}
\begin{tablenotes}
\small
\item $\triangle$: subsequent sampling may use first-stage labels only. ---: not addressed.
\end{tablenotes}
\endgroup
\end{table}

%% file: manuscripts/02_adaptive_pairwise_logistic_model.tex
\section{Adaptive binary logistic classification model}
\label{sec:model}
\label{sec:sampling-information}

We study sequential binary classification with adaptive labeling under a fixed representation map $\phi$. At round $t=1,\ldots,T$, the learner selects a feature vector $X_t$ from a candidate pool $\mathcal X_t=\{x_{t,1},\ldots,x_{t,m}\}\subset\mathbb R^d$ and observes its label $Y_t\in\{0,1\}$. The post-label history before round $t$ is
$\mathcal F_{t-1} = \sigma(\mathcal X_s,X_s,Y_s:1\le s<t)$.
The current pool is revealed before acquisition. Write $\mathcal P_t:=\mathcal F_{t-1}\vee\sigma(\mathcal X_t)$. The sampling policy $\pi_t$ is $\mathcal P_t$-measurable, with
\[
    \Prob(X_t=x_{t,j}\mid\mathcal P_t) = \pi_t(j\mid\mathcal P_t), 
    \qquad j=1,\ldots,m.
\]
We write $\Acq$ for an active sampling rule that, at round $t$, returns a $\mathcal P_t$-measurable probability distribution $\pi_t^{\mathrm{act}}$ on the current candidate pool $\mathcal X_t$. With a slight abuse of notation, we identify a deterministic selection of an instance or a batch through $\Acq$ with the corresponding point-mass sampling distribution.
The pre-label and post-label sigma-fields are $\mathcal G_t=\mathcal P_t\vee\sigma(X_t)$ and $\mathcal F_t=\mathcal G_t\vee\sigma(Y_t)$, respectively.

The conditional logistic model is
\eqs{
\label{eq:conditional-logistic-model}
\Prob(Y_t=1\mid\mathcal G_t) = p_t(w_0) = \sigmoid(X_t^\top w_0),
}
where $\sigmoid(u)=1/(1+e^{-u})$ and $w_0\in\mathbb R^d$ is the unknown logistic-head parameter.
Let the log-likelihood of one observation be $\ell_t (w) = Y_t X_t^\top w - \log(1+\exp(X_t^\top w))$.
Then the log-likelihood of the entire adaptive path is $L_T(w)=\sum_{t=1}^T \ell_t(w)$ and the score and information are defined as
\eqs{
S_T(w) &:= \nabla L_T(w) = \sum_{t=1}^T X_t(Y_t-p_t(w)), \\
I_T(w) &:= -\nabla^2 L_T(w) = \sum_{t=1}^T q_t(w)X_tX_t^\top,
\label{eq:score-and-information}
}
where $p_t(w)=\sigmoid(X_t^\top w)$ is the success probability.
Define the logistic variance function $q(u)=\sigmoid(u)(1-\sigmoid(u))$ such that $q_t(w)=q(X_t^\top w)$ is a conditional variance. Let $\widehat w_T$ be a measurable maximizer of $L_T$ over $\Theta$.
Write $q_t^\star=q_t(w_0)$. The matrix $I_T(w_0)$ is the realized Fisher information along the adaptive sampling path. Moreover, $\E(X_t(Y_t-p_t(w_0))\mid\mathcal G_t)=0$, so $S_T(w_0)$ is a martingale sum with respect to the post-label filtration.
Throughout the paper, the dimension $d$ is fixed as $T\to\infty$, $\|X_t\|_2\le K$ almost surely for some $K<\infty$, and $\Theta = \R^d$.

\begin{remark}[Batch sampling]
Fixed-size batches of $b$ instances selected before observing their labels are covered by reindexing the $bT$ queried instances, provided the labels are conditionally independent given the batch and preceding history. The realized information is then $\sum_{t=1}^T\sum_{j=1}^b q_{t,j}^\star X_{t,j}X_{t,j}^\top$.
\end{remark}

%% file: manuscripts/03_assumptions.tex
\section{Consistency under vanishing exploration}
\label{sec:assumptions}

This section shows that $T\rho_T$ is the guaranteed information scale in the least-explored directions, and that the maximum likelihood estimator remains well-defined and consistent.  
The active component of the policy is otherwise arbitrary.

\subsection{Exploration condition}

Section~\ref{sec:model} specifies the conditional logistic model and bounded features, while Assumption~\ref{ass:exploration} requires only blockwise excitation of the exploration distributions and allows the exploration probability $\rho_T$ to vanish. This separates the availability of informative candidate directions from the policy used to select among them, ensuring rule-agnostic consistency in Lemma~\ref{lem:consistency}.


\begin{assumption}[Exploration augmentation]
\label{ass:exploration}
Let $\nu_t=(\nu_{t,1},\ldots,\nu_{t,m})$ be an $\mathcal P_t$-measurable probability vector on $\mathcal X_t$, and define the exploration distribution on $\mathcal X_t$ by
\eqs*{
\pi_t^{\mathrm{expl}}(x_{t,j})=\nu_{t,j}, \qquad j=1,\ldots,m.
}
Assume that there exist $L \in \mathbb N$ and $\kappa >0$ such that for every $s \ge 0$,
\eqs{
\lambda_{\min}\left(\sum_{t=s+1}^{s+L} \sum_{j=1}^m \nu_{t, j} x_{t, j} x_{t, j}^{\top}\right) \ge \kappa L.
}
The realized sampling distribution is the augmented rule
\eqs{
\label{eq:augmented-rule}
\pi_t = \rho_t\pi_t^{\mathrm{expl}} +(1-\rho_t)\pi_t^{\mathrm{act}}, \qquad \rho_t \in(0,1),
}
where $\pi_t^{\mathrm{act}}$ is an arbitrary $\mathcal P_t$-measurable sampling distribution on $\mathcal X_t$.
The sequence $(\rho_t)$ is deterministic and nonincreasing, with $\sum_{t=1}^T\rho_t=O(T\rho_T)$.
\end{assumption}

\begin{remark}[Blockwise excitation]
Under Assumption~\ref{ass:exploration}, per-round exploration second-moment matrices may be singular, and in particular $m<d$ is allowed.
The condition requires only that the candidate directions accumulated over any $L$ consecutive rounds cover the full parameter space, with $\rho_T$ controlling how often those available directions are actually sampled.
\end{remark}

\begin{remark}[Pool-agnostic under covariate shift]
\label{rem:pool-agnostic}
Assumption~\ref{ass:exploration} constrains the available exploration directions without specifying a distribution for the candidate pools $\mathcal X_t$.
It therefore provides a pool-agnostic route to the information growth needed for Algorithm~\ref{alg:two-stage-design} and Theorem~\ref{thm:wald-validity}.
These results accommodate covariate shift as long as the conditional model $\Prob (Y \mid X)$ remains unchanged and the exploration condition holds.
The motivation comes from classification under sample selection bias and model-guided scientific design \citep{liu2014robust,fannjiang2022conformal}.
\end{remark}

%% file: manuscripts/04_information_growth_and_consistency.tex
\subsection{Information growth and MLE consistency}
\label{sec:information-consistency}

Recall the predictable one-step Fisher increment $M_t(w_0)=\E[q_t^\star X_tX_t^\top\mid\mathcal F_{t-1}]$ and the realized information $I_T(w_0)=\sum_{t=1}^T q_t^\star X_tX_t^\top$. Additionally, define the Gram matrix $G_T=\sum_{t=1}^T X_tX_t^\top$ and its predictable increment $\E[X_tX_t^\top\mid\mathcal F_{t-1}]$. 
\begin{lemma}[Minimum-eigenvalue growth]
\label{lem:info-growth}
Suppose Assumption~\ref{ass:exploration} holds.
Then if $T\rho_T\to\infty$,
\eqs*{
\lambda_{\min}(G_T)\gtrsim_p T\rho_T, \qquad \lambda_{\min}(I_T(w_0))\gtrsim_p T\rho_T,
}
and hence both minimum eigenvalues diverge in probability.
\end{lemma}
Lemma~\ref{lem:info-growth} verifies the eigenvalue-growth condition for classical adaptive GLM consistency \citep{chen1999strong} directly from Assumption~\ref{ass:exploration}. 
In particular, $\rho_t=ct^{-\alpha}$, with $c\in(0,1)$ and $\alpha\in(0,1)$, allows a vanishing exploration fraction while ensuring existence and consistency of the MLE under an arbitrary predictable acquisition rule.
When $\rho_T$ is fixed, this recovers linear information growth. 

\begin{lemma}[Existence and consistency of the MLE]
\label{lem:consistency}
Suppose Assumption~\ref{ass:exploration} holds, and $T\rho_T/\log T\to\infty$.
Then, with probability tending to one, the log-likelihood $L_T$ has a unique maximizer $\widehat w_T$ over $\R^d$. 
Moreover,
\[
    \|\widehat w_T-w_0\|_2 = O_p\left(\sqrt{\frac{\log T}{T\rho_T}}\right)=o_p(1)
\]
\end{lemma}

The proof localizes the likelihood maximizer near $w_0$ and controls the score in the geometry induced by the empirical Gram matrix. Appendix~\ref{app:proof-consistency} gives the quantitative probability bound. 

%% file: manuscripts/05_two_stage_learning.tex
\section{Two-Stage Active Learning}
\label{sec:wald}


Information growth from exploration does not by itself guarantee a Gaussian limit under adaptive acquisition.
When past labels affect subsequent sampling, they also affect the realized information used to normalize the score.
The two-stage structure in Assumption~\ref{ass:two-stage} removes this feedback after round $\tau_T$: sampling may use all observed labels during the first stage, whereas labels collected in the second stage are retained for estimation but excluded from subsequent sampling decisions.
Related two-stage procedures have been studied for fixed second-stage sampling distributions \citep{chaudhuri2015convergence} and adaptive experimental design \citep{lin2020random}.


\begin{assumption}[Two-stage structure]
\label{def:two-stage-field}\label{ass:two-stage-design}\label{ass:two-stage}
For every $T$, define $\mathcal D_t:=\sigma(\mathcal X_{1:t},X_{1:t},Y_{1:t\wedge\tau_T})$.
The sampling process satisfies the two-stage condition if, for each $t$, the conditional law of $\mathcal X_t$ given the past is $\mathcal D_{t-1}$-measurable and the sampling rule $\pi_t$ is $\mathcal D_{t-1}\vee\sigma(\mathcal X_t)$-measurable.
\end{assumption}


Algorithm~\ref{alg:two-stage-design} implements the two-stage structure of Assumption~\ref{def:two-stage-field} for an acquisition rule $\Acq$.
The algorithm accommodates information-based acquisition, entropy sampling, diversity-based rules such as k-center, and decision-theoretic rules such as expected error reduction (EER), provided that each rule is implemented in accordance with Assumption~\ref{def:two-stage-field}.
When a rule uses labels only through a fitted estimate, fixing that estimate at $\widetilde w_{\tau_T}$ implements the second-stage restriction.
Acquisition may still depend on the current candidate pool and previously observed covariates.
Algorithm~\ref{alg:information-based} specializes this procedure to  classical information-based acquisition. 
Appendix~\ref{app:experimental-additional-rules} examines additional acquisition rules.


The restriction also applies to candidate-pool generation. 
The pool distribution can depend on prespecified inputs, first-stage labels, and previously observed covariates, but not on labels observed after \(\tau_T\).
For example, a model fitted using first-stage labels can guide subsequent candidate-pool generation.
Such model-guided designs arise in biomolecular and instrument design \citep{fannjiang2022conformal}. 

\begin{algorithm}[ht!]
\caption{Two-Stage Active Learning}
\label{alg:two-stage-design}
\begin{algorithmic}[1]
\Require Horizon $T$; first-stage length $\tau_T<T$;
active acquisition rule $\Acq$;
exploration distributions $(\nu_t)_{t=1}^T$ satisfying the measurability condition in Assumption~\ref{ass:two-stage};
exploration probabilities $(\rho_t)_{t=1}^T \in [0,1]^T$.
\Ensure Final MLE $\widehat w_T$ and observed information
$I_T(\widehat w_T)$.

\State Initialize $\mathcal H_0=\varnothing$.
\For{$t=1,\ldots,T$}
    \State Observe the candidate pool $\mathcal X_t$.
    \State $\pi_t^{\rm act} \leftarrow \Acq(\mathcal X_t;\mathcal D_{t-1})$. \label{alg:two-stage-acq}
    \State $\pi_t
    \leftarrow (1-\rho_t)\pi_t^{\rm act}
    +\rho_t\pi_t^{\rm expl}$.
    \State Draw $X_t\sim\pi_t$ and query $Y_t$.
    \State $\mathcal H_t
    \leftarrow\mathcal H_{t-1}\cup\{(X_t,Y_t)\}$.
\EndFor
\State Compute $\widehat w_T\in\arg\max_w L_T(w)$ using all observations in $\mathcal H_T$.
\State \Return $\widehat w_T$ and $I_T(\widehat w_T)$.
\end{algorithmic}
\end{algorithm}

\begin{assumption}[Realized information growth and first-stage negligibility]
\label{ass:info-growth}
We write $A_T=I_T(w_0)$.
$A_T$ is positive definite with high probability.  Moreover,
\eqs*{
\lambda_T:=\lambda_{\min}(A_T)\pto\infty, \qquad \frac{\tau_T}{\lambda_T}\pto0.
}
\end{assumption}

\begin{remark}[Information growth]\label{rmk:information-growth}
Under Assumption~\ref{ass:exploration}, Lemma~\ref{lem:info-growth} gives $\lambda_T\gtrsim_p T\rho_T$ when $T\rho_T\to\infty$. Thus $\tau_T=o(T\rho_T)$ is sufficient for Assumption~\ref{ass:info-growth}. If $\lambda_T\asymp_p T$ holds, first-stage negligibility reduces to $\tau_T=o(T)$.
\end{remark}

Under Assumption~\ref{ass:info-growth}, the first-stage contribution to the normalized score is negligible, and the second-stage labels yield the Gaussian limit needed for Wald inference.
We use weak convergence in probability of conditional laws as in \citet{bucher2019note}.

\begin{definition}[Conditional weak convergence in probability]
\label{def:conditional-weak}
For random conditional laws $\mathcal L_T(\cdot\mid \mathcal D_T)$ and random probability laws $Q_T$, we say that $\mathcal L_T$ merges with $Q_T$ conditionally on $\mathcal D_T$ if
\eqs*{
d_{\BL}\big(\mathcal L_T(\cdot\mid\mathcal D_T),Q_T\big)\pto0,
}
where $d_{\BL}$ is the bounded-Lipschitz metric defined in Appendix~\ref{app:two-stage-proofs}.
\end{definition}

\begin{theorem}[Two-stage realized-information Wald validity]
\label{thm:wald-validity}
Under Assumptions~\ref{ass:two-stage} and~\ref{ass:info-growth},
the weak convergence in probability holds conditionally on $\mathcal D_T$:
\eqs{
\label{eq:conditional-mle-normal}
d_{\BL}\Big(\mathcal L\big(A_T^{1/2}(\widehat w_T-w_0)\mid\mathcal D_T\big),N(0,I_d)\Big)\pto0.
}
Moreover, the observed information satisfies
\eqs{
\label{eq:observed-info-stability}
A_T^{-1/2}I_T(\widehat w_T)A_T^{-1/2}=I_d+o_p(1).
}
Consequently, for any fixed nonzero contrast $x\in\mathbb R^d$, the Wald statistic
\eqs{
\label{eq:wald-stat}
W_T(x,r_0):=\frac{x^\top\widehat w_T-r_0}{(x^\top I_T(\widehat w_T)^{-1}x)^{1/2}}
}
satisfies, under $H_0:x^\top w_0=r_0$, that $\mathcal L\big(W_T(x,r_0)\mid\mathcal D_T\big)$ converges weakly in probability to $N(0,1)$.
\end{theorem}

\begin{remark}[First-stage length]
The condition $\tau_T/\lambda_T\pto0$ makes the first-stage contribution to the normalized full score negligible. The Gaussian limit is therefore determined by the second-stage labels, which are independent conditional on $\mathcal D_T$. Panel (c) of Figure~\ref{fig:experiments-design} illustrates how the first-stage length affects the Gaussian approximation.
\end{remark}

Let $z_\gamma$ denote the standard normal $\gamma$-quantile. Under the assumptions of Theorem~\ref{thm:wald-validity}, rejecting $H_0:x^\top w_0\le r_0$ when $W_T(x,r_0)>z_{1-\alpha}$ gives a pointwise asymptotic level-$\alpha$ test. For $c\in(0,1)$, setting $r_0=\logit(c)$ yields a certification rule for $\Prob(Y=1\mid X=x)>c$, equivalently when the lower confidence bound in the following corollary exceeds $\logit(c)$.

\begin{corollary}[Realized-information lower confidence bound for classification log-odds]
\label{cor:two-stage-ci}
Under the assumptions of Theorem~\ref{thm:wald-validity}, for any fixed nonzero contrast $x$ and $\alpha\in(0,1)$, the lower bound
\eqs*{
\mathrm{LB}_T(x):=x^\top\widehat w_T-z_{1-\alpha}\big(x^\top I_T(\widehat w_T)^{-1}x\big)^{1/2}
}
is an asymptotically valid $(1-\alpha)$ lower confidence bound for $x^\top w_0$.
\end{corollary}

Similarly, an asymptotically valid $(1-\alpha)$ upper confidence bound and two-sided confidence interval can be defined.

\begin{theorem}[Conditional coverage of the one-sided Wald bound]
\label{thm:quantitative-wald}
Under the assumptions of Corollary~\ref{cor:two-stage-ci}, for any prespecified $x\ne0$ and fixed $\alpha\in(0,1)$, the lower bound $\mathrm{LB}_T(x)$ satisfies
\[
\left|\mathbb P\bigl(\mathrm{LB}_T(x)\le x^\top w_0\mid\mathcal D_T\bigr)-(1-\alpha)\right|=O_p\!\left(\frac{1+\sqrt{\tau_T}}{\sqrt{\lambda_T}}\right),
\]
where failure to construct the bound counts as noncoverage.
\end{theorem}

For a given labeling budget, the proof in Appendix~\ref{app:quantitative-wald} gives a nonasymptotic bound on the gap between the conditional coverage of the one-sided Wald bound and its nominal level $1-\alpha$ on designs satisfying the stated information conditions. Theorem~\ref{thm:quantitative-wald} gives the rate at which this gap vanishes as information accumulates. If the exploration conditions of Lemma~\ref{lem:info-growth} also hold with $T\rho_T\to\infty$, the coverage error is $O_p((1+\sqrt{\tau_T})/\sqrt{T\rho_T})$.

%% file: manuscripts/06_inference_induced_rule.tex
\section{Inference-induced active rule}
\label{sec:l-optimal}

In this section, we derive an acquisition rule that reduces the average squared Wald half-width over a target distribution. We then establish fully online Wald inference for this rule under the i.i.d. pool assumption. 



\subsection{L-optimal rule}


Motivated by the lower confidence bound in Corollary~\ref{cor:two-stage-ci},
we consider active acquisition rules that directly target inferential precision.
Fix a target distribution $\mathcal D_{\mathrm{tar}}$ with finite second-moment matrix $\Sigma_{\mathrm{tar}}=\E_{x'\sim\mathcal D_{\mathrm{tar}}}[x'x'^\top]$, and let $x'\sim\mathcal D_{\mathrm{tar}}$ represent a target contrast.
For cumulative information $I\succ0$, write $h_\alpha(x';I)=z_{1-\alpha/2}(x'^\top I^{-1}x')^{1/2}$ for the Wald half-width for $x'^\top w_0$. Then
\eqs{
\label{eq:L-opt-ci-width}
\E_{x'\sim\mathcal D_{\mathrm{tar}}}[h_\alpha(x';I)^2]=z_{1-\alpha/2}^2\tr(\Sigma_{\mathrm{tar}}I^{-1}).
}
Thus, for a fixed labeling budget, minimizing average squared Wald half-width is equivalent to minimizing $\tr(\Sigma_{\mathrm{tar}}I^{-1})$, the classical L-optimal design criterion with target matrix \(\Sigma_{\mathrm{tar}}\). 

The sequential rule below is a one-step greedy implementation of this criterion.
At round $t$, let $\widetilde w_{t-1}$ be the acquisition estimate and $V_{t-1}\succ0$ the current information matrix.
Holding $\widetilde w_{t-1}$ fixed, we select the candidate giving the largest decrease in $\tr(\Sigma_{\mathrm{tar}}V^{-1})$ under the update $V_{t-1}\mapsto V_{t-1}+q(x^\top\widetilde w_{t-1})xx^\top$.
This gives the following L-optimal acquisition rule.
The derivation is shown in Appendix~\ref{app:l-optimal-derivation}.

\begin{definition}[L-optimal rule]
Given $w$ and $V_{t-1}\succ0$, define
  \eqs{
\label{rule:L-optimal}
&\Acq(\mathcal X_t, w, V_{t-1}, X_{1:t-1}) \\
&\qquad{}\in \argmax_{x\in\mathcal X_t} \frac{q(x^\top w)x^\top V_{t-1}^{-1}\Sigma_{\mathrm{tar}}V_{t-1}^{-1}x} {1+q(x^\top w)x^\top V_{t-1}^{-1}x}.
}
\end{definition}

Algorithm~\ref{alg:information-based} implements line~\ref{alg:two-stage-acq} of Algorithm~\ref{alg:two-stage-design} for classical information matrix-based optimality rules.
The rule in~\eqref{rule:L-optimal} is one possible choice of $\Acq$. In Algorithm~\ref{alg:information-based}, whenever a unique finite MLE is unavailable, the corresponding acquisition estimate may be any finite vector based on the data available for that update.

\begin{algorithm}[H]
\caption{Information-based acquisition for Algorithm~\ref{alg:two-stage-design}}
\label{alg:information-based}
\begin{algorithmic}[1]
\Require Inputs available at round $t$ of Algorithm~\ref{alg:two-stage-design} and fixed $V_0\succ0$.
\Ensure Active sampling distribution $\pi_t^{\mathrm{act}}$.
\If{$t\le\tau_T+1$} \Comment{Stage 1}
    \State $\widetilde w_{t-1}\in\argmax_w L_{t-1}(w)$
    \State $V_{t-1}\gets V_0+I_{t-1}(\widetilde w_{t-1})$.
    \State $\pi_t^{\mathrm{act}}\gets\Acq(\mathcal X_t,\widetilde w_{t-1},V_{t-1},X_{1:t-1})$.
\Else \Comment{Stage 2}
    \State $\widetilde w_{t-1}\gets\widetilde w_{\tau_T}$.
    \State $V_{t-1}\gets V_0+I_{t-1}(\widetilde w_{t-1})$.
    \State $\pi_t^{\mathrm{act}}\gets\Acq(\mathcal X_t,\widetilde w_{t-1},V_{t-1},X_{1:t-1})$.
\EndIf
\State \Return $\pi_t^{\mathrm{act}}$.
\end{algorithmic}
\end{algorithm}

\begin{remark}[Relation to the Fisher information ratio]
Criteria based on the Fisher information ratio (FIR) have been studied by \citet{settles2008analysis,sourati2017asymptotic,chen2023firal}.
For a distribution $\pi$ on feature vectors, let $I_\pi:=\E_{X\sim\pi}[q(X^\top w_0)XX^\top]\succ0$ denote its per-label Fisher information.
Using \(TI_\pi\) as the total information, our average squared Wald standard error is \(J_{\mathrm{CI}}(\pi)/T\), where
\begin{equation}
    J_{\mathrm{CI}}(\pi) := \tr(\Sigma_{\mathrm{tar}}I_\pi^{-1})
    = \E_{x'\sim\mathcal D_{\mathrm{tar}}}[x'^\top I_\pi^{-1}x'].
    \label{eq:j_ci}
\end{equation}
The Fisher information ratio replaces $\Sigma_{\mathrm{tar}}$ with the target Fisher information $I_{\mathrm{tar}}(w_0):=\E_{x'\sim\mathcal D_{\mathrm{tar}}}[q(x'^\top w_0)x'x'^\top]$, giving
\begin{equation*}
    \begin{aligned}
    \operatorname{IR}(\pi;\mathcal D_{\mathrm{tar}}) &:= \tr(I_{\mathrm{tar}}(w_0)I_\pi^{-1}) \\
    &= \E_{x'\sim\mathcal D_{\mathrm{tar}}}[q(x'^\top w_0)x'^\top I_\pi^{-1}x'].
    \end{aligned}
\end{equation*}
For a fixed labeling budget $T$, the common factor $z_{1-\alpha/2}^2/T$ converts both criteria to the corresponding average squared half-widths.
Thus, FIR weights the squared log-odds half-width at each target $x'$ by $q(x'^\top w_0)$, whereas our criterion averages these squared half-widths directly under $\mathcal D_{\rm tar}$. Both criteria include the logistic variance in the information contributed by each sampled candidate.
We refer to \citet{huan2024optimal} for a general review of optimal experimental design criteria.
\end{remark}

\subsection{Fully online L-optimal stabilization under i.i.d. candidate pools}

The two-stage structure in Section~\ref{sec:wald} obtains Wald inference by excluding second-stage labels from subsequent acquisition decisions. For the L-optimal rule, we show that statistical certification can be recovered without this restriction under i.i.d. candidate pools. 
In this setting, the normalized information converges to a deterministic limit, which yields asymptotically valid Wald inference for the fully online procedure.

\begin{theorem}\label{thm:lopt-convergence}
Suppose the target matrix satisfies $\Sigma_{\mathrm{tar}}\succ0$, 
each candidate pool is drawn independently of \(\mathcal F_{t-1}\) from the same distribution,
and the population Fisher information at $w_0$ under uniform selection from a candidate pool is positive definite.

Run the augmented rule~\eqref{eq:augmented-rule} with uniform exploration and L-optimal acquisition rule \eqref{rule:L-optimal}, using $\widetilde w_{t-1}$ and $V_{t-1}$ specified in Appendix~\ref{app:online-lopt-convergence}. Use deterministic exploration probabilities $\rho_t\in(0,1)$ with $\rho_t\to0$ and $\bigl(\sum_{t=1}^T\rho_t\bigr)/\log T\to\infty$.
Then there is a unique matrix $I_\infty$ with $I_\infty\succ0$ such that
\begin{equation}
\frac{A_T}{T}\pto I_\infty, \qquad \frac{I_T(\widehat w_T)}{T}\pto I_\infty.
\end{equation}
\end{theorem}

{Among the positive-definite information matrices $I$ attainable by selection from the candidate pools, the limit $I_\infty$ uniquely minimizes $\tr(\Sigma_{\mathrm{tar}}I^{-1})$ (Appendix~\ref{app:online-lopt-convergence}, equation~\eqref{eq:online-optimal-information}).}
This deterministic limit then allows the martingale central limit theorem and a likelihood expansion to yield asymptotic normality of the full-sample MLE (Appendix~\ref{app:online-mle-inference}).

\begin{corollary}[Fully online MLE inference]
\label{thm:deterministic-clt}
Suppose the assumptions of Theorem~\ref{thm:lopt-convergence} hold.  Then
\eqs{
    \sqrt T(\widehat w_T-w_0)\dto N(0,I_\infty^{-1}).
}
\par
Consequently, the Wald confidence bounds and tests in Corollaries~\ref{cor:two-stage-ci} and~\ref{cor:joint-wald} are asymptotically valid for fixed contrasts under these fully online assumptions.
\end{corollary}

%% file: manuscripts/experiments.tex
\section{Experiments}
\label{sec:experiment}

We evaluate inference validity under adaptive acquisition, the precision gained by different acquisition rules, the effects of exploration and first-stage length, and predictive performance and out-of-sample Wald uncertainty on real data. All inference uses the ordinary full-sample logistic MLE $\widehat w_t$ and observed information $I_t(\widehat w_t)$. For a contrast $x$, write $\mathrm{se}_t(x)=(x^\top I_t(\widehat w_t)^{-1}x)^{1/2}$ and $W_t=(x^\top\widehat w_t-x^\top w_0)/\mathrm{se}_t(x)$. We measure Gaussian approximation by $d_K=\sup_u|\widehat F_t(u)-\Phi(u)|$, where $\widehat F_t$ is the empirical distribution function of $W_t$ across replications. Throughout the experiments, $t$ counts rounds of $b$ labels. Acquisition estimators and experimental settings are detailed in Appendix~\ref{app:experimental-figures}.

\begin{figure}[!htbp]
    \centering
    \includegraphics[width=\textwidth]{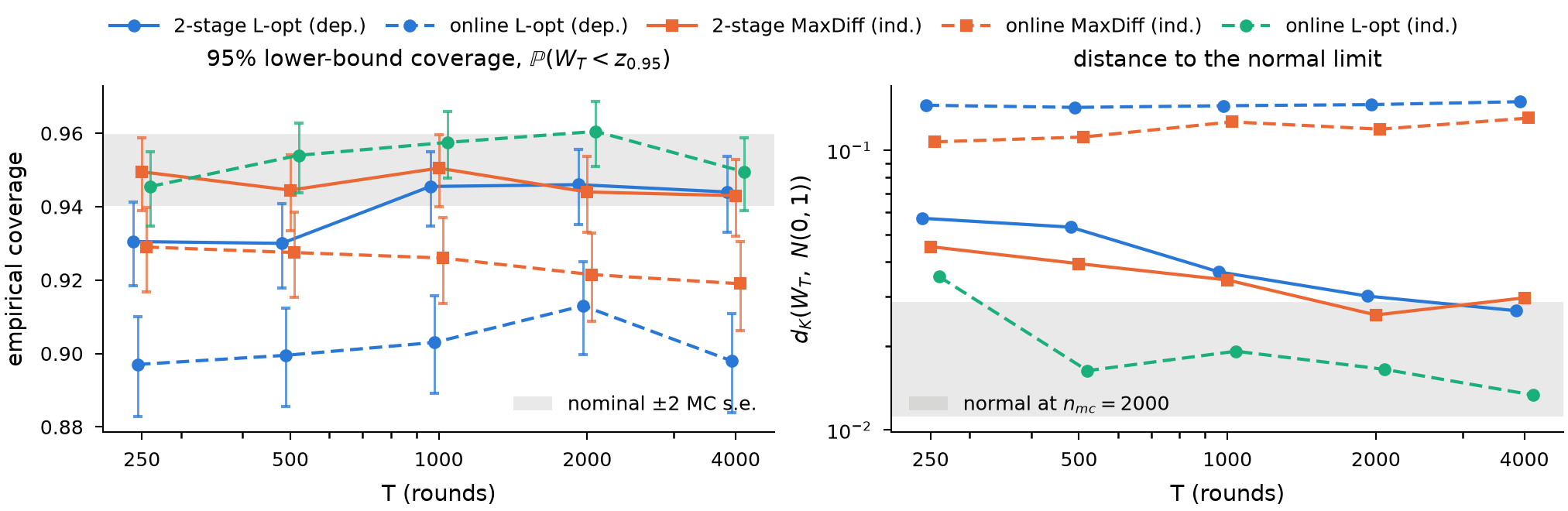}
    \caption{Comparison of rules using online and two-stage structures with contrast $x=e_1$.
    Left: coverage of the lower confidence bound, $\mathbb P(W_T<z_{0.95})$. Error bars are $95\%$ Clopper–Pearson intervals.
    Right: Kolmogorov distance. The shaded band is the $5$--$95\%$ range for a Gaussian Monte Carlo sample of the same size.}
    \label{fig:experiments-validity}
\end{figure}

\paragraph{Validity under adaptive acquisition.}
Figure~\ref{fig:experiments-validity} uses a two-dimensional logistic model with $X=(1,U)^\top$, $w_0=(-1,0)^\top$, and contrast $x=e_1$. At each round, one of two truncated Gaussian sources centered at $\pm1$ is selected to generate the entire candidate pool. First, in the dependent setting, the source choice uses past labels.
Online L-opt exhibits persistent lower-bound undercoverage, whereas two-stage L-opt recovers the nominal coverage and yields a close Gaussian approximation, with $d_K=0.027$ at $T=4000$.
With i.i.d. candidate pools, online L-opt also yields a close Gaussian approximation, consistent with Corollary~\ref{thm:deterministic-clt}. Online MaxDiff, which selects the largest fitted absolute margin, still shows a substantial deviation under i.i.d. pools, and its two-stage version improves the approximation. Thus i.i.d. pools alone do not ensure Gaussian approximation for every acquisition rule. Both one-sided bounds are reported in Figure~\ref{fig:experiments-validity-coverage}.
Under label-dependent candidate pools, two-stage sampling yields smaller \(d_K\) than online sampling for entropy sampling, k-center, and a one-step approximation to EER (Appendix~\ref{app:experimental-additional-rules}).

\begin{figure}[!htbp]
    \centering
    \includegraphics[width=\textwidth]{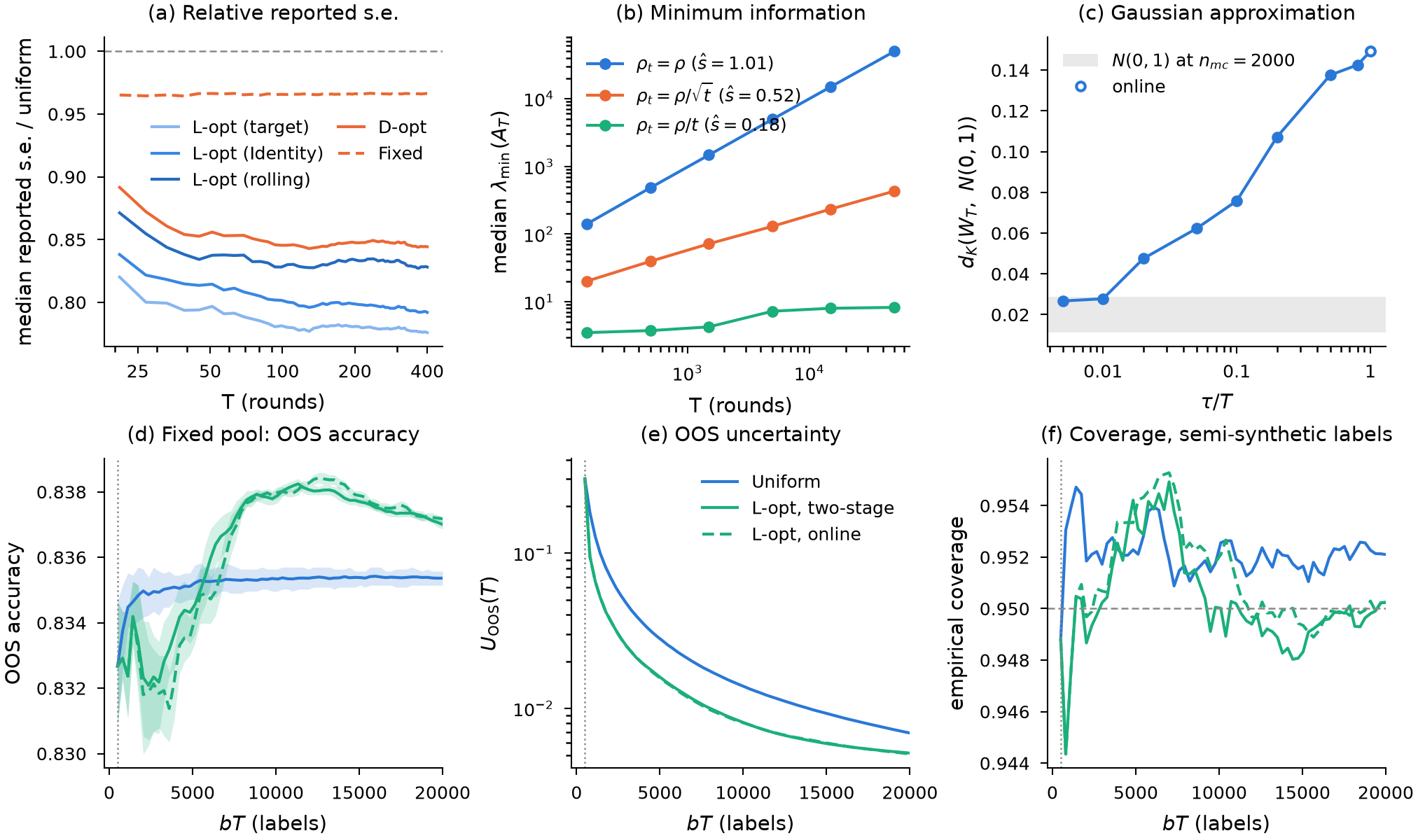}
    \caption{Sampling choices and \Adult classification.
    (a) Median reported standard errors relative to uniform sampling.
    (b) Exploration probability $\rho_t$ and the median minimum information eigenvalue.
    (c) First-stage fraction $\tau/T$ and Kolmogorov distance. The grey band is the Gaussian Monte Carlo reference.
    (d)--(f) \Adult with a fixed pool. (d) Mean test accuracy and (e) median reported Wald uncertainty under real labels, with interquartile bands. (f) Pooled $95\%$ coverage under semi-synthetic labels. The dotted lines mark the end of the common uniform sample at $500$ labels.}
    \label{fig:experiments-design}
\end{figure}

\paragraph{Inferential efficiency of acquisition.}
Figure~\ref{fig:experiments-design}(a) uses an anisotropic $32$-dimensional design whose candidate covariance differs from the target matrix $\Sigma_{\rm tar}$. We compare two passive sampling schemes (uniform and covariance-aware Fixed) and active sampling (D-optimal and L-optimal with several target matrices). All sampling schemes use the two-stage procedure with the same first-stage length and labeling budget. Each uses its own acquisition rule from the first round. At the final round, target L-opt has a median reported standard error $0.776$ times that of uniform sampling, compared with $0.966$ for Fixed. Figure~\ref{fig:experiments-rules-coverage} reports the corresponding coverage for all six rules.

\paragraph{Exploration and information growth.}
Figure~\ref{fig:experiments-design}(b) uses candidates along ten orthogonal directions. L-opt targets two directions and assigns zero acquisition score to the other eight, while uniform exploration samples all ten. We use $\rho_t=0.2t^{-p}$ with $p\in\{0,1/2,1\}$ and track the median of $\lambda_{\min}(A_T)$. The fitted log--log slopes for $p=0$ and $p=1/2$ are $1.01$ and $0.52$, consistent with linear and square-root growth. For $p=1$, cumulative exploration grows logarithmically and the minimum eigenvalue grows much more slowly over the plotted horizons. Only $p=0$ and $p=1/2$ satisfy the rate condition in Lemma~\ref{lem:consistency}.

\paragraph{First-stage length.}
Figure~\ref{fig:experiments-design}(c) uses the dependent-pool L-opt setting of Figure~\ref{fig:experiments-validity} and varies only the first-stage endpoint $\tau$, with $T=4000$. Both the source selection probability and the acquisition estimate are frozen after $\tau$. As label feedback persists for a larger fraction of the horizon, the Gaussian approximation deteriorates, with $d_K$ increasing from $0.027$ at $\tau/T=0.005$ to $0.149$ under fully online acquisition.

\paragraph{Prediction and Wald uncertainty on \Adult.}
Figure~\ref{fig:experiments-design}(d)--(f) compares uniform sampling, two-stage L-opt, and online L-opt on the \Adult dataset \citep{becker1996adult} using a fixed pool. The task predicts income above \$50{,}000 from an intercept and ten principal components of the preprocessed covariates ($d=11$), using the supplied $32{,}561$/$16{,}281$ pool/test split (Appendix~\ref{app:experimental-adult-real}). All methods share an initial uniform sample of $500$ labels. The two-stage procedure continues updating its acquisition estimate while acquiring another 1,000 labels, then fixes it for subsequent acquisition.
With real labels, we report the test accuracy of ridge classifiers and the ordinary-MLE Wald uncertainty $U_{\rm OOS}(T):=\tr(\widehat\Sigma_{\rm test}I_T(\widehat w_T)^{-1})$, the average squared Wald standard error for the test log-odds. Here $\widehat\Sigma_{\rm test}$ is the second-moment matrix of the test covariates. Test accuracies are similar, while both L-opt procedures yield smaller median $U_{\rm OOS}(T)$. At $20{,}000$ labels, the two-stage and online values are respectively $0.74$ and $0.73$ times the uniform value. The corresponding mean test accuracies are $83.70\%$, $83.72\%$, and $83.54\%$ for two-stage L-opt, online L-opt, and uniform sampling.

Figure~\ref{fig:experiments-design}(f) evaluates coverage using synthetic labels on the \Adult covariates. The generating parameter $w_0$ is constructed from a logistic fit to the real pool labels, adjusted as described in Appendix~\ref{app:experimental-adult-semisynthetic}, and held fixed across replications. Coverage pooled over test contrasts and replications remains close to $95\%$ for all three procedures. Two-stage and online L-opt give similar results over the evaluated budgets. 


%% file: manuscripts/00_conclusion.tex
\section{Conclusion and discussion}
\label{sec:conclusion}
In this paper, we studied when the ordinary logistic MLE can be used for inference after active data collection. Vanishing exploration can guarantee information growth and consistency, but these properties alone are not sufficient for asymptotic normality under adaptive acquisition. We give two settings in which valid Wald inference can be recovered. The first uses a two-stage design that prevents second-stage labels from affecting subsequent sampling while retaining all acquired labels in the final MLE. The second allows fully online L-optimal acquisition under i.i.d. candidate pools. We also derive the L-optimal rule from the average squared Wald half-width over a target distribution of contrasts. The experiments illustrate the failure of Gaussian approximation under fully adaptive acquisition, its recovery under the two-stage condition, and the reduction in reported standard errors obtained by L-optimal acquisition.

Our results are asymptotic and assume a correctly specified logistic model with fixed representation and dimension. 
The asymptotic conditions allow a range of first-stage lengths and exploration schedules, but do not determine how to choose them for a given labeling budget.
Developing data-driven choices for these quantities, together with corresponding finite-sample inference guarantees, remains an important direction for future work.

%% file: appendix/01_auxiliary_lemmas_logistic_inverse_hessian.tex

\section{Auxiliary lemmas}
\label{app:auxiliary}

Throughout the appendices, we use the notation of Sections~\ref{sec:model},~\ref{sec:assumptions}, and~\ref{sec:wald}. In particular, $\Theta=\mathbb R^d$, $w_0$ is fixed, and $\|X_t\|_2\le K$ for every $t$. The log-likelihood $L_T(w)$, score $S_T(w)$, information $I_T(w)$, and MLE $\widehat w_T$ are as defined in Section~\ref{sec:model}.
Let $\sigmoid(u)=\frac{1}{1+e^{-u}}$, and $q(u)=\sigmoid(u)(1-\sigmoid(u))$.
Thus $q_t(w)=q(X_t^\top w)$ and $q_t^\star=q_t(w_0)$. Recall the Gram matrix and the information at $w_0$,
\eqs*{
G_T=\sum_{t=1}^T X_tX_t^\top, \qquad A_T=I_T(w_0)=\sum_{t=1}^T q_t^\star X_tX_t^\top.
}
We use the local lower-bound constant
\eqs*{
\underline q:=\min_{|u|\le K(\|w_0\|_2+1)}q(u)>0.
}

\begin{lemma}[Variance-function bounds and lower bound]
\label{lem:logistic-bounds}
For every $u\in\R$, $0<\sigmoid(u)<1$, and $0<q(u)\le \frac14$.
Also,  $q'(u)=q(u)(1-2\sigmoid(u))$ and $|q'(u)|\le \frac14$.
Consequently, for all $u,v\in\R$,
\eqs*{
|q(u)-q(v)|\le \frac14 |u-v|.
}
Also, $q_t(w)\ge \underline q$ for all $w$ with $\|w-w_0\|_2\le1$ and every $t$. In particular $q_t^\star\ge\underline q$.

Moreover, for every $w,w'\in\R^d$,
\eqs*{
\|T^{-1}(I_T(w)-I_T(w'))\|_{\op} \le \frac{K^3}{4}\|w-w'\|_2.
}
\end{lemma}

\begin{proof}
Since $e^{-u}>0$, the denominator $1+e^{-u}$ is strictly larger than $1$, so $0<\sigmoid(u)<1$ and hence $q(u)=\sigmoid(u)(1-\sigmoid(u))>0$.  Also, for any $x\in[0,1]$, $x(1-x)=\frac14-(x-\frac12)^2\le\frac14$. Taking $x=\sigmoid(u)$ gives $q(u)\le1/4$.

Differentiating gives
\eqs*{
\sigmoid'(u)=e^{-u}/(1+e^{-u})^2=\sigmoid(u)(1-\sigmoid(u))=q(u).
}
Since $q(u)=\sigmoid(u)-\sigmoid(u)^2$,
\eqs*{
q'(u)=\sigmoid'(u)-2\sigmoid(u)\sigmoid'(u)=\sigmoid'(u)(1-2\sigmoid(u))=q(u)(1-2\sigmoid(u)).
}
Because $0<\sigmoid(u)<1$, $|1-2\sigmoid(u)|\le1$, so $|q'(u)|\le q(u)\le1/4$.  The mean-value theorem then gives $q(u)-q(v)=q'(\xi)(u-v)$ for some $\xi$ between $u$ and $v$, and therefore $|q(u)-q(v)|\le |u-v|/4$.

Now assume $\|X_t\|_2\le K$.  For every $w$ with $\|w-w_0\|_2\le1$,
\eqs*{
|X_t^\top w|\le\|X_t\|_2\|w\|_2\le K(\|w_0\|_2+1).
}
Hence $X_t^\top w$ lies in the compact interval $[-K(\|w_0\|_2+1),K(\|w_0\|_2+1)]$, on which $q$ is continuous and strictly positive, so $q_t(w)=q(X_t^\top w)\ge\min_{|u|\le K(\|w_0\|_2+1)}q(u)=\underline q$.  Taking $w=\wstar$ gives $q_t^\star\ge\underline q$ in particular.

Finally, for each $t$,
\eqs*{
|q_t(w)-q_t(w')| =|q(X_t^\top w)-q(X_t^\top w')| \le\frac14|X_t^\top(w-w')| \le\frac K4\|w-w'\|_2.
}
Also $\|X_tX_t^\top\|_{\op}=\|X_t\|_2^2\le K^2$.  Thus
\eqs*{
\|T^{-1}(I_T(w)-I_T(w'))\|_{\op} &=\left\|T^{-1}\sum_{t=1}^T(q_t(w)-q_t(w'))X_tX_t^\top\right\|_{\op} \\
&\le T^{-1}\sum_{t=1}^T |q_t(w)-q_t(w')|\|X_tX_t^\top\|_{\op} \\
&\le T^{-1}\sum_{t=1}^T \frac K4\|w-w'\|_2K^2 =\frac{K^3}{4}\|w-w'\|_2.
}
This proves the lemma.
\end{proof}

\begin{lemma}[Local Hessian stability in the realized-information metric]
\label{lem:local-hessian-stability}
Suppose $\lambda_{\min}(I_T(\wstar))\pto\infty$.  Then for every fixed $M<\infty$,
\eqs*{
\sup_{\substack{w\in\mathbb R^d:\\ \|A_T^{1/2}(w-\wstar)\|_2\le M}}\| A_T^{-1/2}(I_T(w)-A_T)A_T^{-1/2}\|_{\op}\pto0,
}
the supremum being evaluated on the event $\{A_T\succ0\}$.
\end{lemma}

\begin{proof}
By the local lower bound in Lemma~\ref{lem:logistic-bounds}, $q_t^\star\ge\underline q$ for every $t$, so in Loewner order $A_T=\sum_{t=1}^T q_t^\star X_tX_t^\top\succeq\underline q\sum_{t=1}^T X_tX_t^\top$.  Hence on $\{A_T\succ0\}$,
\eqs*{
\sum_{t=1}^T A_T^{-1/2}X_tX_t^\top A_T^{-1/2}\preceq\underline q^{-1}I_d, \qquad\text{so}\qquad \left\|\sum_{t=1}^T A_T^{-1/2}X_tX_t^\top A_T^{-1/2}\right\|_{\op}\le\underline q^{-1}.
}
Fix $M<\infty$ and $w\in\mathbb R^d$ with $\|A_T^{1/2}(w-\wstar)\|_2\le M$. Write $h=w-\wstar$.  For every $t$, by Cauchy--Schwarz and $\|X_t\|_2\le K$,
\eqs*{
|X_t^\top h| 
    =\big|(A_T^{-1/2}X_t)^\top A_T^{1/2}h\big| 
    \le \|A_T^{-1/2}X_t\|_2M 
    = M(X_t^\top A_T^{-1}X_t)^{1/2} 
    \le MK\lambda_{\min}(A_T)^{-1/2}.
}
By the Lipschitz bound of Lemma~\ref{lem:logistic-bounds}, $|q_t(w)-q_t^\star|\le\tfrac14|X_t^\top h|\le\tfrac{MK}{4}\lambda_{\min}(A_T)^{-1/2}$.  Therefore
\eqs*{
\|A_T^{-1/2}(I_T(w)-A_T)A_T^{-1/2}\|_{\op} &=\left\|\sum_{t=1}^T(q_t(w)-q_t^\star)A_T^{-1/2}X_tX_t^\top A_T^{-1/2}\right\|_{\op} \\
&\le\max_{1\le t\le T}|q_t(w)-q_t^\star|\left\|\sum_{t=1}^T A_T^{-1/2}X_tX_t^\top A_T^{-1/2}\right\|_{\op} \\
&\le\frac{MK}{4\underline q}\lambda_{\min}(A_T)^{-1/2}.
}
The bound is uniform over the ball and converges to zero in probability since $\lambda_{\min}(A_T)\pto\infty$.
\end{proof}

\begin{lemma}[Self-normalized linearization]
\label{lem:self-normalized-linearization}
Let $\zeta_T=A_T^{1/2}(\widehat w_T-w_0)$.  Suppose $\lambda_{\min}(A_T)\pto\infty$ and $A_T^{-1/2}S_T(w_0)=O_p(1)$. Then, with probability tending to one the log-likelihood has a unique maximizer $\widehat w_T$ with $\|\widehat w_T-w_0\|_2<1$, so that $S_T(\widehat w_T)=0$.  On this event, with $\bar I_T=\int_0^1 I_T(w_0+s(\widehat w_T-w_0))ds$ and $H_T=A_T^{-1/2}\bar I_T A_T^{-1/2}$,
\eqs{
A_T^{-1/2}S_T(w_0)=H_T\zeta_T,\qquad H_T\succeq 4\underline qI_d .
\label{eq:lin-identity}
}
Moreover, $\zeta_T=O_p(1)$, $H_T\pto I_d$, and
\eqs{
\label{eq:linearization}
\zeta_T=A_T^{1/2}(\widehat w_T-w_0)=A_T^{-1/2}S_T(w_0)+o_p(1).
}
\end{lemma}

\begin{proof}
We first localize the maximizer. On $\{A_T\succ0\}$, for $\|h\|_2=1$ and $0\le s\le1$, the local lower bound and $q_t^\star\le1/4$ give $I_T(w_0+sh)\succeq4\underline qA_T$. Taylor's formula and Cauchy--Schwarz therefore yield
\eqs*{
L_T(w_0+h)-L_T(w_0) &\le \|h\|_{A_T}\|A_T^{-1/2}S_T(w_0)\|_2-2\underline q\|h\|_{A_T}^2 \\
&\le \|h\|_{A_T}\left(\|A_T^{-1/2}S_T(w_0)\|_2-2\underline q\sqrt{\lambda_{\min}(A_T)}\right).
}
The last parenthesis is negative with probability tending to one. Thus $L_T(w_0+h)<L_T(w_0)$ uniformly over $\|h\|_2=1$. Continuity gives a maximizer on the closed unit ball, and concavity excludes any point outside it with likelihood at least $L_T(w_0)$. Hence a global maximizer lies in its interior. Since $A_T\succ0$ implies $I_T(w)\succ0$ for every $w\in\mathbb R^d$, this maximizer is unique.

Work on the event on which $\widehat w_T$ is an interior maximizer with $\|\widehat w_T-w_0\|_2<1$ and
$A_T\succ0$.  This event has probability tending to one by the preceding argument.
Since $\Theta$ is convex, the line segment
\eqs*{
w_s=w_0+s(\widehat w_T-w_0), \qquad 0\le s\le1,
}
is contained in $\Theta$ and in the unit ball around $w_0$.  On this event the first-order condition gives
$S_T(\widehat w_T)=0$.  The score derivative is $\nabla S_T(w)=-I_T(w)$, so
the fundamental theorem of calculus along the segment gives
\eqs*{
0 &=S_T(\widehat w_T) \\
&=S_T(w_0)+\int_0^1\nabla S_T(w_s)(\widehat w_T-w_0)ds \\
&=S_T(w_0)-\left(\int_0^1 I_T(w_s)ds\right)(\widehat w_T-w_0).
}
Thus, by the definition of $\bar I_T$,
\eqs*{
S_T(w_0)=\bar I_T(\widehat w_T-w_0).
}
Multiplying this identity by $A_T^{-1/2}$ and inserting
$I_d=A_T^{-1/2}A_T^{1/2}$ before the parameter error yields
\eqs*{
A_T^{-1/2}S_T(w_0) =A_T^{-1/2}\bar I_TA_T^{-1/2}A_T^{1/2}(\widehat w_T-w_0) =H_T\zeta_T,
}
which is the first part of~\eqref{eq:lin-identity}.

It remains to record why $H_T$ is uniformly nonsingular.  The local lower bound in Lemma~\ref{lem:logistic-bounds} and the bound
$q_t(w)\le1/4$ imply, for every $w$ with $\|w-w_0\|_2\le1$,
\eqs*{
\underline qG_T\preceq I_T(w)\preceq \frac14G_T, \qquad \underline qG_T\preceq A_T\preceq \frac14G_T.
}
The upper bound on $A_T$ gives $G_T\succeq4A_T$, and hence
\eqs*{
I_T(w)\succeq \underline qG_T\succeq4\underline qA_T \qquad\text{for all }w\text{ with }\|w-w_0\|_2\le1.
}
Averaging this inequality over the segment gives
$\bar I_T\succeq4\underline qA_T$.  After conjugation by $A_T^{-1/2}$,
\eqs*{
H_T=A_T^{-1/2}\bar I_TA_T^{-1/2}\succeq4\underline qI_d.
}
Therefore $H_T$ is invertible on the event under consideration and
$\|H_T^{-1}\|_{\op}\le(4\underline q)^{-1}$.

By assumption, $A_T^{-1/2}S_T(w_0)=O_p(1)$.  From the identity
just proved,
\eqs*{
\zeta_T=H_T^{-1}A_T^{-1/2}S_T(w_0),
}
and the deterministic bound on $\|H_T^{-1}\|_{\op}$ gives
\eqs*{
\|\zeta_T\|_2 \le (4\underline q)^{-1}\|A_T^{-1/2}S_T(w_0)\|_2 =O_p(1).
}
Thus the estimated parameter lies, in the $A_T$-metric, inside a fixed-radius
ball around $w_0$ with arbitrarily large probability.

We next show that this ball is small enough for the local Hessian stability
lemma to control the averaged Hessian.  Fix $\varepsilon>0$.  Since
$\zeta_T=O_p(1)$, choose $M<\infty$ such that
\eqs*{
\Prob(\|\zeta_T\|_2\le M)\ge1-\varepsilon
}
for all sufficiently large $T$.  On the event $\{\|\zeta_T\|_2\le M\}$,
every point on the segment satisfies
\eqs*{
\|A_T^{1/2}(w_s-w_0)\|_2 =s\|A_T^{1/2}(\widehat w_T-w_0)\|_2 =s\|\zeta_T\|_2 \le M.
}
Define the corresponding local stability modulus
\eqs*{
\Delta_T(M) =\sup_{\substack{w\in\Theta:\\ \|A_T^{1/2}(w-w_0)\|_2\le M}} \|A_T^{-1/2}(I_T(w)-A_T)A_T^{-1/2}\|_{\op}.
}
Because $\lambda_{\min}(A_T)\pto\infty$, Lemma~\ref{lem:local-hessian-stability}
applies and gives $\Delta_T(M)\pto0$.

On $\{\|\zeta_T\|_2\le M\}$,
\eqs*{
\|H_T-I_d\|_{\op} &=\left\|\int_0^1 A_T^{-1/2}(I_T(w_s)-A_T)A_T^{-1/2}ds\right\|_{\op} \\
&\le\int_0^1 \|A_T^{-1/2}(I_T(w_s)-A_T)A_T^{-1/2}\|_{\op}ds \\
&\le\Delta_T(M).
}
Consequently, for every $\delta>0$,
\eqs*{
\Prob(\|H_T-I_d\|_{\op}>\delta) &\le\Prob(\|\zeta_T\|_2>M)+\Prob(\Delta_T(M)>\delta) \\
&\le\varepsilon+o(1).
}
Since $\varepsilon$ is arbitrary, $H_T\pto I_d$.

Finally, $H_T\pto I_d$ and the uniform lower eigenvalue bound imply
$H_T^{-1}=I_d+o_p(1)$.  Returning once more to
$\zeta_T=H_T^{-1}A_T^{-1/2}S_T(w_0)$, we obtain
\eqs*{
\zeta_T &=(I_d+o_p(1))A_T^{-1/2}S_T(w_0) =A_T^{-1/2}S_T(w_0)+o_p(1),
}
where the last step uses $A_T^{-1/2}S_T(w_0)=O_p(1)$.  This proves
the linearization~\eqref{eq:linearization}.
\end{proof}

\begin{lemma}[Feasible normalizer]
\label{lem:feasible-normalizer}
Suppose $\lambda_{\min}(A_T)\pto\infty$.  If $\|A_T^{1/2}(\widehat w_T-w_0)\|_2=O_p(1)$, then
\eqs*{
A_T^{-1/2}I_T(\widehat w_T)A_T^{-1/2}\pto I_d.
}
\end{lemma}

\begin{proof}
The proof is a direct application of Lemma~\ref{lem:local-hessian-stability}
but evaluated at the random point $\widehat w_T$ rather than averaged along
the segment.  Write
\eqs*{
A_T^{-1/2}I_T(\widehat w_T)A_T^{-1/2}-I_d =A_T^{-1/2}(I_T(\widehat w_T)-A_T)A_T^{-1/2}
}
Writing $\zeta_T=A_T^{1/2}(\widehat w_T-w_0)$, fix $\varepsilon>0$ and choose
$M<\infty$ such that
\eqs*{
\Prob(\|\zeta_T\|_2\le M)\ge1-\varepsilon
}
for all sufficiently large $T$. This is possible since $\zeta_T =O_p(1)$.

On the event $\{\|\zeta_T\|_2\le M\}$, the estimator itself belongs to the range used in Lemma~\ref{lem:local-hessian-stability}:
\eqs*{
\|A_T^{1/2}(\widehat w_T-w_0)\|_2=\|\zeta_T\|_2\le M.
}
Then for this fixed $M$, Lemma~\ref{lem:local-hessian-stability} indicates
\eqs*{
\Delta_T(M) =\sup_{\substack{w\in\Theta:\\ \|A_T^{1/2}(w-w_0)\|_2\le M}} \|A_T^{-1/2}(I_T(w)-A_T)A_T^{-1/2}\|_{\op} \pto 0.
}
Note that on $\{\|\zeta_T\|_2\le M\}$,
\eqs*{
\|A_T^{-1/2}I_T(\widehat w_T)A_T^{-1/2}-I_d\|_{\op} \le\Delta_T(M).
}
As such, for every $\delta>0$,
\eqs*{
\Prob(\|A_T^{-1/2}I_T(\widehat w_T)A_T^{-1/2}-I_d\|_{\op}>\delta) &\le \Prob(\|\zeta_T\|_2>M)+\Prob(\Delta_T(M)>\delta) \\
&\le \varepsilon+o(1).
}
Letting $\varepsilon$ be arbitrary gives
$A_T^{-1/2}I_T(\widehat w_T)A_T^{-1/2}\pto I_d$.
\end{proof}

%% file: appendix/03_proof_lemmas_information_and_consistency.tex

\section{Proofs for Section~\texorpdfstring{\lowercase{\ref{sec:assumptions}}}{\ref{sec:assumptions}}}
\label{app:info-consistency-proofs}

Recall the order in which information is revealed at round $t$,
\eqs*{
\mathcal F_{t-1}\subseteq\mathcal P_t\subseteq\mathcal G_t\subseteq\mathcal F_t.
}
Here $\mathcal F_{t-1}$ contains the previous observations, $\mathcal P_t$ additionally reveals the current pool, $\mathcal G_t$ additionally reveals the selected feature $X_t$, and $\mathcal F_t$ additionally reveals its label $Y_t$. The sampling distribution $\pi_t$ is $\mathcal P_t$-measurable, whereas the sampled feature $X_t$ is $\mathcal G_t$-measurable and need not be $\mathcal P_t$-measurable.

For the proof of Lemma~\ref{lem:info-growth}, $\mathcal F_t$ also includes the choice of exploration through round $t$, with the conditional sampling law given $\mathcal P_t$ in Assumption~\ref{ass:exploration} unchanged. We use the interleaved filtration $\mathcal F_0\subseteq\mathcal P_1\subseteq\mathcal F_1\subseteq\mathcal P_2\subseteq\cdots$, with zero matrix increments at pool-revelation steps. For the proof of Lemma~\ref{lem:consistency}, we use $\mathcal F_0\subseteq\mathcal G_1\subseteq\mathcal F_1\subseteq\mathcal G_2\subseteq\cdots$, with zero score increments at feature-selection steps. Thus $X_t$ is measurable immediately before the corresponding score increment.

\subsection{Proof of Lemma~\ref{lem:info-growth}}
\begin{proof}
We apply \citet[Corollary 4.2]{tropp2011matrixmartingales} to find the tail bound of the minimum eigenvalue.
For the conditions, we check the martingale increments and their predictable quadratic variation.  Let
$E_t$ denote the indicator that the exploration component is selected at round $t$, and define
\eqs*{
Z_t := E_t X_tX_t^\top, \qquad \bar Z_t := \E[Z_t\mid\mathcal P_t] = \rho_t\sum_{j=1}^m \nu_{t,j}x_{t,j}x_{t,j}^\top, \qquad D_t := \bar Z_t-Z_t.
}
Then $(D_t)$ is an adapted sequence of self-adjoint matrices satisfying $\E[D_t\mid\mathcal P_t]=0$.
Moreover, since $Z_t\succeq0$ and $\bar Z_t\preceq \rho_tK^2I_d\preceq K^2I_d$, $D_t\preceq \bar Z_t\preceq K^2I_d$ and hence $\lambda_{\max}(D_t)\le K^2$.
Thus the increment condition in \citet[Corollary 4.2]{tropp2011matrixmartingales} holds with $R=K^2$.

Next, let $W_T := \sum_{t=1}^T \E[D_t^2\mid\mathcal P_t]$ be the predictable quadratic variation.
Note that
\eqs*{
Z_t^2 & =E_t^2(X_t X_t^{\top})^2 =E_t X_t(X_t^{\top} X_t) X_t^{\top} \\
& =\|X_t\|_2^2 E_t X_t X_t^{\top} =\|X_t\|_2^2 Z_t \preceq K^2 Z_t .
}
Since $\bar Z_t^2 \succeq 0$,
\eqs*{
W_T &= \sum_{t=1}^T (\E[Z_t^2\mid\mathcal P_t]-\bar Z_t^2) \preceq \sum_{t=1}^T \E[Z_t^2\mid\mathcal P_t] \\
& \preceq K^2\sum_{t=1}^T \bar Z_t \preceq K^4\left(\sum_{t=1}^T\rho_t\right) I_d .
}
Therefore $\|W_T\|_{\op}\le K^4\sum_{t=1}^T\rho_t$ almost surely.

It remains to relate the martingale deviation to the minimum eigenvalue. By Assumption~\ref{ass:exploration} and $\rho_t\ge\rho_T$ for $t\le T$,
\eqs*{
\sum_{t=1}^T \bar Z_t = \sum_{t=1}^T\rho_t \sum_{j=1}^m\nu_{t,j}x_{t,j}x_{t,j}^\top \succeq \rho_T\kappa L \left\lfloor\frac{T}{L}\right\rfloor I_d .
}
If $\lambda_{\min}(\sum_{t=1}^T Z_t)\le \kappa L\lfloor T/L\rfloor\rho_T/2$, then by Weyl's inequality,
\eqs*{
\lambda_{\max}\left(\sum_{t=1}^T D_t\right) &= \lambda_{\max}\left(\sum_{t=1}^T \bar Z_t-\sum_{t=1}^T Z_t \right) \\
&\ge \lambda_{\min}\left(\sum_{t=1}^T \bar Z_t \right) - \lambda_{\min}\left(\sum_{t=1}^T Z_t \right) \ge \frac{\kappa L\lfloor T/L\rfloor\rho_T}{2}.
}
This implies
\eqs*{
\left\{\lambda_{\min }\left(\sum_t Z_t\right) \leq \frac{ \kappa L\lfloor T/L\rfloor\rho_T}{2}\right\} \subseteq\left\{\lambda_{\max }\left(\sum_t D_t\right) \geq \frac{ \kappa L\lfloor T/L\rfloor\rho_T}{2}\right\}
}
Applying \citet[Corollary 4.2]{tropp2011matrixmartingales} with $t=\kappa L\lfloor T/L\rfloor\rho_T/2$, $R=K^2$, and
$\sigma^2=K^4\sum_{t=1}^T\rho_t$ gives
\eqs*{
\Prob\left(\lambda_{\min}\left(\sum_{t=1}^T Z_t\right) \le \frac{\kappa L\lfloor T/L\rfloor\rho_T}{2} \right) &\le \Prob\left(\lambda_{\max}\left(\sum_{t=1}^T D_t\right) \ge \frac{\kappa L\lfloor T/L\rfloor\rho_T}{2} \right) \\
&\le d\exp\left(-\frac{ \kappa^2L^2\lfloor T/L\rfloor^2\rho_T^2 }{ 8K^4\sum_{t=1}^T\rho_t +\frac{4}{3}K^2\kappa L\lfloor T/L\rfloor\rho_T } \right).
}
For all sufficiently large $T$, $L\lfloor T/L\rfloor\ge T/2$. Also, $\sum_{t=1}^T\rho_t=O(T\rho_T)$ by Assumption~\ref{ass:exploration}.
Therefore,
\eqs*{
\Prob\left(\lambda_{\min}\left(\sum_{t=1}^T Z_t\right) \le \frac{\kappa L\lfloor T/L\rfloor\rho_T}{2} \right) \le d\exp(-c_0T\rho_T),
}
for some constant $c_0>0$.  Since $T\rho_T\to\infty$, the right-hand
side converges to zero.

Finally, $G_T\succeq\sum_{t=1}^TZ_t$ and $\kappa L\lfloor T/L\rfloor\rho_T/2 \ge(\kappa/4)T\rho_T$ for all sufficiently large $T$.
Moreover,
$q_t(w_0)\ge\underline q$ for every $t$, and hence
\eqs*{
I_T(w_0) = \sum_{t=1}^T q_t(w_0)X_tX_t^\top \succeq \underline q G_T.
}
Then
\eqs*{
\Prob\left(\lambda_{\min}(G_T) \le \frac{\kappa L\lfloor T/L\rfloor\rho_T}{2} \right) &\le d\exp\left(-\frac{(\kappa L\lfloor T/L\rfloor\rho_T)^2} {8K^4\sum_{t=1}^T\rho_t+\frac{4}{3}K^2\kappa L\lfloor T/L\rfloor\rho_T} \right), \\
\Prob\left(\lambda_{\min}(I_T(w_0)) \le \frac{\underline q\kappa L\lfloor T/L\rfloor\rho_T}{2} \right) &\le d\exp\left(-\frac{(\kappa L\lfloor T/L\rfloor\rho_T)^2} {8K^4\sum_{t=1}^T\rho_t+\frac{4}{3}K^2\kappa L\lfloor T/L\rfloor\rho_T} \right).
}
Therefore, for all sufficiently large $T$, with probability tending to one,
\eqs*{
\lambda_{\min}(G_T)\ge \frac{\kappa}{4}T\rho_T, \qquad \lambda_{\min}(I_T(w_0)) \ge \frac{\underline q\kappa}{4}T\rho_T.
}
This proves the claimed information growth.
\end{proof}

\subsection{Proof of Lemma~\ref{lem:consistency}}
\label{app:proof-consistency}

\begin{proof}
\textbf{Step 1: Local curvature.}
The local constant $\underline q$ defined in Appendix~\ref{app:auxiliary} is strictly positive.
Consequently, whenever $\|w-w_0\|_2\le1$, $|X_t^\top w|\le K(\|w_0\|_2+1)$ and hence $I_T(w)\succeq\underline qG_T$.

\textbf{Step 2: Score bound.}
We first control the score by applying \citet[Theorem~3]{abbasi2011online} for the conditionally sub-Gaussian process. 

Conditional on $\mathcal G_t$, $Y_t-p_t(w_0)$ has mean zero and takes values in an interval of length one. Hence Hoeffding's lemma shows the process is sub-Gaussian:
\eqs*{
\E[\exp(\lambda(Y_t-p_t(w_0))) \mid\mathcal G_t] \le \exp(\lambda^2/8), \qquad \lambda\in\mathbb R.
}

Set $\widetilde G_T=I_d+G_T$.  Then for every $\delta\in(0,1)$, with
probability at least $1-\delta$,
\eqs*{
\|S_T(w_0)\|_{\widetilde G_T^{-1}}^2 \le \frac12\log\left(\frac{\det(\widetilde G_T)^{1/2}}{\delta} \right).
}
Write the eigenvalues of $\widetilde G_T$ as $\lambda_1, \dots, \lambda_d$.
The arithmetic--geometric mean inequality and $\tr(G_T)\le TK^2$ give
\eqs*{
\det(\widetilde G_T) = \prod_{j=1}^d \lambda_j \le \left(\frac1d \sum_{j=1}^d \lambda_j \right)^d = \left(\frac{\tr(\widetilde G_T)}{d} \right)^d \le \left(1+\frac{TK^2}{d}\right)^d.
}
As such, 
\eqs{
\label{eq:Abbasi-bound}
\Prob\left(\|S_T(w_0)\|_{\widetilde G_T^{-1}}^2 > \frac d4\log\left(1+\frac{TK^2}{d}\right) +\frac12\log\left(\frac1\delta\right) \right) \le\delta.
}
In particular,
$\|S_T(w_0)\|_{\widetilde G_T^{-1}}=O_p(\sqrt{\log T})$ because $d$ is
fixed.

\textbf{Step 3: MLE localization and existence.}
By Lemma~\ref{lem:info-growth}, the event $\lambda_{\min}(G_T)\ge1$ holds with probability tending to one and hence $\widetilde G_T\preceq2G_T$.  
Hence, for every $h\in\mathbb R^d$,
\eqs*{
S_T(w_0)^\top h &= \big(\widetilde{G}_T^{-1 / 2} S_T(w_0)\big)^{\top}\big(\widetilde{G}_T^{1 / 2} h\big)\\
&\le \|S_T(w_0)\|_{\widetilde G_T^{-1}} \|h\|_{\widetilde G_T} \\
&\le \sqrt2 \|S_T(w_0)\|_{\widetilde G_T^{-1}} \|h\|_{G_T}.
}
For $\|h\|_2=1$, the segment $w_0+sh$, $s\in[0,1]$, remains in the
unit ball around $w_0$.  Taylor's formula with integral remainder and the
local bound $I_T(w_0+sh)\succeq\underline qG_T$ therefore give
\eqs*{
L_T(w_0+h)-L_T(w_0) &=S_T(w_0)^\top h -\int_0^1(1-s) h^\top I_T(w_0+sh)hds \\
&\le \|h\|_{G_T} \left(\sqrt2\|S_T(w_0)\|_{\widetilde G_T^{-1}} -\frac{\underline q}{2}\|h\|_{G_T} \right) \\
&\le \|h\|_{G_T} \left(\sqrt2\|S_T(w_0)\|_{\widetilde G_T^{-1}} -\frac{\underline q}{2} \sqrt{\lambda_{\min}(G_T)} \right).
}
The last inequality holds because $h^{\top} G_T h \geq \lambda_{\min }(G_T)\|h\|_2^2$.

Lemma~\ref{lem:info-growth} and the score bound of Step~2 imply
\eqs*{
\frac{ \|S_T(w_0)\|_{\widetilde G_T^{-1}} }{ \sqrt{\lambda_{\min}(G_T)} } =O_p\left(\sqrt{\frac{\log T}{T\rho_T}} \right) =o_p(1).
}
It follows that, with probability tending to one,
\eqs{
\label{eq:unit-ball-likelihood-inequality}
L_T(w_0+h)<L_T(w_0),\qquad \forall h,\quad \|h\|_2 = 1.
}

Now we show that no point outside the closed unit ball around $w_0$ can have likelihood at least $L_T(w_0)$.  
Let $w$ be outside the unit ball of $w_0$, and define $r := \|w-w_0\|_2>1$.
Consider an interpolation point $w' := (1 - \frac1r) w_0 + \frac1r w$, such that it lies on the surface of the unit ball around $w_0$:
\eqs*{
\|w' - w_0\|_2 = \frac1r \|w - w_0\|_2 = 1.
}
By the concavity of $L_T$,
\eqs*{
L_T ( w') \ge \left(1-\frac1r \right)L_T(w_0) +\frac1r L_T(w).
}
So if $L_T(w) \ge L_T (w_0)$, then $L_T(w') \ge L_T(w_0)$ contradicts inequality \eqref{eq:unit-ball-likelihood-inequality}.

Since $L_T$ is continuous, it attains its maximum on the closed unit ball, and the strict boundary inequality places every global maximizer in its interior.  This proves existence of a finite maximizer with probability tending to one.

\textbf{Step 4: Rate.}
Let $h_T=\widehat w_T-w_0$ on this event.  Since $\|h_T\|_2<1$, the segment $w_0+sh_T$ remains in the same unit ball.
Using $L_T(\widehat w_T)\ge L_T(w_0)$ and repeating the preceding Taylor
argument gives
\eqs*{
0 &\le L_T(\widehat w_T)-L_T(w_0) \\
&\le S_T(w_0)^\top h_T -\frac{\underline q}{2}\|h_T\|_{G_T}^2 \\
&\le \sqrt2 \|S_T(w_0)\|_{\widetilde G_T^{-1}} \|h_T\|_{G_T} -\frac{\underline q}{2}\|h_T\|_{G_T}^2.
}
The desired bound is immediate when $h_T=0$.  Otherwise, dividing by
$\|h_T\|_{G_T}$ and then using
$\|h_T\|_{G_T}\ge
\sqrt{\lambda_{\min}(G_T)}\|h_T\|_2$ yields
\eqs*{
\|\widehat w_T-w_0\|_2 \le \frac{2\sqrt2}{ \underline q\sqrt{\lambda_{\min}(G_T)} } \|S_T(w_0)\|_{\widetilde G_T^{-1}}.
}
Combining this bound with Lemma~\ref{lem:info-growth} and \eqref{eq:Abbasi-bound} shows that
for every fixed $\delta\in(0,1)$ and all sufficiently large $T$,
\eqs*{
\Prob \left(\|\widehat w_T-w_0\|_2 \le \frac{4\sqrt2}{\underline q\sqrt{\kappa T\rho_T}} \left(\frac d4\log\left(1+\frac{TK^2}{d}\right) +\frac12\log\left(\frac1\delta\right) \right)^{1/2}\right) \ge 1-\delta -d\exp(-c_0T\rho_T).
}
Here $c_0>0$ is the constant from the proof of Lemma~\ref{lem:info-growth}.
This proves $\|\widehat w_T-w_0\|_2 =O_p(\sqrt{\log T/(T\rho_T)})=o_p(1)$.

\textbf{Step 5: Uniqueness.} 
Lemma~\ref{lem:info-growth} gives $G_T\succ0$ with probability tending to one.  
On this event, for every $w\in\mathbb R^d$ and every nonzero $v\in\mathbb R^d$,
\eqs*{
v^\top I_T(w)v =\sum_{t=1}^Tq_t(w)(v^\top X_t)^2 >0,
}
because each $q_t(w)$ is strictly positive and $v^\top G_Tv=\sum_{t=1}^T(v^\top X_t)^2>0$.  
Hence $L_T$ is strictly concave on $\mathbb R^d$, so the finite maximizer is unique.  
Since the optimization is unconstrained and $L_T$ is differentiable, first-order optimality gives $S_T(\widehat w_T)=0$.
\end{proof}

%% file: appendix/04_two_stage_proof.tex
\section{Two-Stage Active Learning and Asymptotic Normality}
\label{app:two-stage-proofs}

This appendix proves Theorem~\ref{thm:wald-validity} and Corollary~\ref{cor:two-stage-ci} and establishes the joint Wald test in Corollary~\ref{cor:joint-wald}.
Let $\tau_T<T$ be a first-stage length, and split the realized information and score into a first-stage block and a second-stage block,
\eqs{
A_T^0 &:= \sum_{t\le\tau_T}q_t^\star X_tX_t^\top, \qquad
A_T^+ &:= \sum_{t>\tau_T}q_t^\star X_tX_t^\top,
\label{eq:stage-split}
}
with $A_T = A_T^0+A_T^+$, and analogously $S_T(w_0)=S_T^0(w_0)+S_T^+(w_0)$.

Let $\mathrm{BL}_1(\mathbb{R}^d)=\{f: \mathbb{R}^d \rightarrow[-1,1]:|f(x)-f(y)| \leq\|x-y\|_2 \text { for all } x, y \}$. For probability measures $P$ and $Q$ on $\mathbb{R}^d$, the bounded-Lipschitz distance is
\eqs*{
    d_{\mathrm{BL}}(P, Q)=\sup _{f \in \mathrm{BL}_1(\mathbb{R}^d)}\left|\int f d P-\int f d Q\right|.
    }
The bounded-Lipschitz metric metrizes weak convergence of probability measures on $\mathbb R^d$ \citep[Lemma~2.4]{bucher2019note}.

If $\mathcal L(Y_T\mid\mathcal D_T)$ merges with $N(m_T,I_d)$ and $\|m_T\|_2=O_p(1)$, then $Y_T=O_p(1)$.

\subsection{Auxiliary lemmas on conditional limits}

\begin{lemma}[Conditional perturbations preserve merging]
\label{lem:conditional-slutsky}
Let $Y_T$ be random vectors and $Q_T$ random probability laws with $d_{\BL}\big(\mathcal L(Y_T\mid\mathcal D_T),Q_T\big)\pto0$.  
\begin{enumerate}
    \item If $R_T=o_p(1)$, then $d_{\BL}\big(\mathcal L(Y_T+R_T\mid\mathcal D_T),Q_T\big)\pto0$.
    \item If, in addition, $Y_T=O_p(1)$ and $M_T=I_d+o_p(1)$ is a random matrix of compatible dimension, then $d_{\BL}\big(\mathcal L(M_TY_T\mid\mathcal D_T),Q_T\big)\pto0$.
    \item If $Q_T=Q$ is a fixed deterministic law and $g:\mathbb R^d\to\mathbb R^k$ is a Borel map whose discontinuity set has $Q$-measure zero, then $d_{\BL}\big(\mathcal L(g(Y_T)\mid\mathcal D_T),Q\circ g^{-1}\big)\pto0$.
\end{enumerate}
\end{lemma}

\begin{proof}
For any $f$ with $\|f\|_\infty\le1$ and Lipschitz constant at most one,
\eqs*{
\big|\E\big(f(Y_T+R_T)-f(Y_T)\mid\mathcal D_T\big)\big|\le\E\big(\min(\|R_T\|_2,2)\mid\mathcal D_T\big).
}
Since $\min(\|R_T\|_2,2)\pto0$ and is bounded, Markov's inequality gives $\E\big(\min(\|R_T\|_2,2)\mid\mathcal D_T\big)\pto0$, proving the additive assertion.  For the multiplicative assertion apply the additive one with $R_T=(M_T-I_d)Y_T$, which is $o_p(1)$ because $M_T-I_d=o_p(1)$ and $Y_T=O_p(1)$.  For the final statement, every subsequence admits a further subsequence along which $\mathcal L(Y_T\mid\mathcal D_T)$ converges weakly to $Q$ almost surely. The continuous mapping theorem then gives weak convergence of the transformed conditional laws to $Q\circ g^{-1}$ almost surely along that subsequence. The subsequence criterion yields the asserted convergence in probability.
\end{proof}

\begin{lemma}[Conditional projections preserve isotropic Gaussian merging]
\label{lem:conditional-projection}
Let $Y_T\in\R^d$ and let $m_T$ be $\mathcal D_T$-measurable with $\|m_T\|_2=O_p(1)$, and suppose $d_{\BL}\big(\mathcal L(Y_T\mid\mathcal D_T),N(m_T,I_d)\big)\pto0$.  Let $U_T\in\R^{q\times d}$ be $\mathcal D_T$-measurable with $U_TU_T^\top=I_q$ with probability tending to one.  Then 
\eqs*{
d_{\BL}\big(\mathcal L(U_TY_T\mid\mathcal D_T),N(U_Tm_T,I_q)\big)\pto0.
}
\end{lemma}

\begin{proof}
On the event $U_TU_T^\top=I_q$, if $X\sim N(m_T,I_d)$ conditionally on $\mathcal D_T$ then $U_TX\sim N(U_Tm_T,I_q)$.  For any $f:\R^q\to\R$ with $\|f\|_{\BL}\le1$, the map $x\mapsto f(U_Tx)$ has sup-norm at most one and Lipschitz constant at most $\|U_T\|_{\op}=1$, so
\eqs*{
\big|\E\big(f(U_TY_T)\mid\mathcal D_T\big)-\E_{V\sim N(U_Tm_T,I_q)}f(V)\big|\le d_{\BL}\big(\mathcal L(Y_T\mid\mathcal D_T),N(m_T,I_d)\big).
}
Taking the supremum over $f$ proves the claim on this event, whose complement has probability tending to zero.
\end{proof}

\begin{lemma}[Conditional multivariate Lindeberg--Feller theorem]
\label{lem:conditional-clt}
For each $T$, let $\mathcal I_T$ be a finite index set. Let $(\xi_{t,T})_{t\in\mathcal I_T}$ be $\mathbb R^d$-valued random vectors that are conditionally independent given $\mathcal D_T$ and satisfy $\E[\xi_{t,T}\mid\mathcal D_T]=0$.

Define $\Sigma_T := \sum_{t\in\mathcal I_T} \E[\xi_{t,T}\xi_{t,T}^{\top}\mid\mathcal D_T]$
and suppose that, for a deterministic positive semidefinite matrix $\Sigma$,
\eqs*{
\|\Sigma_T-\Sigma\|_{\op}\pto0,
}
and that there exists a nonnegative $\mathcal D_T$-measurable random
variable $\varrho_T$ such that
\eqs*{
\max_{t\in\mathcal I_T}\|\xi_{t,T}\|_2\le \varrho_T \quad\text{a.s.}, \qquad \varrho_T\pto0.
}
Then,
\eqs*{
d_{\BL} \left(\mathcal L \Big(\sum_{t\in\mathcal I_T}\xi_{t,T} \mid \mathcal D_T \Big), N(0,\Sigma) \right) \pto0.
}
\end{lemma}

\begin{proof}
Write $Z_T := d_{\BL} ( \mathcal L (\sum_{t\in\mathcal I_T} \xi_{t,T} \mid \mathcal D_T ), N(0,\Sigma))$.
Take an arbitrary subsequence $(T_k)$. 
Since $\varrho_T\pto0$ and $\Sigma_T\pto\Sigma$ we may pass to a further subsequence, along which $\varrho_{T_k}\to0$ and $\Sigma_{T_k}\to\Sigma$ almost surely.

Fix a realization in the corresponding probability-one event. Under
the regular conditional law given $\mathcal D_{T_k}$, the vectors
$(\xi_{t,T_k})_{t\in\mathcal I_{T_k}}$ form an independent centered
triangular array, with covariance sum
\eqs*{
\sum_{t\in\mathcal I_{T_k}} \E[\xi_{t,T_k}\xi_{t,T_k}^{\top} \mid \mathcal D_{T_k}] = \Sigma_{T_k} \to \Sigma.
}
Moreover, for every $\varepsilon>0$, the bound $\max_{t\in\mathcal I_{T_k}}\|\xi_{t,T_k}\|_2 \le \varrho_{T_k}\to0$ implies that, for all sufficiently large $k$,
\eqs*{
\sum_{t\in\mathcal I_{T_k}} \E[\|\xi_{t,T_k}\|_2^2 \1\{\|\xi_{t,T_k}\|_2>\varepsilon\} \mid \mathcal D_{T_k}] =0.
}
Thus the conditional array satisfies the multivariate
Lindeberg--Feller theorem
\citep{vandervaart1998asymptotic}, and hence
\eqs*{
\mathcal L \Big(\sum_{t\in\mathcal I_{T_k}}\xi_{t,T_k} \mid \mathcal D_{T_k} \Big) \dto N(0,\Sigma)
}
almost surely along the further subsequence. 
Since $d_{\BL}$ metrizes weak convergence on $\mathbb R^d$, $Z_{T_k}\to0$ almost surely along that subsequence.

Since every subsequence admits a further subsequence along which
$Z_T\to0$ almost surely, it follows that $Z_T\pto 0$.
\end{proof}

\subsection{First-stage negligibility and the conditional score CLT}

\begin{lemma}[First-stage score and information are negligible]
\label{lem:first-stage-negligible}
Under Assumption~\ref{ass:info-growth},
\eqs*{
A_T^{-1/2}S_T^0(w_0)=o_p(1).
}
Furthermore,
\eqs*{
\|A_T^{-1/2}A_T^0A_T^{-1/2}\|_{\op}=o_p(1),\qquad A_T^{-1/2}A_T^+A_T^{-1/2}=I_d+o_p(1).
}
\end{lemma}

\begin{proof}
Since $\|X_t\|_2\le K$ and $|Y_t-p_t(w_0)|\le1$, the first-stage score is a sum of bounded martingale differences in fixed dimension, so
\eqs*{
\E \|S_T^0(w_0)\|_2^2 = \sum_{t \le \tau_T} \E[\|X_t\|_2^2 |Y_t-p_t(w_0)|^2] \le K^2 \tau_T.
}
Hence, by Markov's inequality,
\eqs*{
\Prob(\|S_T^0(w_0)\|_2 > M \sqrt{\tau_T}) \le \frac{\E \|S_T^0(w_0)\|_2^2}{M^2 \tau_T} \le \frac{K^2}{M^2} \implies \|S_T^0(w_0)\|_2 = O_p(\sqrt{\tau_T}).
}
On an event $\{A_T\succ0\}$,
\eqs*{
\|A_T^{-1/2}S_T^0(w_0)\|_2\le\lambda_T^{-1/2}\|S_T^0(w_0)\|_2=O_p\big(\sqrt{\tau_T/\lambda_T}\big)=o_p(1)
}
by Assumption~\ref{ass:info-growth}.

Since $q_t^\star\le1/4$ and $\|X_t\|_2\le K$, $\|A_T^0\|_{\op}\le\tfrac14\sum_{t\le\tau_T}\|X_tX_t^\top\|_{\op}\le\tfrac14K^2\tau_T$, so
\eqs*{
\|A_T^{-1/2}A_T^0A_T^{-1/2}\|_{\op} &\le \|A_T^{-1/2}\|_{\op}^2\|A_T^0\|_{\op} 
=\frac{\|A_T^0\|_{\op}}{\lambda_{\min}(A_T)} \\
&\le\frac{K^2\tau_T}{4\lambda_T}=o_p(1).
}
The second claim follows from $A_T^+=A_T-A_T^0$.
\end{proof}

\subsection{Proof of the Wald validity theorem and its corollaries}

\begin{lemma}[Conditional score CLT]
\label{lem:conditional-score-clt}
Under Assumptions~\ref{ass:info-growth} and~\ref{ass:two-stage},
\eqs*{
d_{\BL}\Big(\mathcal L\big(A_T^{-1/2}S_T(w_0)\mid\mathcal D_T\big),N(0,I_d)\Big)\pto0.
}
In particular $A_T^{-1/2}S_T(w_0)=O_p(1)$.
\end{lemma}

\begin{proof}
Consider first the second-stage score.  Conditional on $\mathcal D_T$ the vectors $X_t$ and the matrix $A_T^{-1/2}$ are fixed, and
\eqs*{
X_{t,T}:=A_T^{-1/2}X_t\big(Y_t-p_t(w_0)\big),\qquad t>\tau_T,
}
are conditionally independent and conditionally mean-zero (Assumption~\ref{ass:two-stage}).
Indeed, under Assumption~\ref{ass:two-stage} the joint law of the path factorizes as $\prod_{t=1}^T \Prob(\mathcal X_t\mid\mathcal D_{t-1})\,\pi_t(X_t\mid\mathcal D_{t-1},\mathcal X_t)\,\Prob(Y_t\mid X_t)$, and for $t>\tau_T$ the label $Y_t$ enters only through the last factor, so conditionally on $\mathcal D_T$ the second-stage labels are independent with $\Prob(Y_t=1\mid\mathcal D_T)=\sigmoid(X_t^\top w_0)$.
Their conditional covariance sum is
\eqs*{
\Sigma_T^+:=\sum_{t>\tau_T}\E[X_{t,T}X_{t,T}^\top\mid\mathcal D_T]=A_T^{-1/2}A_T^+A_T^{-1/2}=I_d+o_p(1)
}
by Lemma~\ref{lem:first-stage-negligible}, where $\tr(\Sigma_T^+)=d+o_p(1)=O_p(1)$.  The $\mathcal D_T$-measurable envelope $K\lambda_T^{-1/2}$ satisfies
\eqs*{
\max_{t>\tau_T}\|X_{t,T}\|_2\le\max_{t>\tau_T}\|A_T^{-1/2}X_t\|_2\le K\lambda_T^{-1/2}=o_p(1),
}
since $\|A_T^{-1/2}X_t\|_2^2=X_t^\top A_T^{-1}X_t\le K^2\lambda_T^{-1}$.  Lemma~\ref{lem:conditional-clt} then gives $d_{\BL}\big(\mathcal L(A_T^{-1/2}S_T^+(w_0)\mid\mathcal D_T),N(0,I_d)\big)\pto0$.  The first-stage term $A_T^{-1/2}S_T^0(w_0)=o_p(1)$ by Lemma~\ref{lem:first-stage-negligible}, so adding it via Lemma~\ref{lem:conditional-slutsky} proves the claim for the full score.  Conditional merging with $N(0,I_d)$ forces $A_T^{-1/2}S_T(w_0)=O_p(1)$.
\end{proof}

\begin{proof}[Proof of Theorem~\ref{thm:wald-validity}]
By Lemma~\ref{lem:conditional-score-clt}, $A_T^{-1/2}S_T(w_0)=O_p(1)$. Together with $\lambda_T\pto\infty$ (Assumption~\ref{ass:info-growth}) this is exactly the hypothesis of the self-normalized linearization Lemma~\ref{lem:self-normalized-linearization}, which gives existence of a unique interior maximizer with probability tending to one and yields
\eqs{
\label{eq:two-stage-lin}
\zeta_T=A_T^{1/2}(\widehat w_T-w_0)=A_T^{-1/2}S_T(w_0)+R_T,\qquad R_T=o_p(1),
}
and the localization $\|\zeta_T\|_2=O_p(1)$.  Applying the conditional score CLT (Lemma~\ref{lem:conditional-score-clt}) and then the additive part of Lemma~\ref{lem:conditional-slutsky} to~\eqref{eq:two-stage-lin} gives~\eqref{eq:conditional-mle-normal}.  The localization together with Lemma~\ref{lem:feasible-normalizer} gives the feasible-normalizer replacement~\eqref{eq:observed-info-stability}.

For the contrast $x$, set $u_T(x):=A_T^{-1/2}x/(x^\top A_T^{-1}x)^{1/2}$, which is $\mathcal D_T$-measurable with $\|u_T(x)\|_2=1$ on $\{A_T\succ0\}$.  Under $H_0$,
\eqs*{
\frac{x^\top(\widehat w_T-w_0)}{(x^\top A_T^{-1}x)^{1/2}}=u_T(x)^\top A_T^{1/2}(\widehat w_T-w_0)=u_T(x)^\top\zeta_T,
}
Equation~\eqref{eq:conditional-mle-normal}, proved above, gives conditional merging of $\zeta_T$ with $N(0,I_d)$. Apply Lemma~\ref{lem:conditional-projection} with $Y_T=\zeta_T$, $m_T=0$, and $U_T=u_T(x)^\top$. The matrix $U_T$ is $\mathcal D_T$-measurable and $U_TU_T^\top=\|u_T(x)\|_2^2=1$, so
\eqs*{
d_{\BL}\big(\mathcal L(u_T(x)^\top\zeta_T\mid\mathcal D_T),N(0,1)\big)\pto0.
}

Next, by~\eqref{eq:observed-info-stability} and continuity of matrix inversion at $I_d$,
\eqs*{
A_T^{1/2}I_T(\widehat w_T)^{-1}A_T^{1/2}=\left(A_T^{-1/2}I_T(\widehat w_T)A_T^{-1/2}\right)^{-1}=I_d+o_p(1).
}
Consequently,
\eqs*{
\frac{x^\top I_T(\widehat w_T)^{-1}x}{x^\top A_T^{-1}x}
&=\frac{x^\top A_T^{-1/2}\left(A_T^{1/2}I_T(\widehat w_T)^{-1}A_T^{1/2}\right)A_T^{-1/2}x}{x^\top A_T^{-1}x} \\
&=u_T(x)^\top A_T^{1/2}I_T(\widehat w_T)^{-1}A_T^{1/2}u_T(x).
}
Since $\|u_T(x)\|_2=1$,
\eqs*{
\left|\frac{x^\top I_T(\widehat w_T)^{-1}x}{x^\top A_T^{-1}x}-1\right|\le\left\|A_T^{1/2}I_T(\widehat w_T)^{-1}A_T^{1/2}-I_d\right\|_{\op}=o_p(1).
}

The continuous mapping theorem applied to the inverse square root of this ratio now gives, under $H_0$,
\eqs*{
W_T(x,r_0)&=\left(\frac{x^\top I_T(\widehat w_T)^{-1}x}{x^\top A_T^{-1}x}\right)^{-1/2}u_T(x)^\top\zeta_T =(1+o_p(1))u_T(x)^\top\zeta_T.
}
Moreover, $|u_T(x)^\top\zeta_T|\le\|\zeta_T\|_2=O_p(1)$. The multiplicative part of Lemma~\ref{lem:conditional-slutsky} therefore gives conditional merging of $W_T(x,r_0)$ with $N(0,1)$. This step does not require the multiplier to be $\mathcal D_T$-measurable or independent of $u_T(x)^\top\zeta_T$.
\end{proof}

\begin{proof}[Proof of Corollary~\ref{cor:two-stage-ci} and the one-sided test]
By the definition of $\mathrm{LB}_T(x)$,
\eqs*{
\mathrm{LB}_T(x)\le x^\top w_0 \quad\Longleftrightarrow\quad W_T(x,x^\top w_0)\le z_{1-\alpha}.
}
Theorem~\ref{thm:wald-validity} and continuity of the standard normal distribution function therefore give
\eqs*{
\Prob\bigl(\mathrm{LB}_T(x)\le x^\top w_0\mid\mathcal D_T\bigr)=\Prob\bigl(W_T(x,x^\top w_0)\le z_{1-\alpha}\mid\mathcal D_T\bigr)\pto1-\alpha.
}
These conditional probabilities lie in $[0,1]$, so taking expectations gives $\Prob(\mathrm{LB}_T(x)\le x^\top w_0)\to1-\alpha$. This proves the lower-bound coverage in Corollary~\ref{cor:two-stage-ci}.

For the test of $H_0:x^\top w_0\le r_0$, the rejection probability converges to $\alpha$ when $x^\top w_0=r_0$. For any fixed $w_0$ satisfying $x^\top w_0\le r_0$ and the theorem's assumptions,
\eqs*{
W_T(x,r_0)=W_T(x,x^\top w_0)+\frac{x^\top w_0-r_0}{(x^\top I_T(\widehat w_T)^{-1}x)^{1/2}}\le W_T(x,x^\top w_0).
}
Consequently,
\eqs*{
\limsup_{T\to\infty}\Prob\bigl(W_T(x,r_0)>z_{1-\alpha}\bigr)\le\lim_{T\to\infty}\Prob\bigl(W_T(x,x^\top w_0)>z_{1-\alpha}\bigr)=\alpha.
}
This is the pointwise asymptotic level-$\alpha$ property stated in the main text.

Thus the certification rule rejects $H_0:\Prob(Y=1\mid X=x)\le c$ with limiting rejection probability at most $\alpha$ at each fixed null parameter satisfying the assumptions.
\end{proof}

\begin{corollary}[Joint Wald test]
\label{cor:joint-wald}
Let $\mathbf x := (x_1,\ldots,x_q) \in\mathbb R^{d \times q}$ have fixed rank $q$ and let $r\in\mathbb R^q$.  Under the assumptions of Theorem~\ref{thm:wald-validity} and $H_0: \mathbf x^\top w_0=r$,
\eqs*{
\mathcal W_T(\mathbf x,r) &:= (\mathbf x^\top\widehat w_T-r)^\top \\
&\quad \times\big(\mathbf x^\top I_T(\widehat w_T)^{-1}\mathbf x\big)^{-1} \\
&\quad \times(\mathbf x^\top \widehat w_T-r)\dto\chi_q^2.
}
Here $\chi_q^2$ denotes the chi-square distribution with $q$ degrees of freedom.
\end{corollary}

\begin{proof}[Proof of Corollary~\ref{cor:joint-wald}]
Let $R:=\mathbf x^\top$, $\Sigma_T:=RA_T^{-1}R^\top$ and $U_T:=\Sigma_T^{-1/2}RA_T^{-1/2}$.  Since $R$ has rank $q$ and $A_T\succ0$ with probability tending to one, $\Sigma_T\succ0$ with probability tending to one and $U_TU_T^\top=\Sigma_T^{-1/2}RA_T^{-1}R^\top\Sigma_T^{-1/2}=I_q$.  By Lemma~\ref{lem:conditional-projection} and~\eqref{eq:conditional-mle-normal},
\eqs*{
J_T:=\Sigma_T^{-1/2}R(\widehat w_T-w_0)=U_TA_T^{1/2}(\widehat w_T-w_0)
}
merges conditionally with $N(0,I_q)$.  Writing $I_T(\widehat w_T)=A_T^{1/2}(I_d+E_T)A_T^{1/2}$ with $\|E_T\|_{\op}=o_p(1)$ from~\eqref{eq:observed-info-stability},
\eqs*{
\Sigma_T^{-1/2}RI_T(\widehat w_T)^{-1}R^\top\Sigma_T^{-1/2}=U_T(I_d+E_T)^{-1}U_T^\top=I_q+o_p(1),
}
so $\big(RI_T(\widehat w_T)^{-1}R^\top\big)^{-1}=\Sigma_T^{-1/2}(I_q+o_p(1))\Sigma_T^{-1/2}$ and hence $\mathcal W_T(\mathbf x,r)=J_T^\top(I_q+o_p(1))J_T=\|J_T\|_2^2+o_p(1)$, since $J_T=O_p(1)$.  The conditional Slutsky lemma and the continuous mapping theorem give conditional merging with $\chi_q^2$, and therefore also the unconditional convergence $\mathcal W_T(\mathbf x,r)\dto\chi_q^2$.
\end{proof}

%% file: appendix/05_active_rules.tex
\section{Acquisition rule}

\subsection{Derivation of the target-weighted L-optimal acquisition rule}\label{app:l-optimal-derivation}

Fix $w\in\mathbb R^d$ and $V_{t-1}\succ0$. For a candidate $x\in\mathcal X_t$, define the information matrix after acquisition by
\eqs*{
V_t(x) := V_{t-1}+q(x^\top w)xx^\top.
}
Let $x'\sim\mathcal D_{\mathrm{tar}}$ denote a target contrast vector, and suppose that $\E_{x'\sim\mathcal D_{\mathrm{tar}}} \bigl[\|x'\|_2^2\bigr]<\infty$.
Define its second-moment matrix by
\eqs*{
\Sigma_{\mathrm{tar}} := \E_{x'\sim\mathcal D_{\mathrm{tar}}} \bigl[x'x'^\top\bigr].
}
For any positive-definite information matrix $V$, consider the variance of the target contrast
\eqs{
\label{eq:L-opt-target}
\mathcal V_{\mathrm{tar}}(V) := \E_{x'\sim\mathcal D_{\mathrm{tar}}} [x'^\top V^{-1}x'] = \tr(V^{-1} \Sigma_{\mathrm{tar}}).
}
Minimizing this quantity is the L-optimality criterion, following \citet{huan2024optimal}.

We then derive an active acquisition rule that maximizes the one-step reduction in this criterion.
Fix $x$ in the candidate set $\mathcal X_t$. By the Sherman--Morrison formula,
\eqs*{
V_t(x)^{-1} &= (V_{t-1}+q(x^\top w)xx^\top)^{-1} = V_{t-1}^{-1} - \frac{ q(x^\top w) V_{t-1}^{-1}xx^\top V_{t-1}^{-1} }{ 1+q(x^\top w)x^\top V_{t-1}^{-1}x }.
}
The denominator is strictly positive because
$V_{t-1}\succ0$ and $q(x^\top w)>0$. Therefore, for any target
contrast $x'$,
\eqs*{
x'^\top V_t(x)^{-1}x' &= x'^\top V_{t-1}^{-1}x' - \frac{ q(x^\top w) (x'^\top V_{t-1}^{-1}x)^2 }{ 1+q(x^\top w)x^\top V_{t-1}^{-1}x }.
}
Taking expectation with respect to
$x'\sim\mathcal D_{\mathrm{tar}}$ gives
\eqs*{
\mathcal V_{\mathrm{tar}}(V_t(x)) &= \mathcal V_{\mathrm{tar}}(V_{t-1}) - \frac{ q(x^\top w) \E_{x'\sim\mathcal D_{\mathrm{tar}}} [(x'^\top V_{t-1}^{-1}x)^2] }{ 1+q(x^\top w)x^\top V_{t-1}^{-1}x }.
}
Therefore,
\eqs*{
\mathcal V_{\mathrm{tar}}(V_{t-1}) - \mathcal V_{\mathrm{tar}}(V_t(x)) &= \frac{ q(x^\top w) \E_{x'\sim\mathcal D_{\mathrm{tar}}} [(x'^\top V_{t-1}^{-1}x)^2] }{ 1+q(x^\top w)x^\top V_{t-1}^{-1}x }\\
&= \frac{ q(x^\top w) x^\top V_{t-1}^{-1} \Sigma_{\mathrm{tar}} V_{t-1}^{-1}x }{ 1+q(x^\top w)x^\top V_{t-1}^{-1}x },
}
where the second equality follows from the definition of $\Sigma_{\mathrm{tar}}$.

Since $\mathcal V_{\mathrm{tar}}(V_{t-1})$ does not depend on the
candidate $x$, minimizing the post-acquisition criterion
$\mathcal V_{\mathrm{tar}}(V_t(x))$ is equivalent to maximizing its
one-step reduction. Hence the target-weighted L-optimal acquisition
rule is
\eqs*{
\Acq(\mathcal X_t, w, V_{t-1}, X_{1:t-1}) \in \argmax_{x\in\mathcal X_t} \frac{ q(x^\top w) x^\top V_{t-1}^{-1} \Sigma_{\mathrm{tar}} V_{t-1}^{-1}x }{ 1+ q(x^\top w) x^\top V_{t-1}^{-1}x }.
}

%% file: appendix/online_lopt_convergence.tex
\subsection{Fully online L-optimal stabilization under i.i.d. candidate pools}
\label{app:online-lopt-convergence}

We prove Theorem~\ref{thm:lopt-convergence} using the notation of Sections~\ref{sec:model} and~\ref{sec:wald}.
Run the augmented rule~\eqref{eq:augmented-rule} with uniform exploration and active rule~\eqref{rule:L-optimal}, using deterministic exploration probabilities $\rho_t\in(0,1)$ such that
\begin{equation}
\label{eq:online-exploration-schedule}
\rho_t\to0, \qquad \frac{\sum_{s=1}^t\rho_s}{\log t}\to\infty.
\end{equation}
Each pool is drawn independently of $\mathcal F_{t-1}$ from the same fixed distribution; dependence within a pool is allowed. Use the exploration indicator $E_t$ from Appendix~\ref{app:info-consistency-proofs}, with fresh independent acquisition randomization. Here $E_t\sim\operatorname{Bernoulli}(\rho_t)$ is independent of $\mathcal P_t$, and selection is uniform when $E_t=1$. The sampling distribution $\pi_t$ is $\mathcal P_t$-measurable, as in Section~\ref{sec:model}.
Ties in \eqref{rule:L-optimal} may, for example, be resolved by choosing the smallest maximizing index.
Conditional expectations below are taken with respect to $\mathcal F_{t-1}$ unless stated otherwise.

For acquisition, use the current
ordinary full-sample MLE $\widetilde w_{t-1}$ and the fixed initial matrix
$V_0\succ0$. When the ordinary MLE is not uniquely finite, use any finite $\mathcal F_{t-1}$-measurable estimate. Set
\begin{equation}
V_{t-1} =V_0+ \sum_{s=1}^{t-1} q(X_s^\top\widetilde w_{t-1})X_sX_s^\top.
\end{equation}

The population information matrices attainable by selecting one member of a
fresh pool form the set
\begin{equation}
\mathcal M :=\left\{ \mathbb E \left[ \sum_{j=1}^m a_j(\mathcal X_1) q(x_{1,j}^\top w_0)x_{1,j}x_{1,j}^\top \right]: a_j(\mathcal X_1)\geq0,\quad \sum_{j=1}^m a_j(\mathcal X_1)=1\ \text{a.s.} \right\},
\end{equation}
where the weights are arbitrary measurable functions of the realized pool.
Thus $\mathcal M$ also includes randomized selectors.

Assume that uniform selection from a fresh pool has positive-definite
population information.
\begin{equation}
M := \frac{1}{m}\mathbb E \left[ \sum_{j=1}^m q(x_{1,j}^\top w_0)x_{1,j}x_{1,j}^\top \right] \succ0.
\end{equation}

Extend the criterion~\eqref{eq:L-opt-target} by setting $\mathcal V_{\mathrm{tar}}(I)=+\infty$ for singular $I$.

Throughout, write
\begin{equation*}
\widetilde A_t:=V_0+A_t, \qquad \bar A_t:=\widetilde A_t/t, \qquad h_t:=\tr(\widetilde A_t^{-1}).
\end{equation*}
Whereas $V_t$ uses the current MLE, $\widetilde A_t$ evaluates information at $w_0$ and includes the same initial matrix $V_0$. A bound $h_t=O_p(t^{-1})$ will give information growth in every direction, since $\lambda_{\min}(\widetilde A_t)\geq h_t^{-1}$.
Let $\widehat s_t(x)$ denote the acquisition score maximized in~\eqref{rule:L-optimal}. Constants $c,C>0$ may change between bounds and are independent of $t,T$, and $\varepsilon$.

The proof separates consistency, information growth at scale $t$, and descent of the L-optimal criterion. Exploration gives consistency, but its information lower bound has scale $\sum_{s=1}^t\rho_s=o(t)$ and does not ensure nonsingularity of $A_t/t$. The active L-optimal rule supplies growth at scale $t$, after which the criterion descent can be controlled.

\begin{lemma}[Late-time consistency]
\label{lem:online-consistency}
For every fixed $\varepsilon\in(0,1)$, let $n_T=\lceil\varepsilon T\rceil$. With probability tending to one, the ordinary MLE exists uniquely at every $n_T\leq t\leq T$, and
\begin{equation}
\label{eq:online-uniform-consistency}
\max_{n_T\leq t\leq T}\|\widetilde w_t-w_0\|_2 =O_p\!\left(\sqrt{\frac{\log T}{\sum_{s=1}^{n_T}\rho_s}}\right)=o_p(1).
\end{equation}
\end{lemma}

\begin{proof}
Recall $Z_s=E_sX_sX_s^\top$ from the proof of Lemma~\ref{lem:info-growth}. On active rounds $q_s^\star Z_s=0$. On exploration rounds it depends only on the fresh pool and the independent uniform draw. Thus the $q_s^\star Z_s$ are independent despite the adaptive choices on active rounds. They satisfy $0\preceq q_s^\star Z_s\preceq(K^2/4)I_d$ and satisfy $\mathbb E[q_s^\star Z_s\mid\mathcal F_{s-1}]=\rho_sM$. Since $A_t\succeq\sum_{s\leq t}q_s^\star Z_s$, the matrix Chernoff inequality \citep[Theorem~1.2]{tropp2011matrixmartingales} gives
\begin{equation*}
\mathbb P\!\left(\lambda_{\min}(A_t)<\tfrac12 \lambda_{\min}(M) \sum_{s=1}^t\rho_s \right)\leq d e^{-c\sum_{s=1}^t\rho_s}.
\end{equation*}
Apply the score bound~\eqref{eq:Abbasi-bound} with failure probability $T^{-3}$ at each $t$. A union bound and $G_t\succeq4A_t$ give, with probability at least $1-T^{-2}-dT e^{-c\sum_{s=1}^{n_T}\rho_s}$,
\begin{equation*}
\min_{n_T\leq t\leq T}\lambda_{\min}(G_t)\geq c\sum_{s=1}^{n_T}\rho_s, \qquad \max_{n_T\leq t\leq T}\|S_t(w_0)\|_{(I_d+G_t)^{-1}}^2\leq C\log T.
\end{equation*}
Because $(\sum_{s=1}^{n_T}\rho_s)/\log T\to\infty$, the localization and strict-concavity arguments in the proof of Lemma~\ref{lem:consistency} give a unique finite MLE simultaneously throughout this interval. On the same event, its rate argument gives
\begin{equation*}
\|\widetilde w_t-w_0\|_2\leq C\frac{\|S_t(w_0)\|_{(I_d+G_t)^{-1}}}{\sqrt{\lambda_{\min}(G_t)}}, \qquad n_T\leq t\leq T,
\end{equation*}
which yields~\eqref{eq:online-uniform-consistency}. Only those arguments are reused. The information lower bound here follows from fresh-pool exploration.
\end{proof}

\begin{lemma}[Linear information growth]
\label{lem:online-self-stabilization}
There is a constant $C_0<\infty$, independent of $\varepsilon$, such that for every fixed $\varepsilon\in(0,1)$,
\begin{equation}
\label{eq:online-uniform-interiority}
\max_{\lceil\varepsilon T\rceil\leq t\leq T}\|\bar A_t^{-1}\|_{\mathrm{op}}\leq C_0+o_p(1).
\end{equation}
\end{lemma}

\begin{proof}
On the event $\|\widetilde w_{t-1}-w_0\|_2\leq1$, local positivity of $q$ and bounded features imply
\begin{equation*}
c\widetilde A_{t-1}\preceq V_{t-1}\preceq C\widetilde A_{t-1}, \qquad c\lambda^\star\leq\lambda\leq C\lambda^\star,
\end{equation*}
where $\lambda=\lambda_{\min}(V_{t-1})$ and $\lambda^\star=\lambda_{\min}(\widetilde A_{t-1})$.
Let $v$ be a measurable unit eigenvector of $V_{t-1}$ for $\lambda$, and write $\lambda^\circ=\lambda_{\min}(M)>0$. Fresh-pool excitation gives
\begin{equation*}
\mathbb E\!\left[\max_j q(x_{t,j}^\top w_0)(v^\top x_{t,j})^2\mid\mathcal F_{t-1}\right]\geq\lambda^\circ.
\end{equation*}
The maximum is bounded by $K^2/4$, so with conditional probability at least a fixed $p_0>0$ the pool contains $z$ with $q(z^\top w_0)(v^\top z)^2\geq\lambda^\circ/2$.
For this $z$, the eigenvector identity $V_{t-1}^{-1}v=v/\lambda$ and $\Sigma_{\mathrm{tar}}\succ0$ give
\begin{equation*}
z^\top V_{t-1}^{-1}\Sigma_{\mathrm{tar}}V_{t-1}^{-1}z\geq\lambda_{\min}(\Sigma_{\mathrm{tar}})\frac{(v^\top z)^2}{\lambda^2}.
\end{equation*}
On the event $\|\widetilde w_{t-1}-w_0\|_2\leq1$, $q(z^\top\widetilde w_{t-1})$ is bounded below, and the score denominator is at most $1+K^2/(4\lambda)$. On an active round, maximality of $\widehat s_t(X_t)$ therefore yields
\begin{equation*}
\frac{c}{\lambda(\lambda+K^2/4)}\leq\widehat s_t(z)\leq\widehat s_t(X_t)\leq\frac{C}{\lambda^\star}X_t^\top \widetilde A_{t-1}^{-1}X_t.
\end{equation*}
The last bound uses $V_{t-1}^{-2}\preceq\lambda^{-1}V_{t-1}^{-1}$ and the matrix comparison above. Consequently,
\begin{equation}
\label{eq:online-quadratic-lower}
X_t^\top \widetilde A_{t-1}^{-1}X_t\geq\frac{c}{1+\lambda^\star}.
\end{equation}
Sherman--Morrison and Cauchy--Schwarz now give
\begin{equation}
\label{eq:online-h-descent}
\begin{aligned}
h_{t-1}-h_t
&=\frac{q_t^\star X_t^\top \widetilde A_{t-1}^{-2}X_t}{1+q_t^\star X_t^\top \widetilde A_{t-1}^{-1}X_t}
\geq c\bigl(X_t^\top \widetilde A_{t-1}^{-1}X_t\bigr)^2
\geq\frac{c}{(1+\lambda^\star)^2}
\geq c_1h_{t-1}^2.
\end{aligned}
\end{equation}
Here $q_t^\star$ is bounded below, the denominator is bounded by $1+K^2/(4\lambda_{\min}(V_0))$, and $X_t^\top \widetilde A_{t-1}^{-2}X_t\geq(X_t^\top \widetilde A_{t-1}^{-1}X_t)^2/K^2$. The last bound follows from $h_{t-1}\leq d/\lambda^\star$ and $\lambda^\star\geq\lambda_{\min}(V_0)>0$, with a fixed $c_1>0$.
Thus each successful round increases $h_t^{-1}$ by at least $c_1$.
\begin{equation*}
h_t^{-1}-h_{t-1}^{-1}=\frac{h_{t-1}-h_t}{h_th_{t-1}}\geq c_1.
\end{equation*}
On all other rounds, $h_t^{-1}$ is nondecreasing.

Let $\mathcal B_t$ be the event that the active component is used and the pool has the point $z$ above. Since $\rho_t\to0$, $\mathbb P(\mathcal B_t\mid\mathcal F_{t-1})\geq(1-\rho_t)p_0\geq p_0/2$ for all sufficiently large $t$.
Fix $\varepsilon\in(0,1)$ and set $s=\lceil\varepsilon T/2\rceil$. Doob's inequality for the bounded martingale differences gives
\begin{equation*}
\max_{s\leq t\leq T}\left|\sum_{u=s+1}^t\bigl(\mathbf1_{\mathcal B_u}-\mathbb P(\mathcal B_u\mid\mathcal F_{u-1})\bigr)\right|=O_p(\sqrt T).
\end{equation*}
By Lemma~\ref{lem:online-consistency}, $\|\widetilde w_{u-1}-w_0\|_2\leq1$ holds for all $s<u\leq T$ with probability tending to one. On this event, uniformly for $\lceil\varepsilon T\rceil\leq t\leq T$,
\begin{equation*}
h_t^{-1}\geq c_1\sum_{u=s+1}^t\mathbf1_{\mathcal B_u}\geq\frac{c_1p_0}{2}(t-s)-O_p(\sqrt T)\geq\frac{c_1p_0}{4}t-o_p(T).
\end{equation*}
Since $t\geq\varepsilon T$ and $\|\bar A_t^{-1}\|_{\mathrm{op}}\leq th_t$, this proves~\eqref{eq:online-uniform-interiority} with $C_0=4/(c_1p_0)$, independently of $\varepsilon$.
\end{proof}

\begin{lemma}[Approximate stochastic L-optimal descent]
\label{lem:online-descent}
For every fixed $I\in\mathcal M$ with $I\succ0$,
\begin{equation}
\label{eq:online-positive-gap}
[\mathcal V_{\mathrm{tar}}(\bar A_T)-\mathcal V_{\mathrm{tar}}(I)]_+\pto0,
\end{equation}
where $[a]_+=\max(a,0)$.
\end{lemma}

The realized matrix $\bar A_T$ need not belong to $\mathcal M$. The difference in~\eqref{eq:online-positive-gap} may therefore be negative; its positive part controls only the excess above $\mathcal V_{\mathrm{tar}}(I)$. Asymptotic feasibility will provide the reverse bound for $I=I_\infty$ in the theorem proof.

\begin{proof}
Fix $\varepsilon\in(0,1)$, set $s=\lceil\varepsilon T\rceil$, and choose $R>C_0$. Lemmas~\ref{lem:online-consistency}--\ref{lem:online-self-stabilization} imply that, with probability tending to one, $\|\bar A_t^{-1}\|_{\mathrm{op}}\leq R$ and $\|\widetilde w_t-w_0\|_2\leq1$ for every $s\leq t\leq T$. Constants $C_R$ below do not depend on $\varepsilon$.
Define
\begin{equation*}
s_t(x):=q(x^\top w_0)x^\top\bar A_{t-1}^{-1}\Sigma_{\mathrm{tar}}\bar A_{t-1}^{-1}x, \qquad e_{t-1}:=\|\widetilde w_{t-1}-w_0\|_2.
\end{equation*}
The factor $(t-1)^2$ below compensates for the two inverse-information factors in the acquisition score. Its denominator differs from $1$ by $O_R(t^{-1})$ on the preceding event.
Whenever the two bounds hold at $t-1$, Lipschitz continuity of $q$ gives $\|V_{t-1}/(t-1)-\bar A_{t-1}\|_{\mathrm{op}}\leq Ce_{t-1}$. The identity for the difference of inverses, the local matrix comparison, and the denominator in~\eqref{rule:L-optimal} then give
\begin{equation}
\label{eq:online-approximate-oracle}
\sup_{x\in\mathcal X_t}|(t-1)^2\widehat s_t(x)-s_t(x)|\leq C_R(e_{t-1}+t^{-1}).
\end{equation}
Thus the active selector loses at most twice this bound relative to $\max_{x\in\mathcal X_t}s_t(x)$. Because $I\in\mathcal M$, fresh-pool sampling gives
\begin{equation*}
\mathbb E[\max_{x\in\mathcal X_t}s_t(x)\mid\mathcal F_{t-1}]\geq\tr(\bar A_{t-1}^{-1}\Sigma_{\mathrm{tar}}\bar A_{t-1}^{-1}I).
\end{equation*}
Since $s_t(x)\le C_R$ for every $x\in\mathcal X_t$, exploration costs at most $C_R\rho_t$. Hence
\begin{equation*}
\mathbb E[s_t(X_t)\mid\mathcal F_{t-1}]\geq\tr(\bar A_{t-1}^{-1}\Sigma_{\mathrm{tar}}\bar A_{t-1}^{-1}I)-C_R(e_{t-1}+\rho_t+t^{-1}).
\end{equation*}

Write $\Delta_t:=\mathcal V_{\mathrm{tar}}(\bar A_t)-\mathcal V_{\mathrm{tar}}(I)$. Convexity implies
\begin{equation*}
\tr(\bar A_{t-1}^{-1}\Sigma_{\mathrm{tar}}\bar A_{t-1}^{-1}I)\geq \mathcal V_{\mathrm{tar}}(\bar A_{t-1})+\Delta_{t-1}.
\end{equation*}
The update $\bar A_t-\bar A_{t-1}=t^{-1}(q_t^\star X_tX_t^\top-\bar A_{t-1})$ and $\nabla \mathcal V_{\mathrm{tar}}(B)=-B^{-1}\Sigma_{\mathrm{tar}}B^{-1}$ give the Taylor expansion
\begin{equation*}
\mathcal V_{\mathrm{tar}}(\bar A_t)=\mathcal V_{\mathrm{tar}}(\bar A_{t-1})+\frac{\mathcal V_{\mathrm{tar}}(\bar A_{t-1})-s_t(X_t)}{t}+O_R(t^{-2}).
\end{equation*}
Combining the conditional score bound and convexity with this expansion yields
\begin{equation}
\label{eq:online-descent-recursion}
\Delta_t\leq(1-t^{-1})\Delta_{t-1}+\frac{C_R}{t}(e_{t-1}+\rho_t)+\frac{\zeta_t}{t}+\frac{C_R}{t^2},
\end{equation}
where
\begin{equation*}
\zeta_t:=\mathbf1\{\|\bar A_{t-1}^{-1}\|_{\mathrm{op}}\leq R\}\bigl(\mathbb E[s_t(X_t)\mid\mathcal F_{t-1}]-s_t(X_t)\bigr).
\end{equation*}
The indicator is predictable, so $\mathbb E[\zeta_t\mid\mathcal F_{t-1}]=0$ and $|\zeta_t|\leq C_R$. The Taylor remainder is bounded by $C_R/t^2$. The update has norm $O(t^{-1})$, and its segment is bounded below by $(1-t^{-1})\bar A_{t-1}$, whose inverse norm is at most $2R$ for $t\geq2$.

Multiply~\eqref{eq:online-descent-recursion} by $t$ and sum from $s+1$ to $T$. Since $\mathcal V_{\mathrm{tar}}(\bar A_s)\leq dR\|\Sigma_{\mathrm{tar}}\|_{\mathrm{op}}$, on the preceding event,
\begin{equation*}
[\Delta_T]_+\leq C_R\left(\varepsilon+\max_{s\leq t\leq T}e_t+\frac1T\sum_{t=1}^T\rho_t+\frac{1+\log T}{T}\right)+\left|\frac1T\sum_{t=s+1}^T\zeta_t\right|.
\end{equation*}
Lemma~\ref{lem:online-consistency} controls the maximum error, $T^{-1}\sum_{t=1}^T\rho_t\to0$ follows from $\rho_t\to0$, and $\mathbb E[(T^{-1}\sum_{t=s+1}^T\zeta_t)^2]\leq C_R/T$. Thus $[\Delta_T]_+\leq C_R\varepsilon+o_p(1)$. Taking $T\to\infty$ and then $\varepsilon\downarrow0$ proves the lemma.
\end{proof}

\begin{proof}[Proof of Theorem~\ref{thm:lopt-convergence}]
For a fresh pool $\mathcal X_1$, define
\[
\mathcal C(\mathcal X_1) := \operatorname{conv} \left\{ q(x_{1,j}^{\top}w_0)x_{1,j}x_{1,j}^{\top}: 1\le j\le m \right\}.
\]
Then $\mathcal M$ is the selection expectation of $\mathcal C(\mathcal X_1)$,
$\mathcal M=\mathbb E[\mathcal C(\mathcal X_1)]$.
The random set $\mathcal C(\mathcal X_1)$ is convex-valued by construction. Moreover, by boundedness of the features,
\[
\sup_{C\in\mathcal C(\mathcal X_1)} \|C\|_{\mathrm{op}}
    \le \max_{1\le j\le m} q(x_{1,j}^{\top}w_0)\|x_{1,j}\|_2^2
    \le \frac{K^2}{4},
\]
so $\mathcal C(\mathcal X_1)$ is integrably bounded. Hence its selection expectation $\mathcal M$ is convex and compact \citep[Section~2.1]{molchanov2021nonlinear}.
The uniform selector gives $M\in\mathcal M$, and $M\succ0$ by assumption.

Since $\Sigma_{\mathrm{tar}}\succ0$, $\mathcal V_{\mathrm{tar}}$ is strictly convex on the positive-definite cone. For every $I\succ0$ and nonzero symmetric $H$,
\begin{equation*}
\left.\frac{d^2}{ds^2}\mathcal V_{\mathrm{tar}}(I+sH)\right|_{s=0}=2\tr\!\left(\Sigma_{\mathrm{tar}}I^{-1}HI^{-1}HI^{-1}\right)>0.
\end{equation*}
Moreover,
\begin{equation*}
\mathcal V_{\mathrm{tar}}(I)\geq\frac{\lambda_{\min}(\Sigma_{\mathrm{tar}})}{\lambda_{\min}(I)},
\end{equation*}
so $\mathcal V_{\mathrm{tar}}(I)\to\infty$ as $I$ approaches the singular boundary.
Hence it has a unique minimizer $I_\infty\succ0$ over $\mathcal M$, satisfying
\begin{equation}
\label{eq:online-optimal-information}
I_\infty\in \arg\min_{I\in\mathcal M,\,I\succ0}\mathcal V_{\mathrm{tar}}(I).
\end{equation}

We first prove convergence of the criterion. Lemma~\ref{lem:online-descent}, applied with $I=I_\infty$, gives the upper bound
\begin{equation*}
\mathcal V_{\mathrm{tar}}(\bar A_T)\leq\mathcal V_{\mathrm{tar}}(I_\infty)+o_p(1).
\end{equation*}
This alone does not give convergence. Since $\bar A_T$ need not belong to $\mathcal M$, its criterion may be below the minimum over $\mathcal M$. We obtain the reverse bound by comparing $\bar A_T$ with the average of the predictable information increments.

Conditional on the past, the policy selects one member of a fresh pool, so $M_t(w_0)\in\mathcal M$. Convexity of $\mathcal M$ gives
\begin{equation*}
\bar M_T:=\frac1T\sum_{t=1}^T M_t(w_0)\in\mathcal M.
\end{equation*}
Bounded martingale differences and $V_0/T\to0$ imply
\begin{equation*}
\|\bar A_T-\bar M_T\|_{\mathrm{op}}\leq\frac{\|V_0\|_{\mathrm{op}}}{T}+\left\|\frac1T\sum_{t=1}^T\bigl(q_t^\star X_tX_t^\top-M_t(w_0)\bigr)\right\|_{\mathrm{op}}\pto0.
\end{equation*}
Hence $\bar A_T$ is asymptotically within $o_p(1)$ of $\mathcal M$.
The preceding approximation, Lemma~\ref{lem:online-self-stabilization} and bounded features place $\bar M_T$ and $\bar A_T$ in a fixed compact subset of the positive-definite cone with probability tending to one. Uniform continuity of $\mathcal V_{\mathrm{tar}}$ on this compact set gives
\begin{equation*}
\mathcal V_{\mathrm{tar}}(\bar M_T)-\mathcal V_{\mathrm{tar}}(\bar A_T)=o_p(1).
\end{equation*}
Since $\bar M_T\in\mathcal M$, optimality of $I_\infty$ implies
$\mathcal V_{\mathrm{tar}}(\bar M_T)\geq\mathcal V_{\mathrm{tar}}(I_\infty)$.
Combining these two relations yields the reverse bound
\begin{equation*}
\mathcal V_{\mathrm{tar}}(\bar A_T)\geq\mathcal V_{\mathrm{tar}}(I_\infty)-o_p(1).
\end{equation*}
Together with the upper bound from Lemma~\ref{lem:online-descent}, this proves
\begin{equation*}
\mathcal V_{\mathrm{tar}}(\bar A_T)\pto\mathcal V_{\mathrm{tar}}(I_\infty), \qquad \mathcal V_{\mathrm{tar}}(\bar M_T)\pto\mathcal V_{\mathrm{tar}}(I_\infty).
\end{equation*}

To obtain matrix convergence, fix $\delta>0$. Compactness of $\mathcal M$, uniqueness of $I_\infty$, and divergence at the singular boundary give a strictly positive gap away from $I_\infty$.
\begin{equation*}
\inf_{\substack{I\in\mathcal M\\\|I-I_\infty\|_{\mathrm{op}}\geq\delta}}\bigl(\mathcal V_{\mathrm{tar}}(I)-\mathcal V_{\mathrm{tar}}(I_\infty)\bigr)>0.
\end{equation*}
Indeed, if the infimum were zero, compactness would give a convergent subsequence of such matrices whose criterion values approach the minimum. Divergence excludes a singular limit, and continuity would make the limit another minimizer at distance at least $\delta$ from $I_\infty$, contradicting uniqueness. The criterion convergence of $\bar M_T$ therefore implies
\begin{equation*}
\mathbb P\!\left(\|\bar M_T-I_\infty\|_{\mathrm{op}}\geq\delta\right)\to0.
\end{equation*}
Thus $\bar M_T\pto I_\infty$. The triangle inequality now gives
\begin{equation*}
\|\bar A_T-I_\infty\|_{\mathrm{op}}\leq\|\bar A_T-\bar M_T\|_{\mathrm{op}}+\|\bar M_T-I_\infty\|_{\mathrm{op}}\pto0.
\end{equation*}
Since $\bar A_T=(V_0+A_T)/T$ and $V_0/T\to0$, we obtain $A_T/T\pto I_\infty$.
Finally, Lipschitz continuity of $q$ gives
\begin{align}
\left\| \frac{I_T(\widehat w_T)-A_T}{T} \right\|_{\mathrm{op}} &\leq C\|\widehat w_T-w_0\|_2 \pto0
\end{align}
\par
by Lemma~\ref{lem:online-consistency}, proving the observed-information limit.
\end{proof}
\par

%% file: appendix/online_mle_inference.tex
\subsection{Fully online MLE inference}
\label{app:online-mle-inference}

Information stabilization determines both the limiting variability of the score and the local curvature of the likelihood. The MLE error is therefore obtained by applying the inverse limiting information to the asymptotically Gaussian score.

\begin{proof}[Proof of Corollary~\ref{thm:deterministic-clt}]
Recall that $I_\infty\succ0$ is the deterministic information limit in Theorem~\ref{thm:lopt-convergence}. Even though $X_t$ is selected adaptively, its label residual has conditional mean zero. In particular, with $\Delta S_t:=X_t(Y_t-p_t(w_0))$,
\eqs*{
\mathbb E[\Delta S_t\mid\mathcal G_t]=0, \qquad \mathbb E[\Delta S_t\Delta S_t^\top\mid\mathcal G_t]=q_t^\star X_tX_t^\top.
}
Use the filtration $\mathcal F_0\subseteq\mathcal G_1\subseteq\mathcal F_1\subseteq\mathcal G_2\subseteq\cdots$, with zero score increments at acquisition steps. The normalized conditional variance sum satisfies
\eqs*{
\frac1T\sum_{t=1}^T\mathbb E[\Delta S_t\Delta S_t^\top\mid\mathcal G_t]=\frac{A_T}{T}\pto I_\infty.
}
Since $\|\Delta S_t\|_2\leq K$, conditional Lindeberg holds for the increments $\Delta S_t/\sqrt T$. The martingale central limit theorem \citep[Chapter~3]{hall1980martingale} and the Cram\'er--Wold device give
\eqs*{
T^{-1/2}S_T(w_0)\dto N(0,I_\infty).
}

The likelihood curvature converts this score fluctuation into estimation error. By Lemma~\ref{lem:online-consistency}, $\widehat w_T\pto w_0$, and the MLE exists uniquely with probability tending to one. On this event, the score equation gives
\eqs*{
0=S_T(\widehat w_T)=S_T(w_0)-\bar I_T(\widehat w_T-w_0), \qquad \bar I_T:=\int_0^1 I_T(w_0+s(\widehat w_T-w_0))\,ds.
}
Lipschitz continuity of $q$ and bounded features imply
\eqs*{
\left\|\frac{\bar I_T-A_T}{T}\right\|_{\mathrm{op}}\leq C\|\widehat w_T-w_0\|_2=o_p(1).
}
Thus $\bar I_T/T\pto I_\infty$, and Slutsky's theorem yields
\eqs*{
\sqrt T(\widehat w_T-w_0)=\left(\frac{\bar I_T}{T}\right)^{-1}\frac{S_T(w_0)}{\sqrt T}\dto N(0,I_\infty^{-1}).
}

Finally, the observed information provides a consistent scale for Wald inference. Theorem~\ref{thm:lopt-convergence} gives $I_T(\widehat w_T)/T\pto I_\infty$, so for each fixed $x\ne0$, Slutsky's theorem gives
\eqs*{
W_T(x,x^\top w_0)=\frac{x^\top(\widehat w_T-w_0)}{(x^\top I_T(\widehat w_T)^{-1}x)^{1/2}}\dto N(0,1).
}
For a fixed matrix $\mathbf x\in\mathbb R^{d\times q}$ of rank $q$, the same argument gives $\mathcal W_T(\mathbf x,\mathbf x^\top w_0)\dto\chi_q^2$, with $\mathcal W_T$ defined in Corollary~\ref{cor:joint-wald}. These limits establish the stated Wald confidence bounds and tests.
\end{proof}
\par

%% file: appendix/experimental_figures.tex
\section{Experimental details and additional results}
\label{app:experimental-figures}
\setcounter{figure}{0}
\renewcommand{\thefigure}{\thesection.\arabic{figure}}
\renewcommand{\theHfigure}{\thesection.\arabic{figure}}
\setcounter{table}{0}
\renewcommand{\thetable}{\thesection.\arabic{table}}
\renewcommand{\theHtable}{\thesection.\arabic{table}}

\subsection{Experimental setting and fitting}
\label{app:experimental-protocol}

\paragraph{Sampling and fitting.}
Table~\ref{tab:experiments-settings} lists the settings of all experiments.
The synthetic experiments use $Y\mid X=x\sim\operatorname{Bernoulli}(\sigmoid(x^\top w_0))$. At round $t$, the candidate pool $\mathcal X_t$ contains $m$ rows and $b$ are selected without replacement before any labels from that round are observed. We draw one exploration indicator $E_t\sim\operatorname{Bernoulli}(\rho_t)$ per round, independently of the history and current pool, with $\rho_t=\rho t^{-p}$. If $E_t=1$, all $b$ rows are sampled uniformly without replacement. If $E_t=0$, the $b$ rows with the largest acquisition scores are selected, with uniform tie breaking. The sequential batch selection for k-center is specified in Section~\ref{app:experimental-additional-rules}.

Let $L_t(w)$ be the ordinary logistic log-likelihood of all labels acquired through round $t$, and write $I_t(w)=\sum_{s=1}^t\sum_{j=1}^b q(X_{s,j}^\top w)X_{s,j}X_{s,j}^\top$. We initialize $\widetilde w_0=0$ and $V_0=v_0I_d$. Whenever the acquisition estimate is updated, we use
\eqs*{
\widetilde w_t=\begin{cases}
\arg\max_w L_t(w), & \text{if the maximizer is unique and finite},\\
0, & \text{if all observed labels belong to one class},\\
\arg\max_w\bigl(L_t(w)-(2C)^{-1}\|w\|_2^2\bigr), & \text{otherwise},
\end{cases}
\qquad C=1.
}
For online acquisition, this update is performed after every round and $V_t=V_0+I_t(\widetilde w_t)$. For two-stage acquisition, it is performed only through $\tau$. Subsequently, $\widetilde w_t=\widetilde w_\tau$ and $V_t=V_0+I_t(\widetilde w_\tau)$. The second-stage information matrix therefore continues to incorporate acquired covariates at the frozen estimate. Except for the common uniform rounds in the \Adult dataset, every method uses its own acquisition rule from the first round, so common first-stage lengths do not imply common first-stage samples.

With $\widetilde w=\widetilde w_{t-1}$, $V=V_{t-1}$, and $q_x=q(x^\top\widetilde w)$, the scores are
\eqs*{
s_t^{\rm L}(x;\Sigma)&=\frac{q_xx^\top V^{-1}\Sigma V^{-1}x}{1+q_xx^\top V^{-1}x},
& s_t^{\rm D}(x)&=q_xx^\top V^{-1}x,\\
s_t^{\rm MaxDiff}(x)&=|x^\top\widetilde w|,
& s_t^{\rm uniform}(x)&=0.
}

\paragraph{MLE existence and numerical fitting.}
Existence is checked before fitting the ordinary MLE. Since existence of a unique finite MLE is preserved as labels are added, each path is checked only until existence is established. For \Adult evaluation, binary search finds the first label count with a unique finite MLE. Aggregate the acquired labels by distinct covariate row $x_i$, with $n_i$ observations and $n_i^+$ positive labels at that row, and let $X$ be the matrix of these distinct rows. We first require full column rank. The singular-value threshold is $\sigma_{\max}(X)\max(n_{\rm distinct},d)\epsilon_{\rm mach}$, with $\epsilon_{\rm mach}=2^{-52}$. We then form the signed rows $\mathcal S=\{x_i:n_i^+>0\}\cup\{-x_i:n_i-n_i^+>0\}$ and solve
\eqs*{
\delta=\max_{\beta}\sum_{s\in\mathcal S}s^\top\beta
\quad\text{subject to}\quad s^\top\beta\ge0\ \text{for every }s\in\mathcal S,\qquad \|\beta\|_\infty\le1.
}
A positive optimum detects a separating direction, including quasi-separation when some signed products vanish. With full rank, the implementation declares a unique finite MLE when $\delta\le10^{-7}$. The linear program uses \texttt{scipy.optimize.linprog} with the HiGHS method and default primal and dual feasibility tolerances $10^{-7}$. Solver failure raises an error rather than being classified as nonexistence.

Once existence is established, the ordinary MLE is computed by Newton iterations with step halving, a Newton-decrement stopping threshold of $10^{-10}$, at most $100$ Newton steps, and at most $30$ halvings per step. If this fails to converge, Newton is restarted from an unpenalized L-BFGS solution.

\begin{table}[!htbp]
    \caption{
        Experimental settings. The $\tau$ column gives the first-stage length for two-stage sampling. The values of $T$ for experiment~3 and $\tau$ for experiment~4 are listed in Section~\ref{app:experimental-design}.}
    \label{tab:experiments-settings}
    \begin{center}
    \begin{tabular}{llrrrrrrrrr}
    \hline
    Experiment & Pool & $d$ & $m$ & $b$ & $T$ & $\tau$ & $\rho$ & $p$ & $n_{\rm mc}$ & $v_0$ \\
    \hline
    e1 & Two sources & 2 & 80 & 10 & 4000 & 20 & 1 & $1/3$ & 2000 & $5$ \\
    e2 & Gaussian & 32 & 256 & 32 & 400 & 20 & 0.1 & $0.1$ & 1000 & $10^{-3}$ \\
    e3 & Frame & 10 & 2000 & 200 & varied & 2 & 0.2 & $\{0,1/2,1\}$ & 200 & $10^{-3}$ \\
    e4 & Two sources & 2 & 80 & 10 & 4000 & varied & 1 & $1/3$ & 2000 & $5$ \\
    e5 real & Stream & 11 & 80 & 20 & 400 & 75 & 0.1 & $0$ & 100 & $10^{-3}$ \\
    e5 semi-synthetic & Stream & 11 & 80 & 20 & 400 & 75 & 0.1 & $0$ & 1000 & $10^{-3}$ \\
    e5 real & Fixed & 11 & remaining & 20 & 1000 & 75 & 0.1 & $0$ & 100 & $10^{-3}$ \\
    e5 semi-synthetic & Fixed & 11 & remaining & 20 & 1000 & 75 & 0.1 & $0$ & 1000 & $10^{-3}$ \\
    e6 & Two sources & 2 & 80 & 10 & 4000 & 20 & 1 & $1/3$ & 1000 & $5$ \\
    \hline
    \end{tabular}
    \end{center}
\end{table}

\paragraph{Inference and Monte Carlo summaries.}
At each evaluation round, inference uses the unpenalized full-sample MLE $\widehat w_t$ and $I_t(\widehat w_t)$, without the acquisition regularizer $V_0$. A replication without a finite MLE is omitted from the coverage and Gaussian approximation summaries at that round. There are no exclusions in experiments~1, 2, 4, 5, and~6. Experiment~3 excludes one of $200$ paths at $p=1/2,T=150$ and $20$--$57$ of $200$ paths at each evaluated horizon for $p=1$ from coverage and Gaussian approximation summaries. The minimum information eigenvalues in experiment~3 are still summarized over all $200$ paths. All \Adult accuracy and uncertainty summaries also use every path.

We report empirical two-sided coverage $\mathbb P(|W_t|\le z_{0.975})$, lower-bound coverage $\mathbb P(W_t<z_{0.95})$, and upper-bound coverage $\mathbb P(W_t>-z_{0.95})$. For a fixed contrast, the coverage summaries include $95\%$ Clopper--Pearson intervals. The shaded nominal reference is $0.95\pm2\sqrt{0.95\cdot0.05/n_{\rm mc}}$. We compute $d_K=\sup_u|\widehat F_t(u)-\Phi(u)|$ from the empirical distribution of $W_t$. Its Gaussian reference band is the $5$--$95\%$ range over $50$ independent samples, each containing $n_{\rm mc}$ independent standard normal draws.

Design quantities such as $Q$, $w_0$, and $x$ are drawn once per experiment and retained across replications. The round-specific candidate covariates in the Gaussian and two-source experiments are also drawn once and held fixed across replications. Replications redraw labels, exploration indicators, uniform selections, and tie breaking. Source selection in experiments~1, 4, and~6 and candidate offers in experiment~3 are also randomized. \Adult uses fixed covariates and the dataset's supplied split, with real labels held fixed or synthetic labels redrawn as specified below.

\paragraph{Fallback diagnostics and settings.}
The ridge fallback is used only for acquisition. Table~\ref{tab:experiments-fallback} reports the fraction of acquisition refits using ridge, the fraction of paths using ridge at $\tau$, and the median, $90$th percentile, and maximum of the last ridge round.

\subsection{Adaptive sampling and one-sided inference}
\label{app:experimental-validity}

Experiment~1 uses $X=(1,U)^\top$, $w_0=(-1,0)^\top$, and $x=e_1$. The two sources $P_+$ and $P_-$ have $U\sim N(1,0.4^2)$ and $U\sim N(-1,0.4^2)$, respectively, truncated to $[-2.5,2.5]$. For each round $t$, we independently draw one block of $m$ candidates from each of $P_+$ and $P_-$ and hold both blocks fixed across replications. At round $t$ in each replication, $\mathcal X_t$ is the pre-generated $P_+$ block with probability $p_t$ conditional on the history, and the $P_-$ block otherwise. For online acquisition,
\eqs*{
p_t=\Phi(cZ_{t-1}),\qquad Z_{t-1}=\frac{\widetilde w_{t-1,2}}{([V_{t-1}^{-1}]_{22})^{1/2}}.
}
For two-stage acquisition, the same rule is used through $\tau$, after which $p_t=\Phi(cZ_\tau)$. The dependent setting has $c=-1$, while $c=0$ gives i.i.d. pools across rounds with equal source probabilities before conditioning on the shared candidate blocks. The L-opt target is $\Sigma_{\rm tar}=\operatorname{diag}(1,\mathbb E_{P_+}U^2)\approx\operatorname{diag}(1,1.160)$.

We compare two-stage and online L-opt with $c=-1$, two-stage and online MaxDiff with $c=0$, and online L-opt with $c=0$. Two-stage sampling substantially improves the approximation for both acquisition rules.

\begin{figure}[!htbp]
    \centering
    \includegraphics[width=\textwidth]{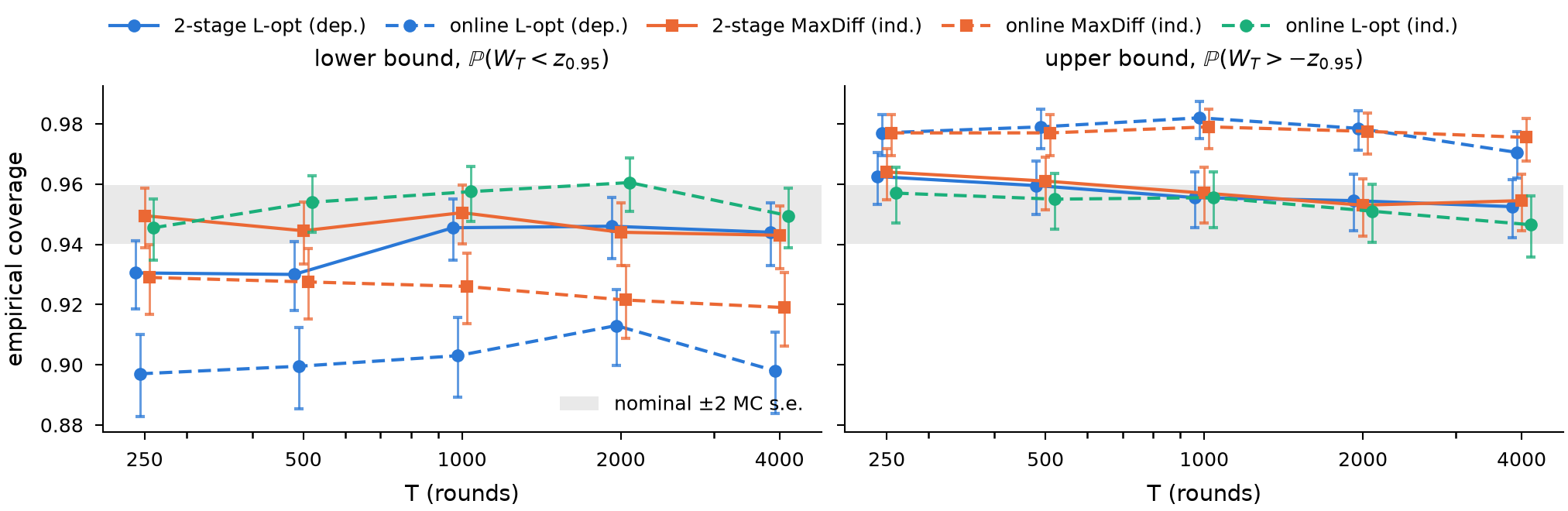}
    \caption{Experiment 1: empirical coverage of both one-sided Wald bounds. Left: lower-bound coverage. Right: upper-bound coverage. Bars are $95\%$ Clopper--Pearson intervals, and the shaded band is nominal coverage plus or minus two Monte Carlo standard errors.}
    \label{fig:experiments-validity-coverage}
\end{figure}

\subsection{Acquisition, exploration, and first-stage length}
\label{app:experimental-design}

\paragraph{Acquisition rules.}
Experiment~2 uses $d=32$, $\eta=10$, and a fixed random orthogonal matrix $Q$. Candidates have the form $X=Q\Lambda^{1/2}g$, where the coordinates of $g$ are independent standard normals truncated to $[-3,3]$, and
\eqs*{
\Lambda=\operatorname{diag}(I_{d/2},\eta^{-1}I_{d/2}),\qquad
\Lambda_{\rm tar}=\operatorname{diag}(\eta^{-1}I_{d/2},I_{d/4},\eta^{-1}I_{d/4}),\qquad
\Sigma_{\rm tar}=Q\Lambda_{\rm tar}Q^\top.
}
We draw $w_0=1.5u/\|u\|_2$ with $u\sim N(0,I_d)$ and a target contrast $x=Q\Lambda_{\rm tar}^{1/2}g'$, where $g'$ has the same distribution as $g$, once per experiment. In this experiment, $\Sigma_{\rm tar}$ is proportional to the second-moment matrix of the target contrasts. The omitted positive scalar does not affect acquisition. All six methods use two-stage sampling: uniform, D-opt, L-opt with $\Sigma_{\rm tar}$, L-opt with $I_d$, L-opt with the running candidate second-moment matrix $\widehat\Sigma_t=(mt)^{-1}\sum_{s=1}^t\sum_{X\in\mathcal X_s}XX^\top$, and Fixed.

Fixed uses $M=\Sigma_X^{-1}\Sigma_{\rm tar}\Sigma_X^{-1}$, where $\Sigma_X=\mathbb E[xx^\top]\approx0.973Q\Lambda Q^\top$. In rounds with $E_t=0$, its batch is sampled without replacement with weights proportional to $\sqrt{x^\top Mx}$. Thus this baseline uses the population covariance and target matrix while remaining independent of observed labels.

\begin{figure}[!htbp]
    \centering
    \includegraphics[width=0.5\textwidth]{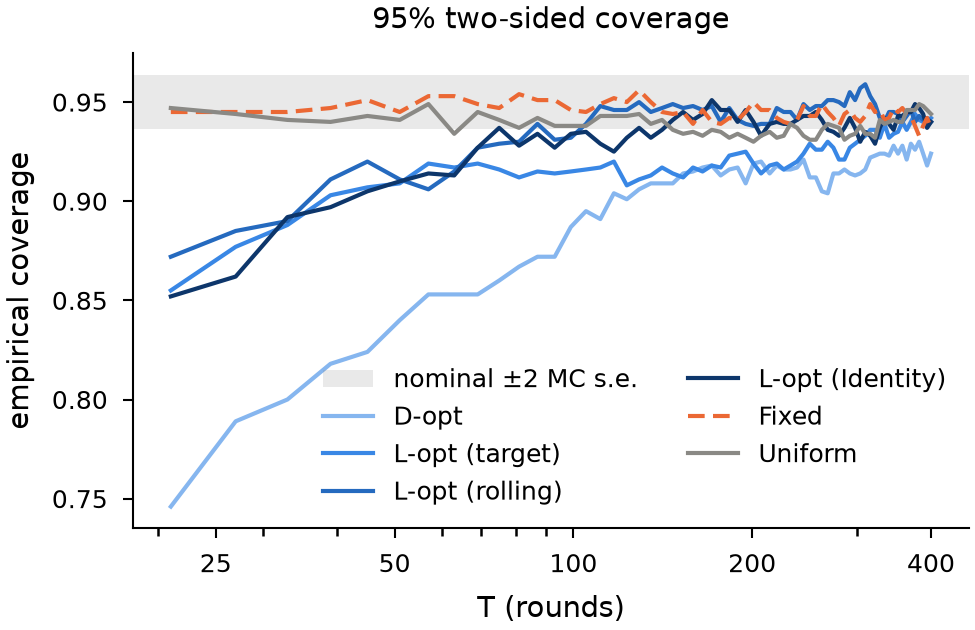}
    \caption{Experiment 2: empirical $95\%$ coverage across acquisition rules. The shaded band is nominal coverage plus or minus two Monte Carlo standard errors.}
    \label{fig:experiments-rules-coverage}
\end{figure}

At $64$ evaluation rounds evenly spaced from $\tau+1$ to $T$, Figure~\ref{fig:experiments-design}(a) reports each method's median $\mathrm{se}_t(x)$ divided by the median under uniform sampling. Figure~\ref{fig:experiments-rules-coverage} gives the corresponding two-sided coverage. At $T=400$, target L-opt has coverage $0.942$, while D-opt has the lowest coverage among the six rules at $0.924$.

\paragraph{Exploration.}
Experiment~3 fixes a random orthogonal matrix $Q$ in dimension $d=10$ and draws each offered candidate uniformly from $\{\pm Qe_j:1\le j\le d\}$. We set $w_0=0$, so $Y\sim\operatorname{Bernoulli}(1/2)$ and $A_T=\tfrac14\sum_{t=1}^T\sum_{j=1}^bX_{t,j}X_{t,j}^\top$. The target is $\Sigma_{\rm tar}=r^{-1}P_S$ for $S=\operatorname{span}(Qe_1,\ldots,Qe_r)$ and $r=2$. Two-stage L-opt is run with $\rho_t=0.2t^{-p}$, $p\in\{0,1/2,1\}$, for $T\in\{150,500,1500,5000,15000,50000\}$. The L-opt score vanishes on $S^\perp$, so exploration drives information growth in these directions.

Figure~\ref{fig:experiments-design}(b) reports the median minimum eigenvalue over all $200$ paths, including paths with zero minimum eigenvalue. For each $p$, the displayed slope is obtained by least-squares regression of the logarithm of this median on $\log T$ over all six horizons. The slopes $1.01$ and $0.52$ agree with the linear and square-root orders of $\sum_{t=1}^T\rho_t$ for $p=0$ and $1/2$. When $p=1$, this sum is of logarithmic order, and the fitted slope $0.18$ summarizes the finite range of horizons rather than a polynomial growth rate.

\paragraph{First-stage length.}
Experiment~4 uses the dependent-pool L-opt setting of Experiment~1, fixes $T=4000$, and varies the first-stage length over $\tau\in\{20,40,80,200,400,800,2000,3200\}$, together with the fully online endpoint. After $\tau$, both the source selection probability and the acquisition estimate are frozen.

\begin{figure}[!htbp]
    \centering
    \includegraphics[width=0.5\textwidth]{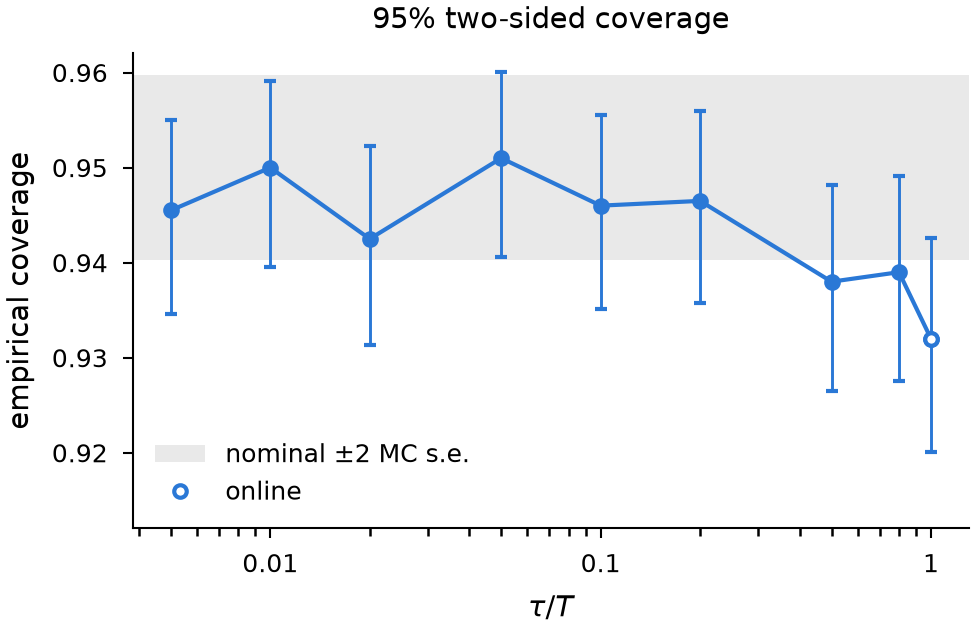}
    \caption{Experiment 4: empirical $95\%$ coverage across first-stage fractions $\tau/T$. Bars are $95\%$ Clopper--Pearson intervals, and the shaded band is nominal coverage plus or minus two Monte Carlo standard errors. The open marker denotes fully online acquisition.}
    \label{fig:experiments-tau-coverage}
\end{figure}

Figure~\ref{fig:experiments-tau-coverage} reports two-sided coverage. It remains between $0.9425$ and $0.9510$ for $\tau/T\le0.2$ and is $0.9320$ online. Across these first-stage lengths, two-sided coverage changes much less than the Kolmogorov distance.

\subsection{\Adult with real labels}
\label{app:experimental-adult-real}

Experiment~5 uses the UCI \Adult dataset \citep{becker1996adult}, with $Y=1$ indicating annual income above \$50,000. The dataset is distributed under the Creative Commons Attribution 4.0 International (CC BY 4.0) license. We retain the supplied split into $N_{\rm pool}=32{,}561$ pool rows and $N_{\rm test}=16{,}281$ test rows, with $7841$ and $3846$ positive labels, respectively. Missing categorical values are treated as a separate category. We drop \texttt{fnlwgt} and \texttt{education}, retaining \texttt{education\_num}, and apply $\log(1+x)$ to capital gain and loss. We standardize the five remaining numeric covariates, one-hot encode the seven categorical covariates, and apply principal component analysis. Scaling, categorical levels, and principal components are fitted using the pool covariates alone. The resulting feature vector is $x=(1,\mathrm{PC}_1,\ldots,\mathrm{PC}_{10})^\top\in\mathbb R^{11}$.

With a fixed pool, each round offers all rows not yet labeled, so $m=N_{\rm pool}-b(t-1)$. With a streaming pool, the pool rows are placed in a single random order using seed $20240617$, held fixed across methods and replications. Round $t$ offers rows $80(t-1)+1,\ldots,80t$ of this order, and $b=20$ are labeled.
The streaming experiment is a finite-population analogue of the i.i.d.-pool setting in Theorem~\ref{thm:lopt-convergence}. Conditional on the observed dataset, sampling rows without replacement means that these pools are not i.i.d.

For each pool, we compare uniform sampling, two-stage L-opt, and online L-opt. Within each replication, all methods share the same uniformly selected rows for the first $25$ rounds ($500$ labels). The two L-opt procedures use the same updates through $\tau=75$ ($1500$ labels), after which two-stage L-opt freezes $\widetilde w_\tau$ and online L-opt continues refitting. The acquisition target is $\Sigma_{\rm tar}=N_{\rm pool}^{-1}\sum_{i\in\mathrm{pool}}x_ix_i^\top$, computed without test covariates or test labels.

\begin{figure}[!htbp]
    \centering
    \includegraphics[width=\textwidth]{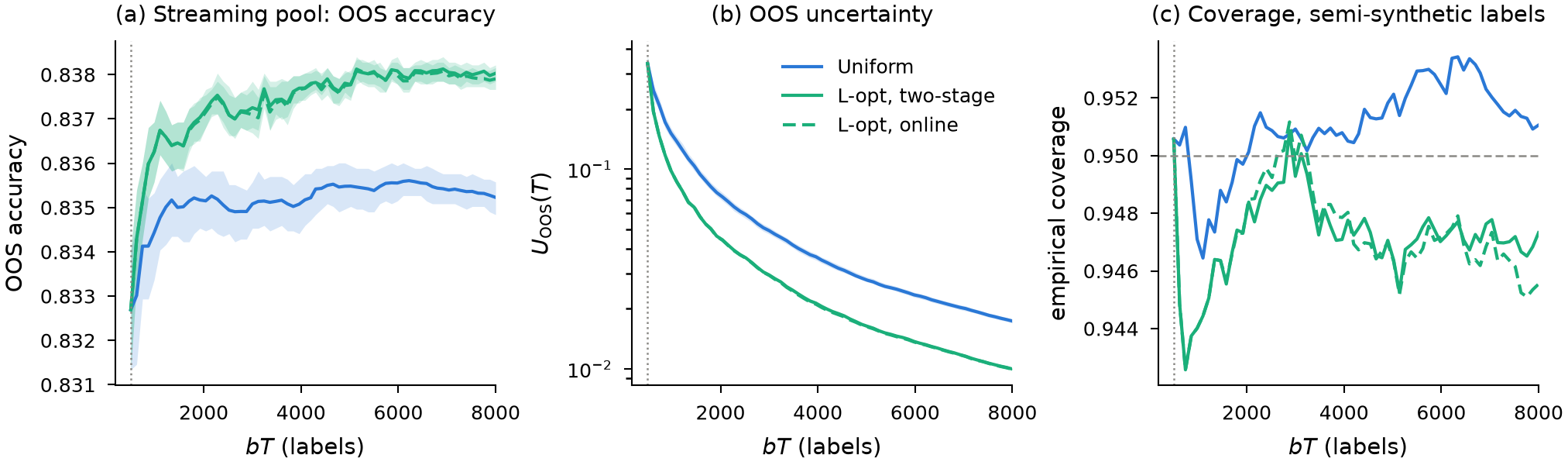}
    \caption{\Adult with a streaming pool. (a) Mean test accuracy and (b) median reported Wald uncertainty under real labels, with interquartile bands across $100$ paths. (c) Coverage pooled over test contrasts and $1000$ paths under semi-synthetic labels. The dotted lines mark $500$ common uniform labels, and the horizontal dashed line marks nominal $95\%$ coverage.}
    \label{fig:experiments-adult-streaming}
\end{figure}

For Wald uncertainty, we use the ordinary MLE and $U_{\rm OOS}(T)=N_{\rm test}^{-1}\sum_{i\in\mathrm{test}}x_i^\top I_T(\widehat w_T)^{-1}x_i$. Equivalently, $U_{\rm OOS}(T)=\tr(\widehat\Sigma_{\rm test}I_T(\widehat w_T)^{-1})$, where $\widehat\Sigma_{\rm test}=N_{\rm test}^{-1}\sum_{i\in\mathrm{test}}x_ix_i^\top$. This is the average squared reported Wald standard error for the test log-odds. 
The acquisition target uses the pool covariates, whereas the evaluation target uses the test covariates. We set $U_{\rm OOS}=+\infty$ if the ordinary MLE is not finite and take medians over all paths.

For predictive accuracy, each budget uses a ridge classifier $\widehat w_T^{\rm ridge}$ with $C=1$. Its predictions are $\widehat y_i=\mathbf 1\{x_i^\top\widehat w_T^{\rm ridge}>0\}$. With $8000$ labels from the streaming pool, the two-stage and online L-opt uncertainty medians are both about $0.57$ times the uniform median.

\subsection{Semi-synthetic \Adult}
\label{app:experimental-adult-semisynthetic}

We retain the \Adult covariates, preprocessing, split, and acquisition settings, and generate labels from a known logistic model. Let $\widehat w^{\rm pool}$ be the ordinary MLE of the real labels on the full pool. We set $w_0=(\beta_0,\kappa(\widehat w^{\rm pool}_{2:d})^\top)^\top$, choosing $(\beta_0,\kappa)$ to satisfy
\eqs*{
\operatorname{median}_{i\in\mathrm{pool}}|x_i^\top w_0|=1.5,\qquad \frac{1}{N_{\rm pool}}\sum_{i\in\mathrm{pool}}\sigmoid(x_i^\top w_0)=\bar y_{\rm pool}.
}
Here $\bar y_{\rm pool}=7841/32561\approx0.241$. Nested Brent root finding gives $\beta_0\approx-1.4371$ and $\kappa\approx0.5456$. For each of $1000$ replications, labels are drawn independently for all pool rows with $Y_i\sim\operatorname{Bernoulli}(\sigmoid(x_i^\top w_0))$ and revealed only when queried.

\begin{figure}[!htbp]
    \centering
    \includegraphics[width=\textwidth]{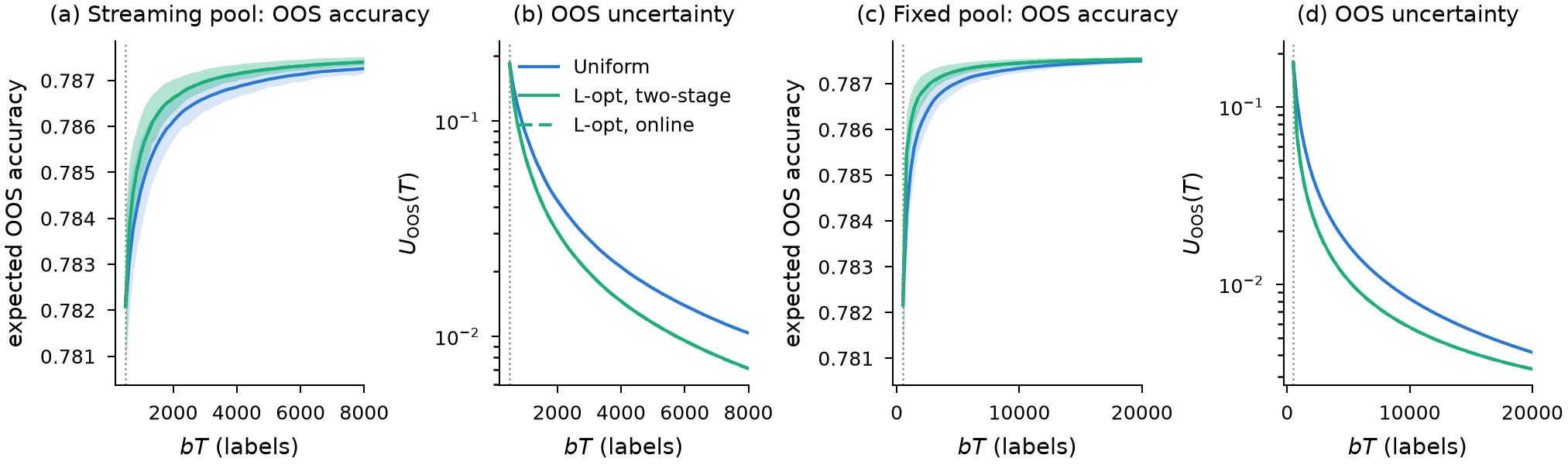}
    \caption{Semi-synthetic \Adult over $1000$ paths. Mean expected test accuracy and median reported Wald uncertainty for (a)--(b) the streaming pool and (c)--(d) the fixed pool. Shaded bands show interquartile ranges. The dotted lines mark $500$ common uniform labels.}
    \label{fig:experiments-adult-semisynthetic}
\end{figure}

Predictive performance is the conditional expected accuracy on the test covariates. With $p_i=\sigmoid(x_i^\top w_0)$ and ridge predictions $\widehat y_i$, it is $N_{\rm test}^{-1}\sum_{i\in\mathrm{test}}(\widehat y_ip_i+(1-\widehat y_i)(1-p_i))$. Figure~\ref{fig:experiments-adult-semisynthetic} shows smaller uncertainty for both L-opt procedures in both pool settings, with similar expected accuracies at larger budgets. At the final budgets, all three methods have expected accuracy close to the Bayes classifier's value of $0.788$.

For coverage, we evaluate $W_T$ at each test contrast $x=x_i$ and average $\mathbf 1\{|W_T(x_i)|\le1.96\}$ over all test rows and replications. This is pooled coverage, rather than a separate $95\%$ guarantee for every test contrast. Figure~\ref{fig:experiments-design}(f) reports fixed-pool coverage, which ranges from $0.944$ to $0.955$ across methods and evaluated budgets. Figure~\ref{fig:experiments-adult-streaming}(c) reports the streaming results.

\subsection{Additional acquisition rules}
\label{app:experimental-additional-rules}

\begin{figure}[H]
    \centering
    \includegraphics[width=\textwidth]{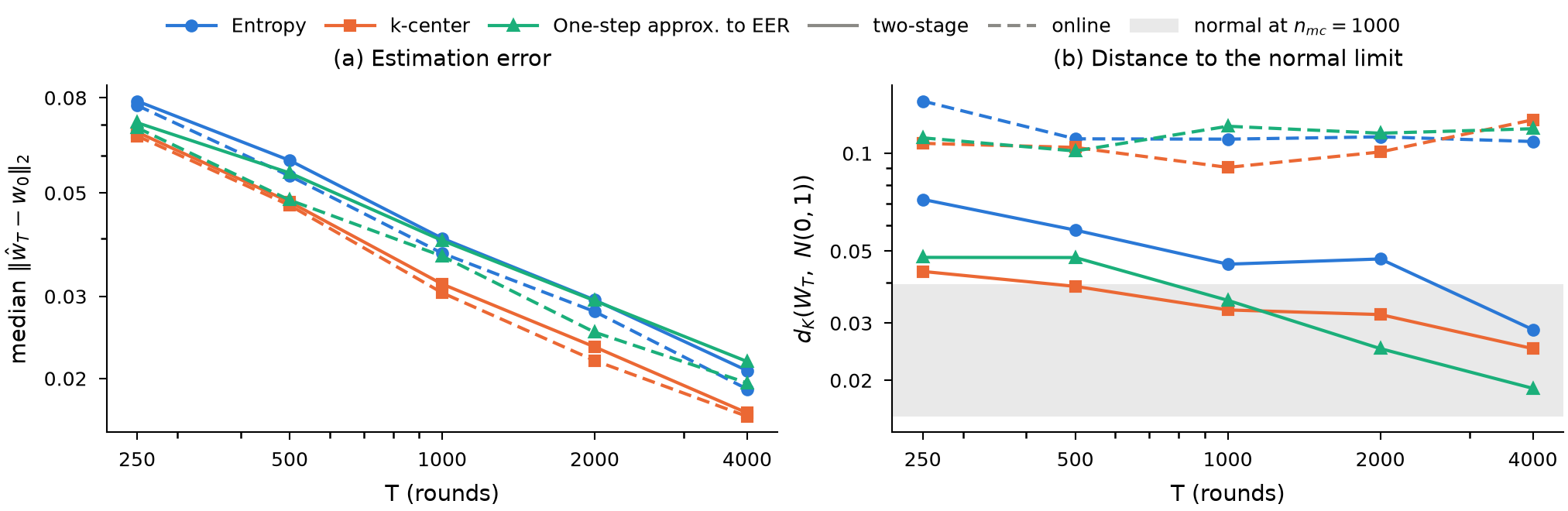}
    \caption{Experiment 6 with entropy, k-center, and a one-step approximation to EER. (a) Median estimation error across $1000$ paths. (b) Kolmogorov distance for the Wald statistic at contrast $e_1$. Solid curves show two-stage sampling and dashed curves show online sampling. The shaded band is the $5$--$95\%$ range of the Kolmogorov distance for $1000$ independent standard normal draws.}
    \label{fig:experiments-additional-rules}
\end{figure}

Experiment~6 uses the sources $P_+$ and $P_-$ of Experiment~1, with $w_0=(-1,1)^\top$ and inferential contrast $e_1$. The probability of selecting $P_+$ is $p_t=\Phi(-Z_{t-1})$, where $Z_{t-1}=\frac{r^\top\widetilde w_{t-1}}{(r^\top V_{t-1}^{-1}r)^{1/2}}$ and $r=(1,1)^\top$.

For each acquisition rule, we compare online sampling with two-stage sampling at $\tau=20$. The latter freezes both the acquisition estimate and the source selection probability after $\tau$.

With $\widetilde w=\widetilde w_{t-1}$, $V=V_{t-1}$, $p_x=\sigmoid(x^\top\widetilde w)$, and $q_x=p_x(1-p_x)$, entropy sampling uses
\eqs*{
s_t^{\rm entropy}(x)=-p_x\log p_x-(1-p_x)\log(1-p_x).
}
The k-center rule selects the batch sequentially. At each selection it maximizes $\min_{z\in\mathcal S}\|x-z\|_2$ over the remaining candidates, where $\mathcal S$ contains all previously acquired covariates and the earlier selections in the current batch. This rule uses no labels. Its online and two-stage versions differ only in whether the source selection probability continues to use new labels after $\tau$.

\begin{table}[!htbp]
    \caption{Experiment 6 coverage at $T=4000$ across $1000$ paths. The interval is the $95\%$ Clopper--Pearson interval for two-sided coverage. Lower and upper columns report coverage of the one-sided $95\%$ Wald bounds.}
    \label{tab:experiments-additional-coverage}
    \begin{center}
    \begin{tabular}{llrrrr}
    \hline
    Rule & Procedure & Two-sided & Interval & Lower & Upper \\
    \hline
    Entropy & Online & 0.936 & $[0.9190,0.9504]$ & 0.917 & 0.963 \\
    Entropy & Two-stage & 0.951 & $[0.9357,0.9635]$ & 0.940 & 0.958 \\
    k-center & Online & 0.922 & $[0.9036,0.9379]$ & 0.899 & 0.972 \\
    k-center & Two-stage & 0.949 & $[0.9335,0.9618]$ & 0.934 & 0.961 \\
    One-step approximation to EER & Online & 0.921 & $[0.9025,0.9370]$ & 0.897 & 0.960 \\
    One-step approximation to EER & Two-stage & 0.944 & $[0.9279,0.9574]$ & 0.941 & 0.950 \\
    \hline
    \end{tabular}
    \end{center}
\end{table}

We use a one-step approximation to expected error reduction (EER; \citealp{roy2001toward}), with score
\eqs*{
s_t^{\rm EER}(x)=R(\widetilde w)-\bigl(p_xR(w^+_{x,1})+(1-p_x)R(w^+_{x,0})\bigr),
}
where
\eqs*{
R(w)=\frac1m\sum_{z\in\mathcal X_t}\min\bigl(\sigmoid(z^\top w),1-\sigmoid(z^\top w)\bigr),\qquad
w^+_{x,y}=\widetilde w+\frac{(y-p_x)V^{-1}x}{1+q_xx^\top V^{-1}x}.
}
EER refits the model after adding the hypothetical pair $(x,y)$. We replace this refit by a single update $w^+_{x,y}$ from $\widetilde w$ using curvature $V$. The risk $R(w)$ averages over all $m$ current candidates. Entropy and EER select the $b$ highest-scoring candidates and label them together in active rounds.

Figure~\ref{fig:experiments-additional-rules} reports the median $\|\widehat w_T-w_0\|_2$ over all paths. Estimation error decreases over the evaluated horizons for all rules, whereas the distributions of the online Wald statistic retain substantially larger $d_K$ than their two-stage counterparts. Table~\ref{tab:experiments-additional-coverage} gives the corresponding coverage.

\begin{table}[p]
    \caption{Acquisition fallback diagnostics. Ridge-use columns are percentages. Last-round quantiles include the value $-1$ for paths that never use ridge. For experiment~3, each row applies to all six horizons, whose recorded diagnostics coincide. All experiment~5 rows use L-opt. Label-independent rules have no acquisition-fit rows. No unconverged acquisition MLE fits were recorded.}
    \label{tab:experiments-fallback}
    \begin{center}
    \begin{tabular}{llrrrrr}
    \hline
    Experiment & Method or setting & Ridge refits & Ridge at $\tau$ & \multicolumn{3}{c}{Last ridge round} \\
     & & (\%) & (\%) & Median & $90\%$ & Max. \\
    \hline
    e1 & Two-stage L-opt, $c=-1$ & 0.5125 & 0 & -1 & -1 & 2 \\
    e1 & Two-stage MaxDiff, $c=0$ & 0.505 & 0 & -1 & -1 & 2 \\
    e1 & Online L-opt, $c=-1$ & 0.0025625 & 0 & -1 & -1 & 2 \\
    e1 & Online L-opt, $c=0$ & 0.0025375 & 0 & -1 & -1 & 2 \\
    e1 & Online MaxDiff, $c=0$ & 0.002525 & 0 & -1 & -1 & 2 \\
    \hline
    e2 & D-opt & 11.315 & 0 & 2 & 3 & 4 \\
    e2 & L-opt (target) & 9.825 & 0 & 2 & 2 & 3 \\
    e2 & L-opt (rolling) & 10.03 & 0 & 2 & 2 & 4 \\
    e2 & L-opt (identity) & 10.095 & 0 & 2 & 3 & 3 \\
    \hline
    e3 & $p=0$, all horizons & 71 & 62.5 & 2 & 2 & 2 \\
    e3 & $p=1/2$, all horizons & 73.75 & 68 & 2 & 2 & 2 \\
    e3 & $p=1$, all horizons & 75.5 & 71.5 & 2 & 2 & 2 \\
    \hline
    e4 & $\tau=20$ & 0.5125 & 0 & -1 & -1 & 2 \\
    e4 & $\tau=40$ & 0.25625 & 0 & -1 & -1 & 2 \\
    e4 & $\tau=80$ & 0.128125 & 0 & -1 & -1 & 2 \\
    e4 & $\tau=200$ & 0.05125 & 0 & -1 & -1 & 2 \\
    e4 & $\tau=400$ & 0.025625 & 0 & -1 & -1 & 2 \\
    e4 & $\tau=800$ & 0.0128125 & 0 & -1 & -1 & 2 \\
    e4 & $\tau=2000$ & 0.005125 & 0 & -1 & -1 & 2 \\
    e4 & $\tau=3200$ & 0.00320313 & 0 & -1 & -1 & 2 \\
    e4 & Online & 0.0025625 & 0 & -1 & -1 & 2 \\
    \hline
    e5 & Stream, real, two-stage & 2.28 & 0 & 2 & 3 & 4 \\
    e5 & Stream, real, online & 0.4275 & 0 & 2 & 3 & 4 \\
    e5 & Stream, semi-synth., two-stage & 1.664 & 0 & 1 & 2 & 4 \\
    e5 & Stream, semi-synth., online & 0.312 & 0 & 1 & 2 & 4 \\
    e5 & Fixed, real, two-stage & 2.28 & 0 & 2 & 3 & 4 \\
    e5 & Fixed, real, online & 0.171 & 0 & 2 & 3 & 4 \\
    e5 & Fixed, semi-synth., two-stage & 1.556 & 0 & 1 & 2 & 3 \\
    e5 & Fixed, semi-synth., online & 0.1167 & 0 & 1 & 2 & 3 \\
    \hline
    e6 & Two-stage entropy & 1.205 & 0 & -1 & 1 & 4 \\
    e6 & Online entropy & 0.006025 & 0 & -1 & 1 & 4 \\
    e6 & Two-stage EER & 1.25 & 0 & -1 & 1 & 5 \\
    e6 & Online EER & 0.00625 & 0 & -1 & 1 & 5 \\
    \hline
    \end{tabular}
    \end{center}
\end{table}

%% file: appendix/quantitative_wald_coverage.tex
\clearpage
{
\section{Quantitative coverage for the two-stage Wald bound}
\label{app:quantitative-wald}

\begin{lemma}[Conditional score approximation]
\label{lem:quantitative-score}
Under Assumption~\ref{ass:two-stage}, let $u$ be a $\mathcal D_T$-measurable unit vector. On designs with $\lambda_T>0$ and $K^2\tau_T/(4\lambda_T)\le 1/2$, the projected score $Z(u)=u^\top A_T^{-1/2}S_T(w_0)$ satisfies
\[
 d_K\bigl(\mathcal L(Z(u)\mid\mathcal D_T),N(0,1)\bigr)\le b_T,\qquad b_T=\frac{\sqrt{2}C_{\rm BE}K}{\sqrt{\lambda_T}}+\frac{\|S_T^0(w_0)\|_2}{\sqrt{2\pi\lambda_T}}+\frac{K^2\tau_T}{4\sqrt{2\pi e}\,\lambda_T},
\]
where $C_{\rm BE}$ is a universal Berry--Esseen constant. Under Assumption~\ref{ass:info-growth}, the bound holds with probability tending to one and $b_T=O_p((1+\sqrt{\tau_T})/\sqrt{\lambda_T})$.
\end{lemma}

Throughout the following proofs, write $c_T=K/\sqrt{\lambda_T}$ on designs with $\lambda_T>0$.

\begin{proof}
Given $\mathcal D_T$, the first-stage labels are fixed and the second-stage labels are independent Bernoulli variables with success probabilities $p_t(w_0)$, as in the proof of Lemma~\ref{lem:conditional-score-clt}. Put $a_t=u^\top A_T^{-1/2}X_t$. The conditional mean $m$ and variance $v^2$ of $Z(u)$ satisfy
\[
\begin{aligned}
 m&=u^\top A_T^{-1/2}S_T^0(w_0),\qquad Z(u)-m=\sum_{t>\tau_T}a_t(Y_t-p_t(w_0)),\\
 v^2&=\sum_{t>\tau_T}q_t^\star a_t^2.
\end{aligned}
\]
Since $\sum_{t=1}^Tq_t^\star a_t^2=u^\top A_T^{-1/2}A_T A_T^{-1/2}u=1$ and $|a_t|\le c_T$,
\[
 0\le 1-v^2=\sum_{t\le\tau_T}q_t^\star a_t^2\le \frac{c_T^2\tau_T}{4}\le\frac12,\qquad |m|\le\frac{\|S_T^0(w_0)\|_2}{\sqrt{\lambda_T}}.
\]

For $t>\tau_T$, the conditional absolute third moment of $Y_t-p_t(w_0)$ is at most its second moment $q_t^\star$, since $|Y_t-p_t(w_0)|\le1$. Applying the Berry--Esseen inequality to the centered sum conditional on $\mathcal D_T$ \citep[Theorem~3.6]{chen2011normal} gives
\[
\begin{aligned}
 d_K\bigl(\mathcal L(Z(u)\mid\mathcal D_T),N(m,v^2)\bigr)&\le\frac{C_{\rm BE}}{v^3}\sum_{t>\tau_T}|a_t|^3q_t^\star\\
 &\le\frac{C_{\rm BE}c_T}{v^3}\sum_{t>\tau_T}a_t^2q_t^\star
 =\frac{C_{\rm BE}c_T}{v}\le\sqrt{2}C_{\rm BE}c_T.
\end{aligned}
\]

To compare the two Gaussian laws at a cutoff $z$, set $y=z-m$. The triangle inequality gives
\[
 \big|\Phi((z-m)/v)-\Phi(z)\big|\le\big|\Phi(y/v)-\Phi(y)\big|+\big|\Phi(y)-\Phi(z)\big|.
\]
Let $\varphi$ denote the standard normal density. Since $\sup_s |s|\varphi(s)=1/\sqrt{2\pi e}$, for $r>0$ we have
\[
 \left|\frac{d}{dr}\Phi(y/r)\right|=\frac{|y/r|\varphi(y/r)}{r}\le\frac{1}{r\sqrt{2\pi e}}.
\]
Integrating from $v$ to $1$ for the first term and using $|y-z|=|m|$ for the second gives
\[
\begin{aligned}
 \big|\Phi(y/v)-\Phi(y)\big|&\le\int_v^1\frac{|y/r|\varphi(y/r)}{r}\,dr\le\frac{|\log v|}{\sqrt{2\pi e}},\\
 \big|\Phi(y)-\Phi(z)\big|&\le |m|\sup_s\varphi(s)=\frac{|m|}{\sqrt{2\pi}}.
\end{aligned}
\]
Here $v^2\in[1/2,1]$, so $|\log v|=\tfrac12\int_{v^2}^1 ds/s\le1-v^2$. Taking the supremum over $z$ and adding the Berry--Esseen bound yields $b_T$. Finally, $\|S_T^0(w_0)\|_2=O_p(\sqrt{\tau_T})$ by the proof of Lemma~\ref{lem:first-stage-negligible}, and $\tau_T/\lambda_T\pto0$ under Assumption~\ref{ass:info-growth}. Substitution in $b_T$ gives the stated rate.
\end{proof}

\begin{proof}[Proof of Theorem~\ref{thm:quantitative-wald}]
Take $u=u_T(x)=A_T^{-1/2}x/(x^\top A_T^{-1}x)^{1/2}$, and write $Z=Z(u)$, $W=W_T(x,x^\top w_0)$ and $z=z_{1-\alpha}$. Set $W=+\infty$ if the lower bound cannot be constructed. Let $D_z=\{W\le z<Z\}\cup\{Z\le z<W\}$ be the event that the two decisions differ. Since $\Phi(z)=1-\alpha$, Lemma~\ref{lem:quantitative-score} gives
\[
 \big|\mathbb P(W\le z\mid\mathcal D_T)-(1-\alpha)\big|\le b_T+\mathbb P(D_z\mid\mathcal D_T).
\]
Set $R=4\|S_T(w_0)\|_{A_T^{-1}}$ and $\mathcal E=\{c_T R\le1/4\}$. Split the remaining probability as
\begin{align*}
 \mathbb P(D_z\mid\mathcal D_T)&=\mathbb P(D_z\cap\mathcal E\mid\mathcal D_T)+\mathbb P(D_z\cap\mathcal E^c\mid\mathcal D_T)\\
 &\le\mathbb P(D_z\cap\mathcal E\mid\mathcal D_T)+\mathbb P(\mathcal E^c\mid\mathcal D_T).
\end{align*}
We work on designs satisfying $\lambda_T>0$, $c_T\le1/2$ and $c_T^2\tau_T/4\le1/2$, which have probability tending to one under Assumption~\ref{ass:info-growth}.

\smallskip\noindent\emph{Step 1-i. Localize the MLE on $\mathcal E$.}
Use the local coordinates $b=A_T^{1/2}(w-w_0)$ and write $f(b)=L_T(w_0+A_T^{-1/2}b)$. Since $|(\log q)'|\le1$, for every $t$,
\[
 \left|\log\frac{q_t(w_0+A_T^{-1/2}b)}{q_t^\star}\right|\le |X_t^\top A_T^{-1/2}b|\le c_T\|b\|_2.
\]
Exponentiating gives
\[
 e^{-c_T\|b\|_2}q_t^\star\le q_t(w_0+A_T^{-1/2}b)\le e^{c_T\|b\|_2}q_t^\star.
\]
Set $v_t=A_T^{-1/2}X_t$. Since $v_tv_t^\top\succeq0$, multiplying by $v_tv_t^\top$ preserves the inequalities in the positive semidefinite order. Summing over $t$ gives
\[
 e^{-c_T\|b\|_2}\sum_t q_t^\star v_tv_t^\top\preceq\sum_t q_t(w_0+A_T^{-1/2}b)v_tv_t^\top\preceq e^{c_T\|b\|_2}\sum_t q_t^\star v_tv_t^\top.
\]
By definition, $\sum_t q_t^\star v_tv_t^\top=A_T^{-1/2}A_T A_T^{-1/2}=I_d$. By the chain rule,
\[
 -\nabla^2 f(b)=A_T^{-1/2}I_T(w_0+A_T^{-1/2}b)A_T^{-1/2}=\sum_{t=1}^Tq_t(w_0+A_T^{-1/2}b)v_tv_t^\top.
\]
Substitution gives
\begin{equation}\label{eq:wald-local-curvature}
 e^{-c_T\|b\|_2}I_d\preceq -\nabla^2 f(b)\preceq e^{c_T\|b\|_2}I_d .
\end{equation}
On $\mathcal E$, $-\nabla^2 f(b)\succeq (3/4)I_d$ for $\|b\|_2\le R$. If $R>0$, Taylor's formula on $\|b\|_2=R$ gives
\begin{align*}
 f(b)-f(0)&=b^\top A_T^{-1/2}S_T(w_0)+\int_0^1(1-s)b^\top\nabla^2 f(sb)b\,ds\\
 &\le R\|S_T(w_0)\|_{A_T^{-1}}-3R^2/8=-R^2/8<0.
\end{align*}
The maximum of $f$ over the closed ball $\|b\|_2\le R$ is attained in its interior. Full rank gives strict concavity, so this is the unique global maximum. If $R=0$, the score vanishes at $b=0$, which is then the unique maximum. Thus $\|\zeta_T\|_2=\|A_T^{1/2}(\widehat w_T-w_0)\|_2\le R$ on $\mathcal E$.

\smallskip\noindent\emph{Step 1-ii. Bound the Wald approximation error on $\mathcal E$.}
The chain rule gives $\frac{d}{ds}\nabla f(s\zeta_T)=\nabla^2 f(s\zeta_T)\zeta_T$. Since $\nabla f(0)=A_T^{-1/2}S_T(w_0)$ and $\nabla f(\zeta_T)=0$, integration from $s=0$ to $s=1$ gives
\[
 A_T^{-1/2}S_T(w_0)=\nabla f(0)-\nabla f(\zeta_T)=\int_0^1-\nabla^2 f(s\zeta_T)\zeta_T\,ds.
\]
Subtracting $\zeta_T$ gives
\[
 A_T^{-1/2}S_T(w_0)-\zeta_T=\int_0^1\bigl(-\nabla^2 f(s\zeta_T)-I_d\bigr)\zeta_T\,ds.
\]
For $0\le s\le1$, the curvature bound \eqref{eq:wald-local-curvature} at $b=s\zeta_T$ gives $\|-\nabla^2 f(s\zeta_T)-I_d\|_{\mathrm{op}}\le e^{c_T\|\zeta_T\|_2}-1$. Taking norms in the integral yields
\begin{align*}
 \|\zeta_T-A_T^{-1/2}S_T(w_0)\|_2&\le (e^{c_T\|\zeta_T\|_2}-1)\|\zeta_T\|_2
 \le C c_T\|\zeta_T\|_2^2 .
\end{align*}
For the standard error, let $r>0$ satisfy $r^2=(x^\top A_T^{-1}x)/(x^\top I_T(\widehat w_T)^{-1}x)$. By the chain rule, $-\nabla^2 f(\zeta_T)=A_T^{-1/2}I_T(\widehat w_T)A_T^{-1/2}$. The definition of $u$ then gives
\[
 u^\top(-\nabla^2 f(\zeta_T))^{-1}u=\frac{x^\top I_T(\widehat w_T)^{-1}x}{x^\top A_T^{-1}x}=r^{-2}.
\]
Take $b=\zeta_T$ in \eqref{eq:wald-local-curvature}. Inverting reverses the matrix inequalities. Taking the quadratic form along the unit vector $u$ yields
\[
 e^{-c_T\|\zeta_T\|_2}\le r^{-2}\le e^{c_T\|\zeta_T\|_2},\qquad |\log r|\le\tfrac12 c_T\|\zeta_T\|_2.
\]
On $\mathcal E$, $c_T\|\zeta_T\|_2\le1/4$. Using $|e^y-1|\le e^{|y|}|y|$ with $y=\log r$, we obtain
\[
 |r-1|\le e^{|\log r|}|\log r|\le\tfrac12 e^{1/8}c_T\|\zeta_T\|_2.
\]
Substituting $W=r u^\top\zeta_T$ gives
\begin{align*}
 |W-Z|&=\left|(r-1)u^\top\zeta_T+u^\top(\zeta_T-A_T^{-1/2}S_T(w_0))\right|\\
 &\le C_0 c_T\|S_T(w_0)\|_{A_T^{-1}}^2 .
\end{align*}

\smallskip\noindent\emph{Step 1-iii. Bound the probability of crossing $z$ on $\mathcal E$.}
On $D_z$, the cutoff $z$ lies between $W$ and $Z$, so $|Z-z|\le |W-Z|$. By the preceding bound, on $D_z\cap\mathcal E$ we therefore have
\[
 z-C_0 c_T\|S_T(w_0)\|_{A_T^{-1}}^2\le Z\le z+C_0 c_T\|S_T(w_0)\|_{A_T^{-1}}^2.
\]
The half-width depends on the same score $S_T(w_0)$ as $Z$. We split the observations into $B_1=\{1,\ldots,k\}$ and $B_2=\{k+1,\ldots,T\}$ so that one block can determine the endpoints of a fixed interval for the other block. Write $S_{B_j}=\sum_{t\in B_j}X_t(Y_t-p_t(w_0))$ and $Z_j=u^\top A_T^{-1/2}S_{B_j}$. For a split chosen from the design, the two block scores are independent given $\mathcal D_T$, since the first-stage labels are fixed and the second-stage labels are conditionally independent.

To choose $k$, consider the probability that $Z_j$ falls in a fixed interval $[a,b]$. Write $m_j$ and $s_j^2$ for the conditional mean and variance of $Z_j$ given $\mathcal D_T$, and $F_j$ for its conditional distribution function. For $s_j>0$, the conditional Berry--Esseen inequality in the proof of Lemma~\ref{lem:quantitative-score} applies to $Z_j-m_j$ with error at most $C_{\rm BE}c_T/s_j$. At the lower endpoint we use $F_j(a^-)$, for which the same estimate holds by continuity of the Gaussian distribution function. Thus
\begin{align*}
 \mathbb P(a\le Z_j\le b\mid\mathcal D_T)&=F_j(b)-F_j(a^-)\\
 &\le \Phi((b-m_j)/s_j)-\Phi((a-m_j)/s_j)+\frac{2C_{\rm BE}c_T}{s_j}\\
 &\le \frac{b-a}{s_j\sqrt{2\pi}}+\frac{2C_{\rm BE}c_T}{s_j}.
\end{align*}
The denominator $s_j$ shows why we split by conditional variance. To bound the last expression by $C(b-a+c_T)$ for either block, we keep both $s_1$ and $s_2$ bounded away from zero. Let $a_t=u^\top A_T^{-1/2}X_t$ as in the proof of Lemma~\ref{lem:quantitative-score}. Each second-stage observation contributes $q_t^\star a_t^2$ to the conditional variance of its block score. Set
\[
 v^2=\sum_{t>\tau_T}q_t^\star a_t^2\ge1/2,\qquad k=\min\left\{\ell\in\{\tau_T+1,\ldots,T\}:\sum_{t=\tau_T+1}^{\ell}q_t^\star a_t^2\ge v^2/2\right\}.
\]
Since $q_k^\star a_k^2\le c_T^2/4\le1/16$, the first block exceeds half the total variance by at most $1/16$. Thus
\[
 s_1^2=\sum_{\tau_T<t\le k}q_t^\star a_t^2\in[v^2/2,v^2/2+1/16],\qquad s_2^2=v^2-s_1^2\ge v^2/2-1/16\ge3/16.
\]

Since $S_T(w_0)=S_{B_1}+S_{B_2}$, the triangle inequality gives
\[
 C_0 c_T\|S_T(w_0)\|_{A_T^{-1}}^2\le\max(r_1,r_2),\qquad r_j=4C_0 c_T\|S_{B_j}\|_{A_T^{-1}}^2.
\]
Thus $D_z\cap\mathcal E$ implies $|Z-z|\le r_1$ or $|Z-z|\le r_2$. For the first event, conditioning on $\mathcal D_T$ and $S_{B_1}$ fixes $Z_1$ and $r_1$. Since $Z=Z_1+Z_2$, the event becomes
\[
 z-Z_1-r_1\le Z_2\le z-Z_1+r_1.
\]
By conditional independence, the fixed-interval bound $C(b-a+c_T)$ applies to $Z_2$ given $\mathcal D_T$ and $S_{B_1}$. The interval centered at $z-Z_1$ has length $2r_1$, so
\[
 \mathbb P(|Z-z|\le r_1\mid\mathcal D_T,S_{B_1})\le C(2r_1+c_T).
\]
Interchanging the blocks gives the same inequality for $r_2$. Taking expectations over the respective block scores conditional on $\mathcal D_T$ and applying the union bound gives
\begin{align*}
 \mathbb P(D_z\cap\mathcal E\mid\mathcal D_T)&\le\sum_{j=1}^2\mathbb P(|Z-z|\le r_j\mid\mathcal D_T)\\
 &\le C\sum_{j=1}^2\big(\mathbb E(r_j\mid\mathcal D_T)+c_T\big).
\end{align*}

By the definition of the half-widths $r_j$,
\[
 \sum_{j=1}^2\mathbb E(r_j\mid\mathcal D_T)=4C_0 c_T\sum_{j=1}^2\mathbb E\big(\|S_{B_j}\|_{A_T^{-1}}^2\mid\mathcal D_T\big).
\]
The conditional means of $S_{B_1}$ and $S_{B_2}$ are $S_T^0(w_0)$ and zero, respectively. Conditional independence and the zero mean of $S_{B_2}$ give $\mathbb E(S_{B_1}^\top A_T^{-1}S_{B_2}\mid\mathcal D_T)=0$. The conditional covariances sum to $A_T^+\preceq A_T$, so
\begin{align*}
 \sum_{j=1}^2\mathbb E\big(\|S_{B_j}\|_{A_T^{-1}}^2\mid\mathcal D_T\big)&=\mathbb E\big(\|S_T(w_0)\|_{A_T^{-1}}^2\mid\mathcal D_T\big)\\
 &=\|S_T^0(w_0)\|_{A_T^{-1}}^2+\tr(A_T^{-1/2}A_T^+A_T^{-1/2})\le\|S_T^0(w_0)\|_{A_T^{-1}}^2+d .
\end{align*}
Substituting this second-moment bound in the union bound gives
\[
 \mathbb P(D_z\cap\mathcal E\mid\mathcal D_T)\le C c_T\big(1+d+\|S_T^0(w_0)\|_{A_T^{-1}}^2\big).
\]

\smallskip\noindent\emph{Step 2. Bound the probability of $\mathcal E^c$.}
Since $R=4\|S_T(w_0)\|_{A_T^{-1}}$, we have $\mathcal E^c=\{16c_T\|S_T(w_0)\|_{A_T^{-1}}>1\}$. Applying conditional Markov's inequality to the square gives
\[
 \mathbb P(\mathcal E^c\mid\mathcal D_T)\le 256c_T^2\mathbb E\big(\|S_T(w_0)\|_{A_T^{-1}}^2\mid\mathcal D_T\big)\le 256c_T^2\big(d+\|S_T^0(w_0)\|_{A_T^{-1}}^2\big).
\]
Combining the bounds from Steps 1-iii and 2 and using $c_T\le1/2$ yields
\[
 \big|\mathbb P(W\le z\mid\mathcal D_T)-(1-\alpha)\big|\le b_T+\frac{CK}{\sqrt{\lambda_T}}\big(1+d+\|S_T^0(w_0)\|_{A_T^{-1}}^2\big).
\]
Lemma~\ref{lem:first-stage-negligible} gives $\|S_T^0(w_0)\|_{A_T^{-1}}=o_p(1)$. The result follows from the rate for $b_T$ in Lemma~\ref{lem:quantitative-score}.
\end{proof}
}

%% file: references.bib
@article{lai1982least,
  title = {Least Squares Estimates in Stochastic Regression Models with Applications to Identification and Control of Dynamic Systems},
  author = {Lai, Tze Leung and Wei, Ching Zong},
  journal = {The Annals of Statistics},
  volume = {10},
  number = {1},
  pages = {154--166},
  year = {1982},
  publisher = {Institute of Mathematical Statistics},
  doi = {10.1214/aos/1176345697}
}

@article{abbasi2011online,
  author  = {Abbasi-Yadkori, Yasin and P{\'{a}}l, D{\'{a}}vid and Szepesv{\'{a}}ri, Csaba},
  title   = {Online least squares estimation with self-normalized processes: An application to bandit problems},
  journal = {arXiv preprint arXiv:1102.2670},
  year    = {2011}
}

@article{hadad2021confidence,
  title = {Confidence Intervals for Policy Evaluation in Adaptive Experiments},
  author = {Hadad, Vitor and Hirshberg, David A. and Zhan, Ruohan and Wager, Stefan and Athey, Susan},
  journal = {Proceedings of the National Academy of Sciences},
  volume = {118},
  number = {15},
  pages = {e2014602118},
  year = {2021},
  doi = {10.1073/pnas.2014602118}
}

@article{fan2025linucb,
  title = {Statistical Inference under Adaptive Sampling with LinUCB},
  author = {Fan, Wei and Tan, Kevin and Wei, Yuting},
  journal = {arXiv preprint arXiv:2512.00222},
  year = {2025},
  url = {https://arxiv.org/abs/2512.00222}
}

@inproceedings{deshpande2018accurate,
  title = {Accurate Inference for Adaptive Linear Models},
  author = {Deshpande, Yash and Mackey, Lester and Syrgkanis, Vasilis and Taddy, Matt},
  booktitle = {International Conference on Machine Learning},
  pages = {1194--1203},
  year = {2018},
  publisher = {PMLR},
  url = {https://proceedings.mlr.press/v80/deshpande18a.html}
}

@book{hall1980martingale,
title = {Martingale Limit Theory and Its Application},
author = {Hall, Peter and Heyde, Christopher C.},
series = {Probability and Mathematical Statistics},
publisher = {Academic Press},
year = {1980},
isbn = {9780123193506}
}

@book{vandervaart1998asymptotic,
title = {Asymptotic Statistics},
author = {van der Vaart, Aad W.},
series = {Cambridge Series in Statistical and Probabilistic Mathematics},
publisher = {Cambridge University Press},
year = {1998},
doi = {10.1017/CBO9780511802256},
isbn = {9780521784504}
}

@article{bibaut2025demystifying,
title = {Demystifying Inference After Adaptive Experiments},
author = {Bibaut, Aur{'e}lien and Kallus, Nathan},
journal = {Annual Review of Statistics and Its Application},
volume = {12},
pages = {407--423},
year = {2025},
doi = {10.1146/annurev-statistics-040522-015431}
}

@article{zhang2021optimalsampling,
  author  = {Zhang, Tao and Ning, Yang and Ruppert, David},
  title   = {Optimal Sampling for Generalized Linear Models Under Measurement Constraints},
  journal = {Journal of Computational and Graphical Statistics},
  year    = {2021},
  volume  = {30},
  number  = {1},
  pages   = {106--114},
  doi     = {10.1080/10618600.2020.1778483}
}

@article{wang2024unweighted,
  author  = {Wang, Jing and Wang, HaiYing and Xiong, Shifeng},
  title   = {Unweighted estimation based on optimal sample under measurement constraints},
  journal = {Canadian Journal of Statistics},
  year    = {2024},
  volume  = {52},
  number  = {1},
  pages   = {291--309},
  doi     = {10.1002/cjs.11753}
}

@inproceedings{zhang2021statistical,
  title={Statistical Inference with M-Estimators on Adaptively Collected Data},
  author={Zhang, Kelly W. and Janson, Lucas and Murphy, Susan A.},
  booktitle={Advances in Neural Information Processing Systems},
  volume={34},
  year={2021}
}

@inproceedings{shen2025active,
  title = {Active Reward Modeling: Adaptive Preference Labeling for Large Language Model Alignment},
  author = {Shen, Yunyi and Sun, Hao and Ton, Jean-Francois},
  booktitle = {Proceedings of the 42nd International Conference on Machine Learning},
  series = {Proceedings of Machine Learning Research},
  volume = {267},
  pages = {54410--54430},
  year = {2025},
  publisher = {PMLR},
  url = {https://proceedings.mlr.press/v267/shen25c.html}
}

@article{christensen2026adaptive,
  title = {Asymptotic Properties of Adaptive Designs},
  author = {Christensen, Dennis and Stoltenberg, Emil Aas and Hjort, Nils Lid},
  journal = {Stochastic Processes and their Applications},
  volume = {196},
  pages = {104922},
  year = {2026},
  doi = {10.1016/j.spa.2026.104922}
}

@article{wynn1970,
  title = {The Sequential Generation of {D}-Optimum Experimental Designs},
  author = {Wynn, Henry P.},
  journal = {The Annals of Mathematical Statistics},
  volume = {41},
  number = {5},
  pages = {1655--1664},
  year = {1970},
  publisher = {Institute of Mathematical Statistics},
  doi = {10.1214/aoms/1177696809}
}

@article{pronzato2010,
  title = {One-Step Ahead Adaptive {D}-Optimal Design on a Finite Design Space Is Asymptotically Optimal},
  author = {Pronzato, Luc},
  journal = {Metrika},
  volume = {71},
  number = {2},
  pages = {219--238},
  year = {2010},
  publisher = {Springer},
  doi = {10.1007/s00184-008-0227-y}
}

@inproceedings{tamkin2022active,
  title={Active Learning Helps Pretrained Models Learn the Intended Task},
  author={Tamkin, Alex and Nguyen, Dat and Deshpande, Salil and Mu, Jesse and Goodman, Noah},
  booktitle={Advances in Neural Information Processing Systems},
  volume={35},
  year={2022}
}

@article{bucher2019note,
  title={A note on conditional versus joint unconditional weak convergence in bootstrap consistency results},
  author={B{\"u}cher, Axel and Kojadinovic, Ivan},
  journal={Journal of Theoretical Probability},
  volume={32},
  number={3},
  pages={1145--1165},
  year={2019},
  publisher={Springer},
  doi={10.1007/s10959-018-0823-3}
}

@article{huan2024optimal,
  author  = {Huan, Xun and Jagalur, Jayanth and Marzouk, Youssef},
  title   = {Optimal Experimental Design: Formulations and Computations},
  journal = {Acta Numerica},
  volume  = {33},
  pages   = {715--840},
  year    = {2024},
  doi     = {10.1017/S0962492924000023}
}

@article{sourati2017asymptotic,
  author  = {Jamshid Sourati and Murat Akcakaya and Todd K. Leen and Deniz Erdogmus and Jennifer G. Dy},
  title   = {Asymptotic Analysis of Objectives Based on Fisher Information in Active Learning},
  journal = {Journal of Machine Learning Research},
  year    = {2017},
  volume  = {18},
  number  = {34},
  pages   = {1--41},
  url     = {http://jmlr.org/papers/v18/15-104.html}
}

@inproceedings{settles2008analysis,
  author    = {Settles, Burr and Craven, Mark},
  title     = {An Analysis of Active Learning Strategies for Sequence Labeling Tasks},
  booktitle = {Proceedings of the 2008 Conference on Empirical Methods in Natural Language Processing},
  pages     = {1070--1079},
  address   = {Honolulu, Hawaii},
  publisher = {Association for Computational Linguistics},
  year      = {2008}
}

@inproceedings{chen2023firal,
  author    = {Chen, Youguang and Biros, George},
  title     = {{FIRAL}: An Active Learning Algorithm for Multinomial Logistic Regression},
  booktitle = {Advances in Neural Information Processing Systems},
  volume    = {36},
  year      = {2023},
  doi       = {10.52202/075280-2877}
}

@techreport{tropp2011matrixmartingales,
  author      = {Tropp, Joel A.},
  title       = {User-Friendly Tail Bounds for Matrix Martingales},
  institution = {California Institute of Technology},
  type        = {ACM Technical Report},
  number      = {2011-01},
  year        = {2011}
}

@article{chen1999strong,
  author  = {Chen, Kani and Hu, Inchi and Ying, Zhiliang},
  title   = {Strong consistency of maximum quasi-likelihood estimators in generalized linear models with fixed and adaptive designs},
  journal = {The Annals of Statistics},
  volume  = {27},
  number  = {4},
  pages   = {1155--1163},
  year    = {1999},
  doi     = {10.1214/aos/1017938919}
}

@inproceedings{liu2014robust,
  author    = {Liu, Anqi and Ziebart, Brian D.},
  title     = {Robust Classification Under Sample Selection Bias},
  booktitle = {Advances in Neural Information Processing Systems},
  volume    = {27},
  year      = {2014},
  url       = {https://proceedings.neurips.cc/paper_files/paper/2014/hash/3c5882a72c072a68dc50d4091eae11df-Abstract.html}
}

@inproceedings{evci2022head2toe,
  author    = {Evci, Utku and Dumoulin, Vincent and Larochelle, Hugo and Mozer, Michael C.},
  title     = {{Head2Toe}: Utilizing Intermediate Representations for Better Transfer Learning},
  booktitle = {Proceedings of the 39th International Conference on Machine Learning},
  series    = {Proceedings of Machine Learning Research},
  volume    = {162},
  pages     = {6009--6033},
  year      = {2022},
  url       = {https://proceedings.mlr.press/v162/evci22a.html}
}

@inproceedings{chaudhuri2015convergence,
  author    = {Chaudhuri, Kamalika and Kakade, Sham M. and Netrapalli, Praneeth and Sanghavi, Sujay},
  title     = {Convergence Rates of Active Learning for Maximum Likelihood Estimation},
  booktitle = {Advances in Neural Information Processing Systems},
  volume    = {28},
  year      = {2015},
  url       = {https://proceedings.neurips.cc/paper/2015/hash/ca9c267dad0305d1a6308d2a0cf1c39c-Abstract.html}
}

@article{khamaru2025near,
  author  = {Khamaru, Koulik and Deshpande, Yash and Lattimore, Tor and Mackey, Lester and Wainwright, Martin J.},
  title   = {Near-optimal Inference in Adaptive Linear Regression},
  journal = {The Annals of Statistics},
  volume  = {53},
  number  = {6},
  pages   = {2329--2355},
  year    = {2025},
  doi     = {10.1214/24-AOS2450}
}

@article{lin2025semiparametric,
  author  = {Lin, Licong and Khamaru, Koulik and Wainwright, Martin J.},
  title   = {Semiparametric Inference Based on Adaptively Collected Data},
  journal = {The Annals of Statistics},
  volume  = {53},
  number  = {3},
  pages   = {989--1014},
  year    = {2025},
  doi     = {10.1214/24-AOS2485}
}

@inproceedings{farquhar2021statistical,
  author    = {Farquhar, Sebastian and Gal, Yarin and Rainforth, Tom},
  title     = {On Statistical Bias in Active Learning: How and When to Fix It},
  booktitle = {International Conference on Learning Representations},
  year      = {2021}
}

@article{angelopoulos2023prediction,
  author  = {Angelopoulos, Anastasios N. and Bates, Stephen and Fannjiang, Clara and Jordan, Michael I. and Zrnic, Tijana},
  title   = {Prediction-powered Inference},
  journal = {Science},
  volume  = {382},
  number  = {6671},
  pages   = {669--674},
  year    = {2023},
  doi     = {10.1126/science.adi6000}
}

@article{zrnic2024cross,
  author  = {Zrnic, Tijana and Cand{\`e}s, Emmanuel J.},
  title   = {Cross-prediction-powered Inference},
  journal = {Proceedings of the National Academy of Sciences},
  volume  = {121},
  number  = {15},
  pages   = {e2322083121},
  year    = {2024},
  doi     = {10.1073/pnas.2322083121}
}

@inproceedings{zrnic2024active,
  author    = {Zrnic, Tijana and Cand{\`e}s, Emmanuel J.},
  title     = {Active Statistical Inference},
  booktitle = {Proceedings of the 41st International Conference on Machine Learning},
  series    = {Proceedings of Machine Learning Research},
  volume    = {235},
  pages     = {62993--63010},
  year      = {2024},
  url       = {https://proceedings.mlr.press/v235/zrnic24a.html}
}

@article{wu1978convergence,
  author  = {Wu, C. F. and Wynn, Henry P.},
  title   = {The Convergence of General Step-Length Algorithms for Regular Optimum Design Criteria},
  journal = {The Annals of Statistics},
  volume  = {6},
  number  = {6},
  pages   = {1273--1285},
  year    = {1978},
  doi     = {10.1214/aos/1176344373}
}

@article{lai1978adaptive,
  author  = {Lai, Tze Leung and Robbins, Herbert},
  title   = {Adaptive Design in Regression and Control},
  journal = {Proceedings of the National Academy of Sciences},
  volume  = {75},
  number  = {2},
  pages   = {586--587},
  year    = {1978},
  doi     = {10.1073/pnas.75.2.586}
}

@article{lai1979adaptive,
  author  = {Lai, Tze Leung and Robbins, Herbert},
  title   = {Adaptive Design and Stochastic Approximation},
  journal = {The Annals of Statistics},
  volume  = {7},
  number  = {6},
  pages   = {1196--1221},
  year    = {1979},
  doi     = {10.1214/aos/1176344840}
}

@article{freise2021adaptive,
  author  = {Freise, Fritjof and Gaffke, Norbert and Schwabe, Rainer},
  title   = {The Adaptive {Wynn} Algorithm in Generalized Linear Models with Univariate Response},
  journal = {The Annals of Statistics},
  volume  = {49},
  number  = {2},
  pages   = {702--722},
  year    = {2021},
  doi     = {10.1214/20-AOS1974}
}

@article{lin2020random,
  author  = {Lin, Zhantao and Flournoy, Nancy and Rosenberger, William F.},
  title   = {Random Norming Aids Analysis of Non-linear Regression Models with Sequential Informative Dose Selection},
  journal = {Journal of Statistical Planning and Inference},
  volume  = {206},
  pages   = {29--42},
  year    = {2020},
  doi     = {10.1016/j.jspi.2019.09.003}
}

@article{lane2012two,
  author  = {Lane, Adam and Flournoy, Nancy},
  title   = {Two-Stage Adaptive Optimal Design with Fixed First-Stage Sample Size},
  journal = {Journal of Probability and Statistics},
  volume  = {2012},
  pages   = {436239},
  year    = {2012},
  doi     = {10.1155/2012/436239}
}

@article{lane2014information,
  author  = {Lane, Adam and Yao, Ping and Flournoy, Nancy},
  title   = {Information in a Two-Stage Adaptive Optimal Design},
  journal = {Journal of Statistical Planning and Inference},
  volume  = {144},
  pages   = {173--187},
  year    = {2014},
  doi     = {10.1016/j.jspi.2013.07.010}
}

@article{molchanov2021nonlinear,
  author  = {Molchanov, Ilya and M{\"u}hlemann, Anja},
  title   = {Nonlinear Expectations of Random Sets},
  journal = {Finance and Stochastics},
  volume  = {25},
  pages   = {5--41},
  year    = {2021},
  doi     = {10.1007/s00780-020-00442-3}
}

@article{owhadi2013optimal,
  author  = {Owhadi, Houman and Scovel, Clint and Sullivan, Timothy John and McKerns, Mike and Ortiz, Michael},
  title   = {Optimal Uncertainty Quantification},
  journal = {{SIAM} Review},
  volume  = {55},
  number  = {2},
  pages   = {271--345},
  year    = {2013},
  doi     = {10.1137/10080782X}
}

@article{fannjiang2022conformal,
  author  = {Fannjiang, Clara and Bates, Stephen and Angelopoulos, Anastasios N. and Listgarten, Jennifer and Jordan, Michael I.},
  title   = {Conformal prediction under feedback covariate shift for biomolecular design},
  journal = {Proceedings of the National Academy of Sciences},
  volume  = {119},
  number  = {43},
  pages   = {e2204569119},
  year    = {2022},
  doi     = {10.1073/pnas.2204569119}
}

@misc{becker1996adult,
  author       = {Becker, Barry and Kohavi, Ronny},
  title        = {{Adult}},
  year         = {1996},
  howpublished = {UCI Machine Learning Repository},
  doi          = {10.24432/C5XW20},
  url          = {https://doi.org/10.24432/C5XW20}
}

@inproceedings{roy2001toward,
  author    = {Roy, Nicholas and McCallum, Andrew},
  title     = {Toward Optimal Active Learning through Sampling Estimation of Error Reduction},
  booktitle = {Proceedings of the Eighteenth International Conference on Machine Learning},
  pages     = {441--448},
  publisher = {Morgan Kaufmann},
  year      = {2001}
}

@book{chen2011normal,
  author    = {Chen, Louis H. Y. and Goldstein, Larry and Shao, Qi-Man},
  title     = {Normal Approximation by {Stein's} Method},
  publisher = {Springer},
  year      = {2011},
  doi       = {10.1007/978-3-642-15007-4}
}
